\documentclass{article} 
\usepackage{iclr2027_conference,times}

\usepackage{amsmath,amsfonts,bm}

\def\eqref#1{equation~\ref{#1}}

\def\1{\bm{1}}

\def\vx{{\bm{x}}}

\def\mE{{\bm{E}}}

\DeclareMathAlphabet{\mathsfit}{\encodingdefault}{\sfdefault}{m}{sl}
\SetMathAlphabet{\mathsfit}{bold}{\encodingdefault}{\sfdefault}{bx}{n}

\usepackage{hyperref}
\usepackage{url}
\usepackage[nameinlink,capitalise,noabbrev]{cleveref}
\usepackage{amssymb}
\usepackage{graphicx}
\usepackage{wrapfig}
\usepackage{amsthm}
\usepackage{booktabs}
\theoremstyle{plain}
\newtheorem{proposition}{Proposition}

\newtheorem{theorem}{Theorem}
\theoremstyle{definition}
\usepackage{algorithm}
\usepackage{algpseudocode}
\usepackage{cleveref}
\usepackage{xcolor}
\usepackage{caption}
\definecolor{mygray}{gray}{.9}
\definecolor{Mygray}{gray}{0.35}
\usepackage{color, colortbl}
\usepackage{titletoc}
\usepackage{capt-of}
\title{%
  \protect\parbox{\linewidth}{%
    \hangindent=3.0em
    \hangafter=-2
    \noindent
    \protect\llap{%
      \protect\raisebox{-1.46em}[0pt][0pt]{%
        \protect\includegraphics[
          height=2.3em
        ]{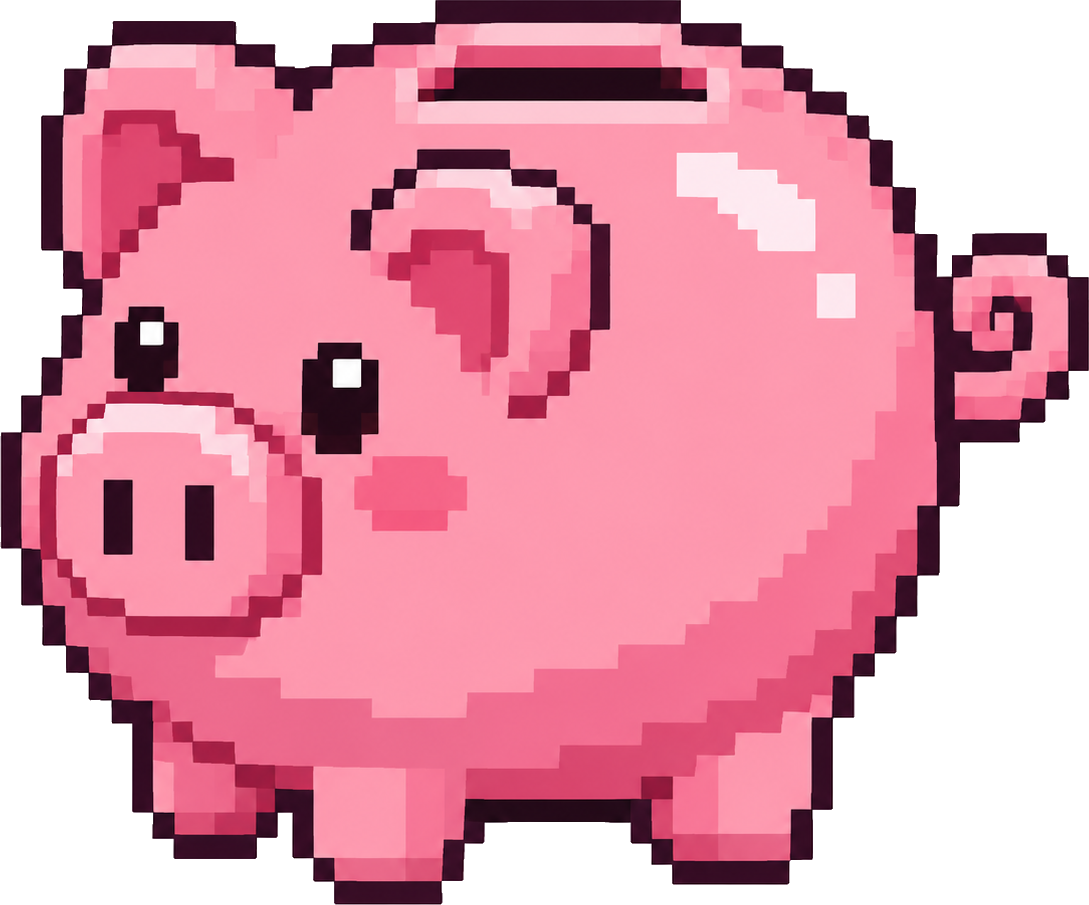}%
      }%
      \hspace{0.16em}%
    }%
    RIM-Hash: Retrievable Information Maximization Based
    Multiresolution hash Encoding for Efficient Signal Fitting%
  }%
}

\author{%
\textbf{Linfeng Ye}\textsuperscript{1},
\textbf{Zhixiang Chi}\textsuperscript{1},
\textbf{Wenbo Yang}\textsuperscript{2},
\textbf{Wei Zhang}\textsuperscript{3},
\textbf{Guang Li}\textsuperscript{4},
\textbf{Zhao Li}\textsuperscript{2}, \\
\textbf{Takahiro Ogawa}\textsuperscript{4},
\textbf{Miki Haseyama}\textsuperscript{4},
\textbf{Zhou Wang}\textsuperscript{2}, \textbf{En-Hui Yang} \textsuperscript{2},
\textbf{Konstantinos N.~Plataniotis}\thanks{Correspondence author.} \textsuperscript{1}\\
\textsuperscript{1}University of Toronto, \textsuperscript{2}University of Waterloo, \textsuperscript{3}Beijing Jiaotong University, \textsuperscript{4}Hokkaido University \\
\texttt{linfeng.ye@mail.utoronto.ca}
}
\iclrfinalcopy 
\begin{document}

\maketitle

\begin{abstract}
Multiresolution hash encodings, popularized by Instant-NGP, provide fast and compact implicit neural representations. However, their layout is data-agnostic, level resolutions follow a fixed geometric schedule, and every spatial location accesses the hash tables identically. This uniform capacity allocation is mismatched to natural signals, whose information varies sharply across space and frequency. Consequently, it wastes capacity on low-information regions while inducing hash collisions in information-dense ones. To improve the efficiency of the multiresolution hash encoding, we recast its layout design as a Retrievable Information Maximization (RIM) problem. Specifically, for a given hash-table size, RIM selects the layout that maximizes the information that remains retrievable after hash collisions. The resulting encoder, RIM-Hash, routes low-information blocks to lightweight fallback features and concentrates hash capacity where information is both present and recoverable. Across benchmarks involving 2D images and 3D signed-distance fields, RIM-Hash consistently achieves a better parameter–fidelity trade-off than strong hash-grid baselines.
On Tokyo, RIM-Hash achieves fidelity comparable to the prior state-of-the-art method using only 11.43\% of its parameters, while on Girl it improves PSNR by 12.43 dB at a comparable parameter scale.
Code is available in the \href{https://anonymous.4open.science/r/Retrievable-Information-Maximization-FCCD/README.md}{anonymous.4open.science/r/Retrievable-Information-Maximization-FCCD}.
\end{abstract}
\section{Introduction}
Implicit neural representations (INRs) parameterize continuous signals with neural networks that map coordinates to signal values, providing a compact and flexible representation for various signals. Early coordinate-based INRs rely primarily on multilayer perceptrons (MLPs)~\citep{sitzmann2020implicit, mildenhall2021nerf, saragadam2023wire, liu2024finer}, but such models often exhibit spectral bias: they tend to fit low-frequency structures first while struggling with high-frequency details, making it difficult to faithfully recover fine geometric structures. A major line of work addresses this limitation by augmenting the model with external data structures, such as octrees~\citep{takikawa2021nglod}, K-planes~\citep{fridovich2023k}, and multiresolution hash tables (MRHTs). Among these approaches, Instant Neural Graphics Primitives (Instant-NGP)~\citep{muller2022instant} has become a particularly influential design. 
It stores most of the signal representation in multiscale trainable MRHTs, while a lightweight MLP decodes the interpolated features into signal values, enabling fast convergence and high-fidelity reconstruction with a compact parameter budget.
Subsequent work has further advanced Instant-NGP-style representations by strengthening the decoder~\citep{wang2025metricgrids, NGPRT, Lee_Convolutional_MICCAI2024}, achieving higher signal fidelity with only a modest increase in parameter count.

Despite their success, most Instant-NGP variants largely inherit the underlying MRHT design: the level resolutions are typically determined by a data-agnostic geometric schedule, and every spatial location is allowed to access the hash tables in the same manner~\citep{muller2022instant}. Although this uniform design is simple and computationally efficient, it imposes a homogeneous capacity allocation across spatial locations and frequency bands that poorly matches natural signals~\citep{proakis2007digital, gonzalez2009digital}, whose information is distributed nonuniformly across space and frequency. Specifically, smooth regions often require little high-frequency capacity, whereas edges, textures, tissue boundaries, and geometric details require substantially more fine-scale representation. As a result, a uniform hash-grid design may allocate unnecessary hash table capacity to low-information regions while increasing collisions in information-dense regions. 

This capacity-allocation issue becomes more consequential under hash collisions, in which colliding keys share the same trainable entry, limiting their independent key-specific retrievability. To make this collision-induced loss explicit, we adopt a collision--erasure surrogate~\citep{cover1991elements}. 
Under this model, each occupied hash entry is treated as preserving, in expectation, the key-specific information of only one of its colliding keys, while the downstream decoder is idealized as information-preserving. Thus, the surrogate attributes information loss exclusively to collision-induced failure of key-specific retrieval. This provides a tractable measure of how much source information remains retrievable after collisions, and 
leads to our central question: for a given hash-table size, how should the MRHT layout be designed to maximize retrievable information?

We address this question by proposing Retrievable Information Maximization Hash (RIM-Hash), a unified framework that jointly adapts the resolution schedule and block-wise hash access to the spatial--frequency structure of the target signal. Specifically, RIM-Hash first decomposes the signal into block--frequency components, then estimates the information associated with each component, and discounts this information according to the collision-survival factor determined by the effective load factor. The resulting retrievable information guides hash-layout selection and initializes the block-wise gates before end-to-end training.

We evaluate RIM-Hash across a broad range of signal-fitting tasks, spanning 2D images and 3D signed distance fields (SDFs). For 2D image fitting, we use the Kodak Lossless True Color Image Suite~\citep{franzen_kodak_2013} together with three gigapixel images (\href{https://github.com/computational-imaging/ACORN/blob/main/data/pluto.jpg} {\emph{Pluto}}, \href{https://www.flickr.com/photo_download.gne?id=29314390837&secret=b39ae4876e&size=o&source=photoPageEngagement}{\emph{Tokyo}}~\citep{martel2021acorn,muller2022instant}, and \href{https://upload.wikimedia.org/wikipedia/commons/8/82/21_Gigapixel_Total_Renovation_of_Girl_with_a_Pearl_Earring-Digital_Profoundism-Demo.jpg}{\emph{Girl with a Pearl Earring}}~\citep{muller2022instant}), and all four de-identified WSIs from the \href{https://www.ebi.ac.uk/biostudies/bioimages/studies/S-BIAD3807}{BioImage Archive}. For 3D SDF fitting, we use seven models from the Stanford 3D Scanning Repository~\citep{10.1145/192161.192241,10.1145/237170.237269,10.1145/1201775.882342}.
Across all settings, RIM-Hash consistently improves the parameter fidelity trade-off over strong hash-grid baselines. In particular, it achieves fidelity comparable to previous state-of-the-art methods while using only $11.43\%$ of the parameters, demonstrating that information-guided hash-grid layout design can substantially improve the efficiency of INR-based signal representation.
Our main contributions are summarized as follows:

\noindent $\bullet$ To the best of our knowledge, we are the first to formulate multiresolution hash-grid design as a \emph{retrievable information maximization} problem that explicitly accounts for information loss induced by hash collisions.

\noindent $\bullet$ We introduce \emph{RIM-Hash}, a multiresolution hash
encoder that jointly adapts the resolution schedule and block-wise hash-table
access to the block--frequency information profile of the target signal.

\noindent $\bullet$ We develop an efficient RIM initialization algorithm
that maximizes the proposed retrievable information surrogate by alternating between an exact
level-wise gate update and a dynamic-programming resolution-schedule update.

\noindent $\bullet$ We extensively evaluate RIM-Hash on 2D natural images, gigapixel images, WSIs, and 3D SDFs, demonstrating consistently improved parameter fidelity trade-offs over strong INR baselines.
\section{Related Work}
\label{sec:relatedworks}
Implicit neural representations (INRs) model signals as continuous coordinate-based functions parameterized by neural networks~\citep{sitzmann2020implicit,tancik2020fourier,sun2024recent}.
Although conventional multilayer perceptron (MLP)-based INRs provide flexible representations, they often suffer from spectral bias, whereby low-frequency components are learned more readily than high-frequency details~\citep{sitzmann2020implicit}. 
{To improve representation efficiency, ACORN
\citep{martel2021acorn} adaptively partitions the spatial domain
according to local signal complexity, while MINER
\citep{saragadam2022miner} employs a Laplacian pyramid and
local MLPs to allocate capacity across spatial regions and scales. Other approaches leverage explicit spatial structures, including
feature planes, sparse octrees, and tensor decompositions,
to improve efficiency and scalability
\citep{reiser2023merf,yu2021plenoctrees,muller2022instant}.}

Among hybrid representations, multiresolution hash-grid encoding has been particularly influential. It stores features in hash tables at multiple spatial resolutions, enabling efficient feature lookup, rapid optimization, and high-fidelity signal reconstruction~\citep{muller2022instant}. 
Only a few studies directly refine hash-grid design. For example, R-MHE~\citep{dai2026characterizing} rotates grid levels to reduce anisotropy and collision artifacts, {while Compact NGP
\citep{takikawa2023compact} employs learned hash probing to
improve feature lookup under collisions.}

While these methods improve the efficiency of hash-grid representations, they do not explicitly formulate capacity allocation in terms of the information expected to remain retrievable under hash collisions. In contrast, RIM-Hash models hash collisions through an information-theoretic collision-erasure surrogate and uses the resulting retrievable-information objective to jointly optimize the resolution schedule and block-wise hash access according to the spatial-frequency information distribution of the target signal. Distinct from our prior work, CARA \citep{ye2026cara}, RIM-Hash further exploits spatial redundancy and recasts the problem as a retrievable information maximization problem.  A more comprehensive discussion of related work is provided in Appendix~\ref{app:comprehensive_related_work}.
\section{Notation and Preliminaries}
\label{sec:NotationandPreliminaries}
\begin{figure}[tb]
\centering
\includegraphics[width=\linewidth]{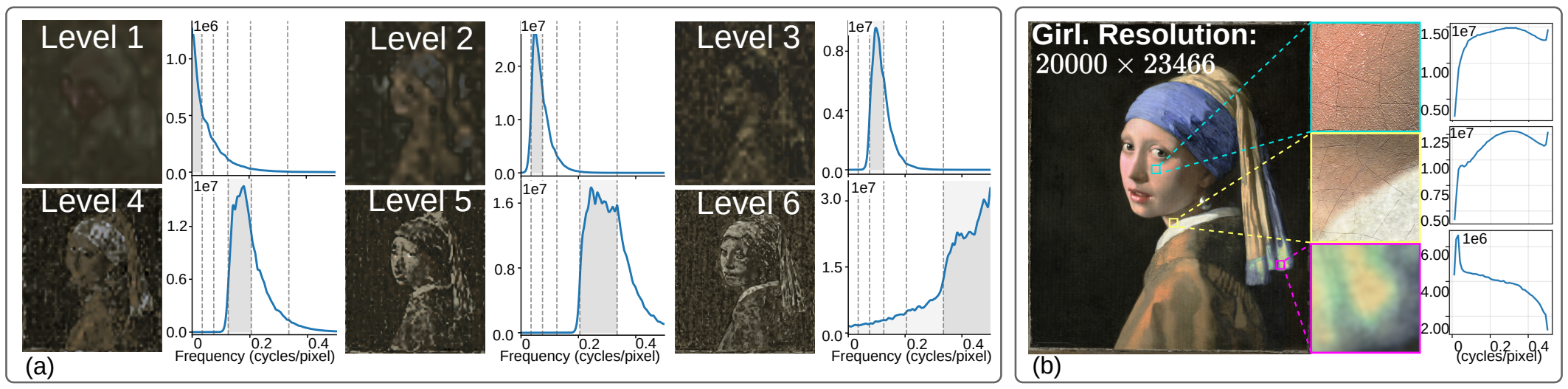}
\caption{
\textbf{Panel a}: To examine each hash-grid level, we train an Instant-NGP model with a 6-level hash grid and isolate one level at a time by retaining its features while replacing all other levels' hash-table entries with their mean feature value. 
The resulting reconstructions suggest spectral specialization, with different levels capturing distinct frequency components. This is further reflected by the empirical
band-information $\mathfrak{I}(f)$ defined in \Cref{eq:band_information}, whose frequency profile aligns with the sampling frequencies of the feature-grid levels, indicated by vertical dashed lines.
\textbf{Panel b}: Different spatial blocks of the same image exhibit distinct band-information profiles, motivating RIM-Hash to allocate hash access through block-wise gates rather than uniformly across all blocks.}
\label{fig:INGP_info}
\end{figure}
\textbf{Notation.}
Scalars are denoted by non-bold letters (e.g., $a$, $\beta$, and $L$), and sets by calligraphic letters (e.g., $\mathcal{V}$ and $\mathcal{K}$). Their dimensions are inferred from context. For a positive integer $n$, we write $[n]\triangleq\{1,\dots,n\}$. We use $\mathbf{y}$ to denote a fixed target signal and associate it with an empirical source random variable $Y$, whose distribution is induced by uniformly sampling signal values from $\mathbf{y}$. All images considered in this work are 8-bit, with intensity alphabet $\mathcal{V}\triangleq\{0,1,\ldots,255\}$. Before computing empirical distributions, intensity-valued signals are quantized using an 8-bit quantizer $Q_8(\cdot)$, while real-valued residual signals are quantized using a signed 9-bit quantizer $Q_{\Delta}(\cdot)$, with intensity alphabet  $\mathcal V_\Delta \triangleq \{-255,\ldots,255\}$. For multi-channel signals, empirical entropy is computed independently for each channel and summed over channels.

We divide the spatial samples of $\mathbf{y}$ into $B$ non-overlapping
blocks of equal size, denoted by $\{\mathbf{y}_b\}_{b=1}^{B}$.
For clarity, we state the notation for 2D images ($\vx\in[0,1]^2$), which is the setting of our motivating visualizations and most experiments; the formulation extends directly to 3D signals.\\
\textbf{Instant Neural Graphics Primitives.}
\label{sec:prelim_inr_ingp}
Instant-NGP represents a signal by combining a multiresolution hash-grid encoder with an MLP decoder~\citep{muller2022instant}. Given a coordinate
$\mathbf{x}\in[0,1]^2$, the corresponding signal value is represented as
\begin{equation}
\mathfrak{f}_\theta(\mathbf{x}) = \mathfrak{g}_\theta(\phi(\mathbf{x})),
\qquad
\phi(\mathbf{x}) = [\phi_1(\mathbf{x});\ldots;\phi_L(\mathbf{x})],
\label{eq:ingp_factorization}
\end{equation}
where $\phi_\ell(\mathbf{x})$ is the bilinearly interpolated feature from level $\ell$ of the MRHT. Level $\ell$ uses a grid of resolution $N_\ell$ and a hash table $\mE_\ell\in\mathbb{R}^{T_\ell\times F}$. Instant-NGP chooses the per-level resolutions using a data-agnostic geometric progression, $N_\ell=\lfloor N_{\min}\, b^{\ell-1}\rfloor$ for $\ell\in[L]$ and a predefined base $b>1$. This yields grid spacing $\Delta_\ell \propto 1/N_\ell$, so higher levels can represent finer spatial variation. 
{Therefore, concatenating features across levels provides a multiscale representation. As empirically illustrated in \Cref{fig:INGP_info}, individual hash-grid levels tend to specialize in different frequency ranges, approximately characterized by the resolutions of adjacent levels. This observation motivates our frequency-band abstraction in the following section.}
\section{Methodology}
\label{sec:method}
As discussed previously, MRHTs can be interpreted as a sampling-and-interpolation system~\citep{gonzalez2009digital,chen2024far}. At level $\ell$, a grid with resolution $N_\ell$ per axis induces an effective sampling interval of $\Delta_\ell^{(x)} = w/N_\ell$ and $\Delta_\ell^{(y)} = h/N_\ell$ pixels along the horizontal and vertical directions, respectively. Under this interpretation, the corresponding Nyquist frequencies (in cycles per pixel) are
\vspace{-0.6cm}\\
\begin{wrapfigure}[25]{r}{0.43\textwidth}
\includegraphics[width=0.43\textwidth]{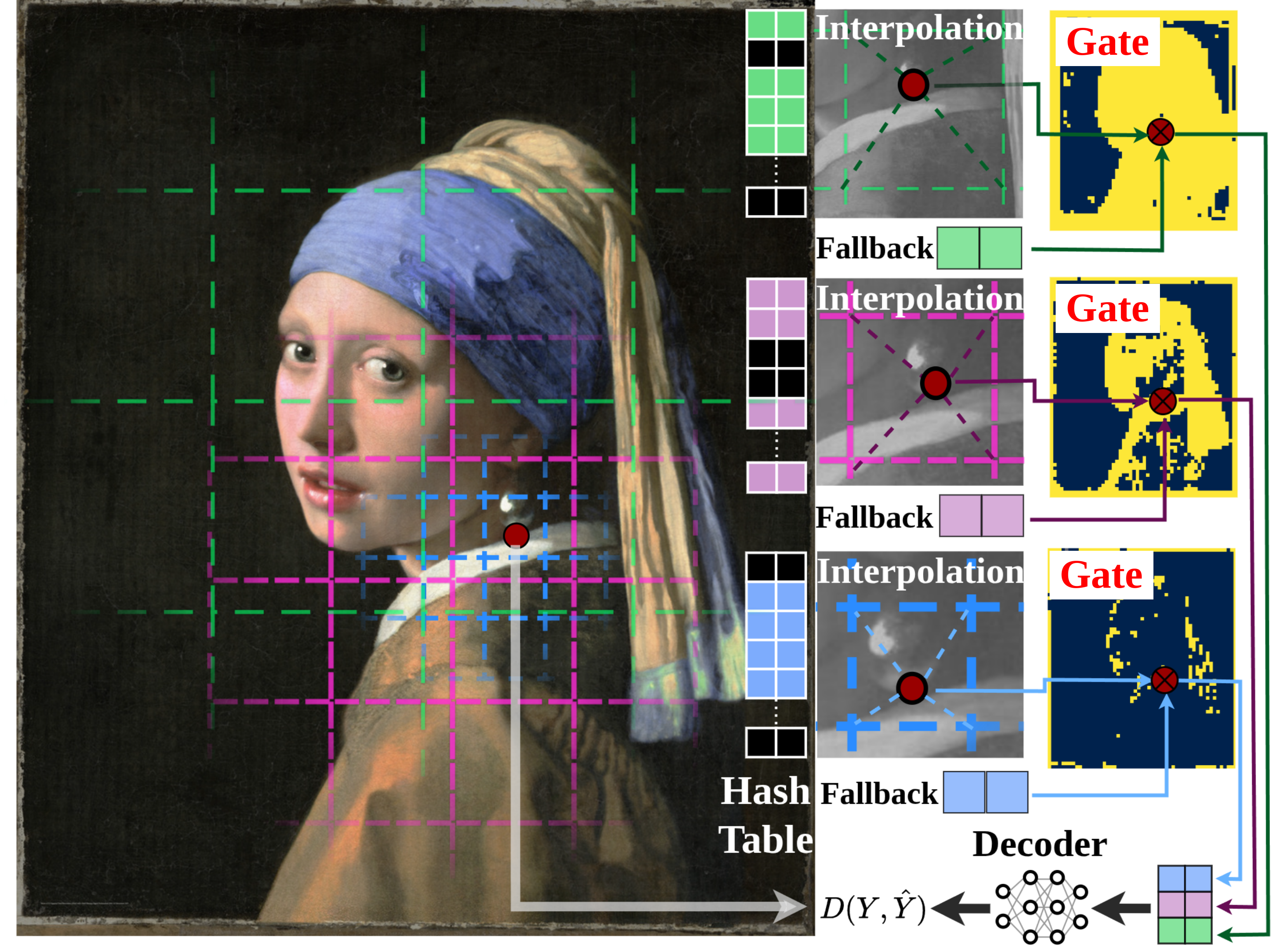}
\caption{Overview of RIM-Hash. Given a target signal, RIM first selects the resolution schedule and initializes the block-wise soft gates by maximizing retrievable information. During subsequent signal fitting, the selected resolutions remain fixed, while the gate logits, hash-table embeddings, fallback vectors, and decoder are jointly optimized using a standard reconstruction loss. 
} 
\label{fig:method}
\end{wrapfigure}
\begin{equation}
f_{\text{Nyq},\ell}^{(x)} = \frac{N_\ell}{2w}, \qquad f_{\text{Nyq},\ell}^{(y)} = \frac{N_\ell}{2h}.
\label{eq:nyquist}
\end{equation}
{Motivated by the empirical observation in \Cref{fig:INGP_info} that different hash-grid levels exhibit distinct dominant frequency ranges, we approximate the information associated with each level using a contiguous frequency interval bounded by the Nyquist frequencies of adjacent grid resolutions. This abstraction provides a tractable basis for our information-theoretic formulation. To quantify the information within these frequency intervals, we measure the band entropy~\citep{shannon1948mathematical} between adjacent spectral cutoffs. We consider a monotone candidate set of grid resolutions $\{N^{(k)}\}_{k=1}^{K}$ with}
\begin{equation}
    N_{(1)} < \cdots < N_{(K)}
    \triangleq \max(w,h),
    \label{eq:candidate_resolution}
\end{equation}
For each candidate resolution \(N_{(k)}\), let
\(\mathbf y_{\le f_{(k)}}\) denote the low-pass filtered signal obtained using the corresponding cutoff induced by \(N_{(k)}\). We set \(\mathbf y_{\le f_{(0)}}\triangleq \mathbf 0\) and define the \(k\)-th frequency-band signal as
\begin{equation}
    \mathbf y_{(k)}
    \triangleq
    \mathbf y_{\le f_{(k)}}-
    \mathbf y_{\le f_{(k-1)}},
    \qquad k\in[K].
    \label{eq:band_signal}
\end{equation}
Uniformly sample a spatial location from the signal, and let $B_0\sim\mathrm{Unif}([B])$ denote its block index and $Y_{(k)}$
the corresponding quantized value of the $k$-th band signal $Q_\Delta(\mathbf y^{(k)})$. We write
\begin{equation}
\Pr(Y_{(k)}=v\mid B_0=b)=\hat p_{b,k}(v),
\qquad
\Pr(Y_{(k)}=v)=\hat p_k(v)
=
\frac{1}{B}\sum_{b=1}^{B}\hat p_{b,k}(v).
\label{eq:band-distribution}
\end{equation}
For each block $b$, let $Y_{b,k}$ denote the block-restricted empirical source random variable, with
\begin{equation}
\Pr(Y_{b,k}=v)=\hat p_{b,k}(v).
\label{eq:block-band-rv}
\end{equation}
Then, we define its empirical band-information as
\begin{equation}
\mathfrak{I}(f_{(k)})
\triangleq
N_{(k)}^2 H(Y_{(k)})
=
-N_{(k)}^2
\sum_{v\in\mathcal V_\Delta}
\hat p_k(v)\log_2 \hat p_k(v).
\label{eq:band_information}
\end{equation}
where the multiplicative factor $N_{(k)}^2$ accounts for the number of spatial samples represented at resolution $N_{(k)}$. For a given $L$-level resolution schedule, let $\{\mathcal F_\ell\}_{\ell=1}^{L}$ denote a contiguous partition of $\{f_{(1)},\ldots,f_{(K)}\}$, where $\mathcal F_\ell$ contains the frequency bands assigned to level $\ell$.

Natural signals are spatially heterogeneous, and the same frequency band may contain substantially different amounts of information in different regions. We therefore define a block-wise counterpart of \eqref{eq:band_information}. The empirical information of frequency band $f_{(k)}$ within block $b$ is defined as
\begin{equation}
\begin{aligned}
\mathcal{J}_b(\mathcal{F}_\ell)
\triangleq
\sum_{f_{(k)} \in \mathcal{F}_\ell}
\mathfrak{I}_b(f_{(k)}), \quad
    \mathfrak I_b(f_{(k)})
    \triangleq -
    \frac{N_{(k)}^2}{B}
    \sum_{v\in\mathcal V_\Delta}
    \hat p_{b,k}(v)
    \log_2 \hat p_{b,k}(v).
\end{aligned}
\label{eq:block_band_information}
\end{equation}
\Cref{fig:INGP_info} shows that hash-grid levels capture distinct spectral components, while spatial blocks exhibit heterogeneous band-information profiles, directly motivating the design of RIM-Hash.

\subsection{RIM-Hash and Retrievable Information Objective}
\label{sec:rim_hash_objective}

Motivated by the observation in \Cref{fig:INGP_info} that different spatial regions exhibit heterogeneous band-information profiles while different hash-grid levels predominantly capture distinct frequency components, we introduce \emph{RIM-Hash} (\Cref{fig:method}). RIM-Hash jointly adapts the resolution schedule and the spatial access to each hash-grid level. Specifically, for each level \(\ell\) and block \(b\), RIM-Hash assigns a soft gate \(\mathbf g_{\ell b}\in[0,1]\), which provides a differentiable relaxation of the routing decision between the hash feature and a trainable fallback feature. The feature supplied to the decoder is
\begin{equation}
\widetilde{\phi}_\ell(\mathbf{x})
=
\mathbf g_{\ell,b(\mathbf{x})}\phi_\ell(\mathbf{x})
+
\bigl(1-\mathbf g_{\ell,b(\mathbf{x})}\bigr)\mathbf v_\ell ,
\label{eq:rim_gated_feature}
\end{equation}
where \(\mathbf v_\ell\) is a shared trainable fallback feature. Theorem~\ref{thm:exact_gate_update} shows that an optimal gate is binary except for at most one block per level.
Let \(T_\ell\) denote the size of the level-\(\ell\) hash table and \(\kappa_\ell\triangleq N_\ell^2/B\) the effective number of hash keys contributed by a fully active block. The corresponding effective load factor is
\begin{equation}
\alpha_\ell(\mathbf g_\ell)
=
\frac{\kappa_\ell}{T_\ell}
\sum_{b=1}^{B}\mathbf g_{\ell b}.
\label{eq:rim_load}
\end{equation}
Increasing the total gate mass routes more block--band information through level $\ell$, but also increases its hash-table occupancy and hence collision-induced information loss. To characterize this allocation--collision trade-off, fix a block $b$, level $\ell$, and a frequency band $f_{(k)}\in\mathcal F_\ell$, and let
\[
Y_{b,k}\triangleq Y_{(k)}\mid B_0=b,
\]
which represents a randomly sampled quantized signal value from the $k$-th band within block $b$. Under the collision--erasure surrogate, we interpret $\mathbf g_{\ell b}$ as the probability that a key from block $b$ is routed through level $\ell$, while a routed key survives collision with probability $q(\alpha_\ell)$. We summarize these two effects by a binary retrieval variable $R_{b\ell}\in\{0,1\}$ such that
\begin{wrapfigure}[22]{r}{0.36\textwidth}
\centering
\includegraphics[width=0.36\textwidth]{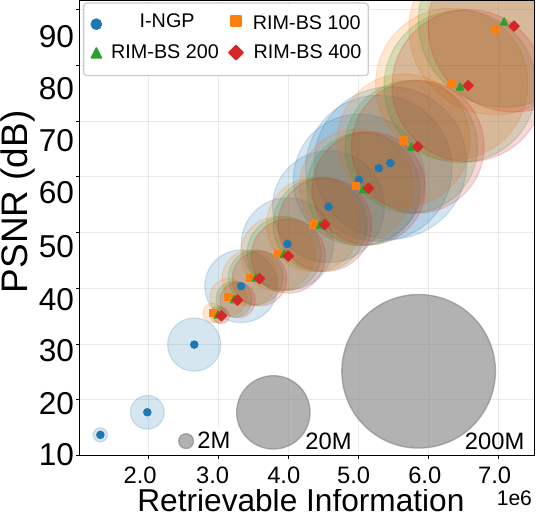}
\caption{
On the \textit{Pluto}, reconstruction PSNR scales approximately linearly with retrievable information across different hash-table and block sizes. Marker size denotes model size, and BS denotes the block size used by RIM-Hash.}
\label{fig:Pluto_PSNR_RIM}
\end{wrapfigure}
\begin{equation}
\Pr(R_{b\ell}=1)
=
\mathbf g_{\ell b}q(\alpha_\ell).
\label{eq:retrieval_prob}
\end{equation}
Under the surrogate, retrieval is independent of the signal
value, so $R_{b\ell}$ is independent of $Y_{b,k}$.
To isolate collision-induced information loss from any additional loss introduced by the downstream decoder, we consider an ideal, information-preserving decoder that can recover the exact signal if there is no collision and full routing to the hash table. In contrast, a failed retrieval provides no key-specific information. 

Accordingly, we define $\widehat Y_{b,\ell,k}$ as the ideal post-collision signal. It equals the routed source value when $R_{b\ell}=1$ and a fixed, distinguishable erasure state otherwise. The following proposition characterizes the source information retained under this collision--erasure surrogate.
\begin{proposition}[Retrievable information under the collision--erasure surrogate]
\label{prop:rim_collision_factor}
For any block $b$, level $\ell$, and frequency band $f_{(k)}\in\mathcal F_\ell$,
\begin{equation}
I(Y_{b,k};\widehat Y_{b,\ell,k})
=
H(\widehat Y_{b,\ell,k}\mid R_{b\ell}).
\label{eq:retrievable-mi}
\end{equation}
\end{proposition}
The proof is provided in Appendix~\ref{app:proof_rim_collision_factor}.
\Cref{prop:rim_collision_factor} suggests that, under the collision--erasure surrogate, the retained mutual information equals the conditional entropy of the ideal post-collision signal. Specifically, $R_{b\ell}=1$ preserves the source value, whereas $R_{b\ell}=0$ produces a fixed erasure symbol.
Since $R_{b\ell}$ is independent of $Y_{b,k}$,
 and $\Pr(R_{b\ell}=1)=\mathbf g_{\ell b}q(\alpha_\ell)$,
\begin{equation}
H(\widehat Y_{b,\ell,k}\mid R_{b\ell})
=
\mathbf g_{\ell b}q(\alpha_\ell)H(Y_{b,k}).
\label{eq:conditional_entropy_collision}
\end{equation}
Together with \Cref{prop:rim_collision_factor}, this yields
\begin{equation}
I(Y_{b,k};\widehat Y_{b,\ell,k})
=
\mathbf g_{\ell b}q(\alpha_\ell)H(Y_{b,k}),
\qquad
q(\alpha)\triangleq\frac{1-e^{-\alpha}}{\alpha},
\quad q(0)=1.
\label{eq:mi_collision_lb}
\end{equation}
Under the standard Poisson occupancy model, \(q(\alpha)\) is the
survival probability of a routed key; its derivation is provided in
Appendix~\ref{app:collision_survival}. Hence,
\(q(\alpha_\ell)\) discounts the information routed through level
\(\ell\) according to the expected loss of key-specific
retrievability caused by hash collisions.
{The Poisson occupancy model provides an
analytical characterization of collision-aware
capacity allocation through the expected
survival probability of routed keys.
We further validate the collision behavior empirically
using the actual hash mappings before and after training,
showing that the learned gates remain approximately binary
and the gate-weighted collision rates are
preserved  (Appendix~\ref{app:post_training_collision}).}

Summing \Cref{eq:mi_collision_lb} over the frequency bands assigned to level $\ell$
and using the block-wise band-information defined in \Cref{eq:block_band_information}, we obtain the level-wise retrievable information
\begin{equation}
J_\ell(\mathbf g_\ell;\mathcal F_\ell)
\triangleq
q\!\left(\alpha_\ell(\mathbf g_\ell)\right)
\sum_{b=1}^{B}
\mathbf g_{\ell b}
\mathcal J_b(\mathcal F_\ell).
\label{eq:rim_level_objective}
\end{equation}
To evaluate whether \Cref{eq:rim_level_objective} is predictive of the final fitted representation, we empirically examine the relationship between total retrievable information and reconstruction fidelity in \Cref{fig:Pluto_PSNR_RIM}. Across different hash-table and block sizes on \textit{Pluto}, retrievable information exhibits a strong approximately linear relationship with reconstruction PSNR. 
{Furthermore, Appendix~\ref{app:empirical_ri} provides a direct empirical
validation of the proposed RI objective, demonstrating
a strong correlation between predicted RI and empirically
decoded information (Pearson $r=0.989$).}
That is, for a fixed hash-table budget, RIM selects the frequency partition and block-wise gates by solving
\begin{equation}
\max_{\{\mathcal F_\ell\}_{\ell=1}^{L},
      \{\mathbf g_\ell\}_{\ell=1}^{L}}
\sum_{\ell=1}^{L}
J_\ell(\mathbf g_\ell;\mathcal F_\ell)
\qquad
\mathrm{s.t.}\quad
0\le \mathbf g_{\ell b}\le1,
\quad \forall \ell,b.
\label{eq:rim_joint_objective}
\end{equation}
\subsection{Algorithm for Solving the Optimization in \Cref{eq:rim_joint_objective}}
\label{sec:block_gate_optimization}
The objective in \Cref{eq:rim_joint_objective} jointly selects the contiguous frequency partition and the block-wise gates. Direct optimization is not amenable to an efficient closed-form solution, because the selected frequency bands determine the information assigned to each level, while the gates determine the effective load factor and, consequently, the collision-survival factor. We therefore use alternating coordinate ascent: with the partition fixed, we update the gates independently for each level; with the gates fixed, we update the ordered partition exactly by dynamic programming.\\
\textbf{\textit{Gate update.}}
The gate update solves
\begin{equation}
\max_{0\le \mathbf{g}_{\ell b}\le 1}\;
q\!\left(\frac{\kappa_\ell}{T_\ell}\sum_{b=1}^{B} \mathbf{g}_{\ell b}\right)
\sum_{b=1}^{B} \mathbf{g}_{\ell b}\, \mathcal{J}_b(\mathcal{F}_\ell), \quad \forall \ell \in [L]
\label{eq:level_gate_update}
\end{equation}
\Cref{thm:exact_gate_update} characterizes a global maximizer of \Cref{eq:level_gate_update} when the frequency partition is fixed.
\begin{theorem}[Globally optimal level-wise gate]
\label{thm:exact_gate_update}
Fix a level $\ell$ and a frequency partition $(\mathcal{F}_\ell)$, and let $\pi$ order the blocks by nonincreasing  information, $\mathcal{J}_{\pi(1)}(\mathcal{F}_\ell)\ge\cdots\ge \mathcal{J}_{\pi(B)}(\mathcal{F}_\ell)$. Then there exists an optimal gate mass $G_\ell^\star\in[0,B]$ such that, with $m^\star=\lfloor G_\ell^\star\rfloor$, the gate
\begin{equation}
\mathbf g^{\star}_{\ell,\pi(i)}
=
\begin{cases}
1, & i\le m^\star,\\[1mm]
G_\ell^\star-m^\star, & i=m^\star+1,\\[1mm]
0, & i>m^\star+1,
\end{cases}
\qquad i\in[B].
\label{eq:gate_recovery}
\end{equation}
\vspace{-0.5cm}
\end{theorem}
The optimal gate is therefore binary except for at most one block, the $m^\star$ most informative blocks are fully activated, the next block receives the fractional remainder $G_\ell^\star-m^\star$, and all remaining blocks are deactivated. The resulting scalar objective is globally unimodal. Hence, $G_\ell^\star$ is located by scanning the $B$ unit intervals of $[0,B]$; if the maximizer lies in the interior of an interval, its unique stationary point is computed to any prescribed accuracy by bisection. The proof and search procedure are provided in Appendix~\ref{app:proof_gate_update}, with gate visualizations in Appendix~\ref{app:gateVis}.\\
\textbf{\textit{Resolution schedule update.}}
With the gates fixed, the remaining subproblem is to place the resolution boundaries over the ordered candidate frequency bands. Recall that a schedule is represented by cut indices \(0=k_0<k_1<\cdots<k_L=K\), where level \(\ell\)
receives the segment \(\mathcal{F}_\ell\) and uses resolution \(N_{(k_\ell)}\).
For any two indices \(0\le u<e\le K\), define the candidate segment
\begin{equation}
    \mathcal{F}_{(u:e)} \triangleq \{ f_{(u+1)}, \ldots, f_{(e)} \}.
\end{equation}
If this segment is assigned to level \(\ell\), then the level is instantiated at the endpoint resolution \(N_{(e)}\), which is the smallest candidate resolution whose Nyquist limit covers all bands in \(\mathcal{F}_{(u:e)}\). Extending the definition of \Cref{eq:rim_level_objective} to a candidate segment, the corresponding level-wise retrievable information under the fixed gates \(\mathbf{g}_\ell\) is
\begin{equation}
J_\ell(\mathbf{g}_\ell;\mathcal{F}_{(u:e)})
=
q\left(
    \frac{1}{T_\ell}
    \sum_{b=1}^{B}
    \kappa_{\ell,e} \mathbf{g}_{\ell b}
\right)
\sum_{b=1}^{B}
\mathbf{g}_{\ell b} J_b(\mathcal{F}_{(u:e)}).
\end{equation}
For fixed gates, the total objective decomposes additively across hash levels, while the candidate frequency bands are partitioned into contiguous intervals. The resulting problem can therefore be solved exactly using dynamic programming~\citep{cormen2022introduction}. The proof of optimality and implementation details are provided in Appendix~\ref{app:resolution_schedule_update}.
We alternate between the gate update and the resolution-schedule update until the retrievable-information initialization objective converges \footnote{Each alternating update is non-decreasing; since retrievable information is bounded, the objective values converge. Any fixed point is coordinate-wise optimal, though global optimality is not guaranteed.}. As shown in Appendix~\ref{app:PseudocodeAndConvergence}, RIM converges within only a few iterations and incurs negligible processing overhead. Even in the worst case, optimization takes only 1.6~s for the gigapixel Girl image and 1.2~s for the Pluto image. The target-dependent preprocessing for low-pass construction and block-wise band-information estimation is performed only once, requiring approximately 16~s on Girl and 10~s on Pluto. The resulting partition determines the fixed per-level resolutions, while the optimized soft gates initialize the trainable gate logits, which map to gate values through a sigmoid function. We then jointly optimize the gate logits, hash-table embeddings, fallback features, and decoder using the reconstruction loss, while keeping the selected resolutions fixed. In the next section, we evaluate the efficiency of RIM-Hash through a comprehensive set of experiments.
\begin{table}[tb]
\caption{Image fitting results on Kodak. All methods use the same training iterations and comparable parameter counts. Our method achieves the best PSNR and SSIM with fewer parameters. \textbf{Bold} and \underline{underlined} denote the best and second-best results.}
\label{tab:KodakResults}
\centering
\resizebox{\textwidth}{!}{
\begin{tabular}{cccccccccc}
\toprule
\rowcolor{mygray}
Method
&
\begin{tabular}[c]{@{}c@{}}WIRE\\[-3pt] {\fontsize{6}{6}\selectfont \textcolor{Mygray}{CVPR~\citeyear{saragadam2023wire}}}\end{tabular}
&
\begin{tabular}[c]{@{}c@{}}SIREN\\[-3pt] {\fontsize{6}{6}\selectfont \textcolor{Mygray}{NeurIPS~\citeyear{sitzmann2020implicit}}}\end{tabular}
&
\begin{tabular}[c]{@{}c@{}}SCONE\\[-3pt] {\fontsize{6}{6}\selectfont \textcolor{Mygray}{AAAI~\citeyear{li2024learning}}}\end{tabular}
&
\begin{tabular}[c]{@{}c@{}}I-NGP\\[-3pt] {\fontsize{6}{6}\selectfont \textcolor{Mygray}{TOG~\citeyear{muller2022instant}}}\end{tabular}
&
\begin{tabular}[c]{@{}c@{}}NFFB\\[-3pt] {\fontsize{6}{6}\selectfont \textcolor{Mygray}{CVPR~\citeyear{wu2023neural}}}\end{tabular}
&
\begin{tabular}[c]{@{}c@{}}NeuRBF\\[-3pt] {\fontsize{6}{6}\selectfont \textcolor{Mygray}{ICCV~\citeyear{chen2023neurbf}}}\end{tabular}
&
\begin{tabular}[c]{@{}c@{}}MetricGrids\\[-3pt] {\fontsize{6}{6}\selectfont \textcolor{Mygray}{CVPR~\citeyear{wang2025metricgrids}}}\end{tabular}
&
\begin{tabular}[c]{@{}c@{}}R-MHE\\[-3pt] {\fontsize{6}{6}\selectfont \textcolor{Mygray}{ICLR~\citeyear{dai2026characterizing}}}\end{tabular}
&
Ours
\\
\midrule
Params (K)
& 373 & 207 & 207 & 206 & 208 & 207 & 207 & 207 & 197 \\
\textbf{PSNR} $\uparrow$
& 37.59 & 38.70 & 39.72 & 37.06 & 38.77 & 38.70 & \underline{40.01} & {38.01} & \textbf{41.08} \\
\textbf{SSIM} $\uparrow$
& 0.9596 & 0.9512 & \underline{0.9662} & 0.9386 & 0.9537 & 0.9488 & 0.9568 & 0.9426 & \textbf{0.9697} \\
\bottomrule
\end{tabular}
}
\end{table}
\begin{table}[tb]
\centering
\caption{Quantitative results on Kodak, comparing our method with Gaussian primitive baselines.}
\label{Tab:ScalingKodak}
\resizebox{\textwidth}{!}{
\begin{tabular}{cccccccccccc}
\toprule
\rowcolor{mygray}
Method
&
\begin{tabular}[c]{@{}c@{}}I-NGP\\[-3pt] {\fontsize{6}{6}\selectfont \textcolor{Mygray}{TOG~\citeyear{muller2022instant}}}\end{tabular}
&
\begin{tabular}[c]{@{}c@{}}NeuRBF\\[-3pt] {\fontsize{6}{6}\selectfont \textcolor{Mygray}{ICCV~\citeyear{chen2023neurbf}}}\end{tabular}
&
\begin{tabular}[c]{@{}c@{}}Gaussian Splatting\\[-3pt] {\fontsize{6}{6}\selectfont \textcolor{Mygray}{TOG~\citeyear{kerbl20233d}}}\end{tabular}
&
\begin{tabular}[c]{@{}c@{}}GaussianImage\\[-3pt] {\fontsize{6}{6}\selectfont \textcolor{Mygray}{ECCV~\citeyear{zhang2024gaussianimage}}}\end{tabular}
&
\multicolumn{2}{c}{
\begin{tabular}[c]{@{}c@{}}GaussianImage++\\[-3pt] {\fontsize{6}{6}\selectfont \textcolor{Mygray}{AAAI~\citeyear{li2026gaussianimage++}}}\end{tabular}
}
&
\multicolumn{2}{c}{\begin{tabular}[c]{@{}c@{}}SGI\\[-3pt] {\fontsize{6}{6}\selectfont \textcolor{Mygray}{CVPR~\citeyear{Pan_2026_CVPR}}}\end{tabular}}
&
\multicolumn{3}{c}{Ours}
\\
\cmidrule(lr){2-2}
\cmidrule(lr){3-3}
\cmidrule(lr){4-4}
\cmidrule(lr){5-5}
\cmidrule(lr){6-7}
\cmidrule(lr){8-9}
\cmidrule(lr){10-12}
Params (K)
& 300 & 337 & 3540 & 560 & 379 & 3023 & 1001 & 2972 & 364 & 427 & 528 \\
\textbf{PSNR} $\uparrow$
& 43.88 & 43.78 & 43.69 & 44.08 & 45.55 & 55.25 & 38.41 & 47.62 & {46.64} & {50.80} & {58.08} \\
\textbf{MS-SSIM} $\uparrow$
& 0.9976 & 0.9964 & {0.9991} & 0.9874 & 0.9836 & 0.9987 & 0.9702 & 0.9958 & 0.9898 & {0.9997} & {0.9999} \\
\bottomrule
\end{tabular}
}
\end{table}
\section{Experiments}
We evaluate the proposed method on four benchmarks: the Kodak dataset~\citep{franzen_kodak_2013}, three gigapixel natural images, ultra-high-resolution whole-slide images (WSIs), and the Stanford 3D Scanning Repository~\citep{10.1145/192161.192241, 10.1145/237170.237269, 10.1145/1201775.882342}. Unless otherwise specified, all models are trained with the Adam optimizer~\citep{kingma2014adam} and cosine annealing learning-rate decay.  We use an $\ell_2$ reconstruction loss for 2D fitting and MAPE for SDF fitting. Across all experiments, we use the same multiresolution hash-grid architecture with feature dimension fixed to 2 at every level and the same number of levels for all methods. For a given hash-table size, all variants use the same architecture; different model scales are obtained by varying the hash-table size. For all experiments, we use anti-aliased resizing as the low-pass filter. For Kodak, we set  $K = 30$ with uniform spacing in the frequency domain; for gigapixel images and WSIs, we set $K=200$. Detailed experimental configurations, including hash-table capacities and parameter accounting, are provided in Appendix~\ref{app:experimental_setup}. The collision-survival model is derived in Appendix~\ref{app:collision_survival}, while empirical collision behavior under the actual hash mappings, including pre- and post-training collision rates, is examined in Appendix~\ref{app:post_training_collision}. Additional runtime and memory profiling results and the exact profiling protocol are reported in Appendix~\ref{app:GateEfficiency}, with hardware configurations documented in Appendix~\ref{app:experimental_setup}. When reporting the number of trainable parameters for RIM, we include the trainable gate logits, fallback vectors, hash-table embeddings, and decoder parameters.
\begin{figure}[t!]
\centering
\includegraphics[width=\linewidth]{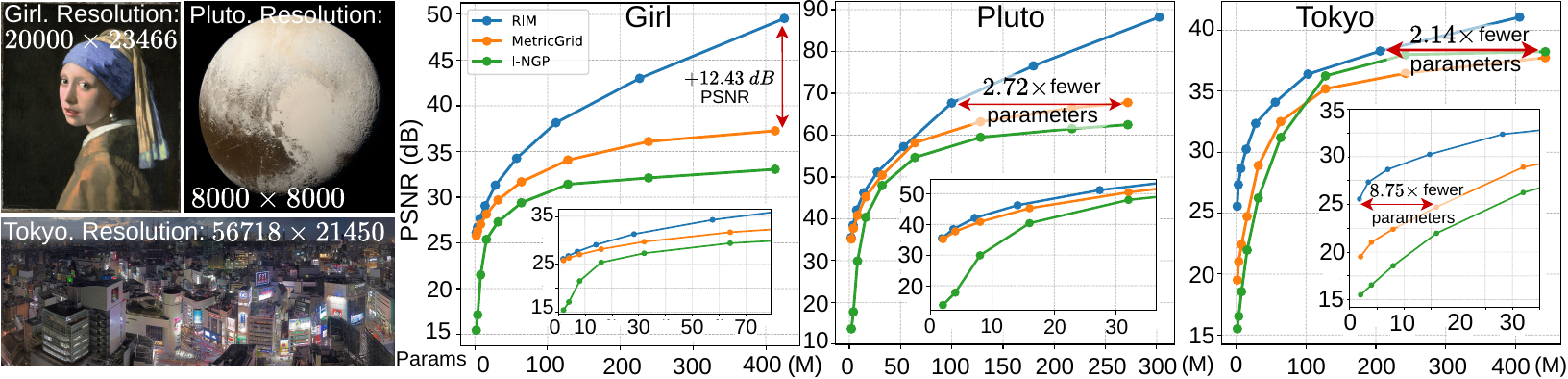}
\caption{Gigapixel Image Fitting Performance. \textbf{Left:} Gigapixel images (Tokyo, Pluto, and Girl) 
\textbf{Right:} Quantitative comparison of reconstruction quality (PSNR) vs. the number of trainable parameters (M). Across all three images, our method consistently outperforms Instant-NGP (I-NGP) and MetricGrids, achieving a superior Pareto frontier and higher fidelity at every parameter scale.}
\label{Fig:ResultsGigaTradoff}
\end{figure}
\begin{table}[t]
\centering
\caption{Numerical comparison on WSI fitting. We report PSNR (dB) and the number of trainable parameters. RIM-Hash achieves a stronger parameter--fidelity trade-off, showing that retrievable-information maximization yields a more efficient WSI representation.}
\label{tab:wsi_results}
\resizebox{\textwidth}{!}{
\begin{tabular}{c*{11}{c}}
\toprule
\rowcolor{mygray}
Method
& \multicolumn{3}{c}{
\begin{tabular}[c]{@{}c@{}}I-NGP\\[-3pt]
{\fontsize{6}{6}\selectfont \textcolor{Mygray}{TOG~\citeyear{muller2022instant}}}
\end{tabular}}
& \begin{tabular}[c]{@{}c@{}}NeuRBF\\[-3pt]
{\fontsize{6}{6}\selectfont \textcolor{Mygray}{ICCV~\citeyear{chen2023neurbf}}}
\end{tabular}
& \begin{tabular}[c]{@{}c@{}}CINR\\[-3pt]
{\fontsize{6}{6}\selectfont \textcolor{Mygray}{MICCAI~\citeyear{Lee_Convolutional_MICCAI2024}}}
\end{tabular}
& \multicolumn{3}{c}{
\begin{tabular}[c]{@{}c@{}}MetricGrids\\[-3pt]
{\fontsize{6}{6}\selectfont \textcolor{Mygray}{CVPR~\citeyear{wang2025metricgrids}}}
\end{tabular}}
& \multicolumn{3}{c}{Ours}
\\
\cmidrule(lr){2-4}
\cmidrule(lr){5-5}
\cmidrule(lr){6-6}
\cmidrule(lr){7-9}
\cmidrule(lr){10-12}
Params (M)
& 95.45 & 234.45 & 402.60
& 161.48
& 239.63
& 95.46 & 247.68 & 390.01
& 15.73 & 92.85 & 237.35 \\
\textbf{PSNR} $\uparrow$
& 40.97 & 41.95 & 42.06
& 40.30
& 42.07
& 41.06 & 42.97 & \underline{43.03}
& 41.07 & 42.63 & \textbf{44.63} \\
\bottomrule
\end{tabular}}
\end{table}
\begin{figure}[t!]
\centering
\includegraphics[width=\linewidth]{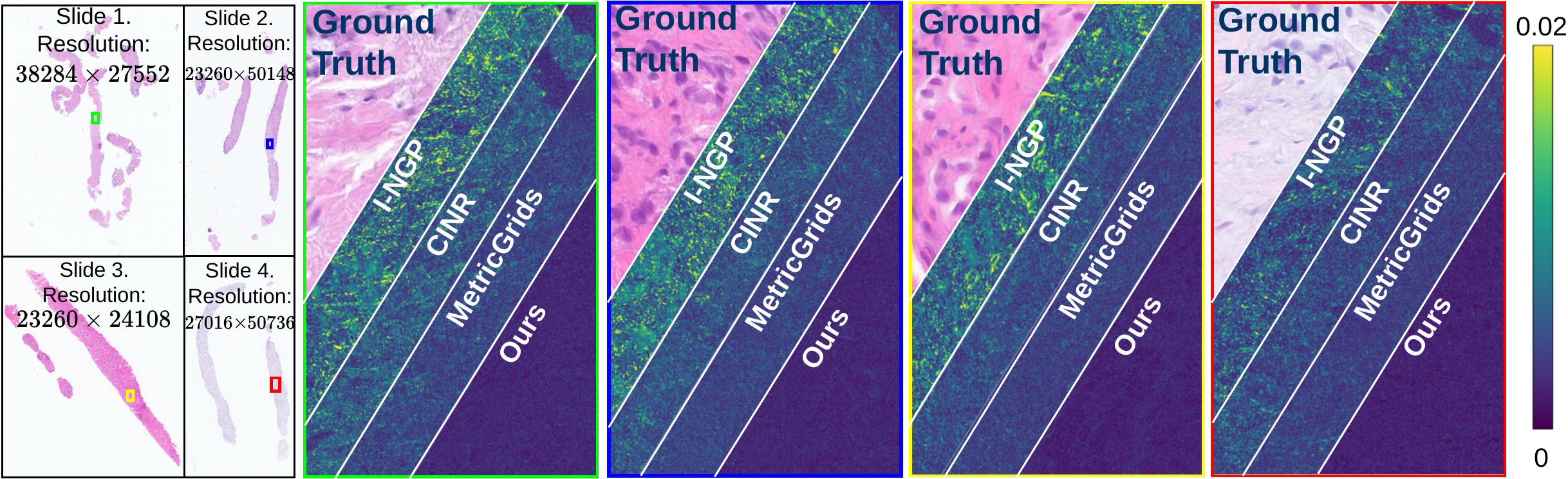}
\caption{
Qualitative reconstruction comparison on four WSIs using approximately 234M trainable parameters. \textbf{Left}: thumbnails of the four WSIs. \textbf{Right}: magnified regions showing the ground truth and residual maps of I-NGP, CINR, MetricGrids, and our method. Across all four WSIs, our method achieves the smallest reconstruction distortion, with consistently lower residuals.}
\label{Fig:WSI_vis}
\end{figure}
\begin{figure}[t!]
\centering
\includegraphics[width=\linewidth]{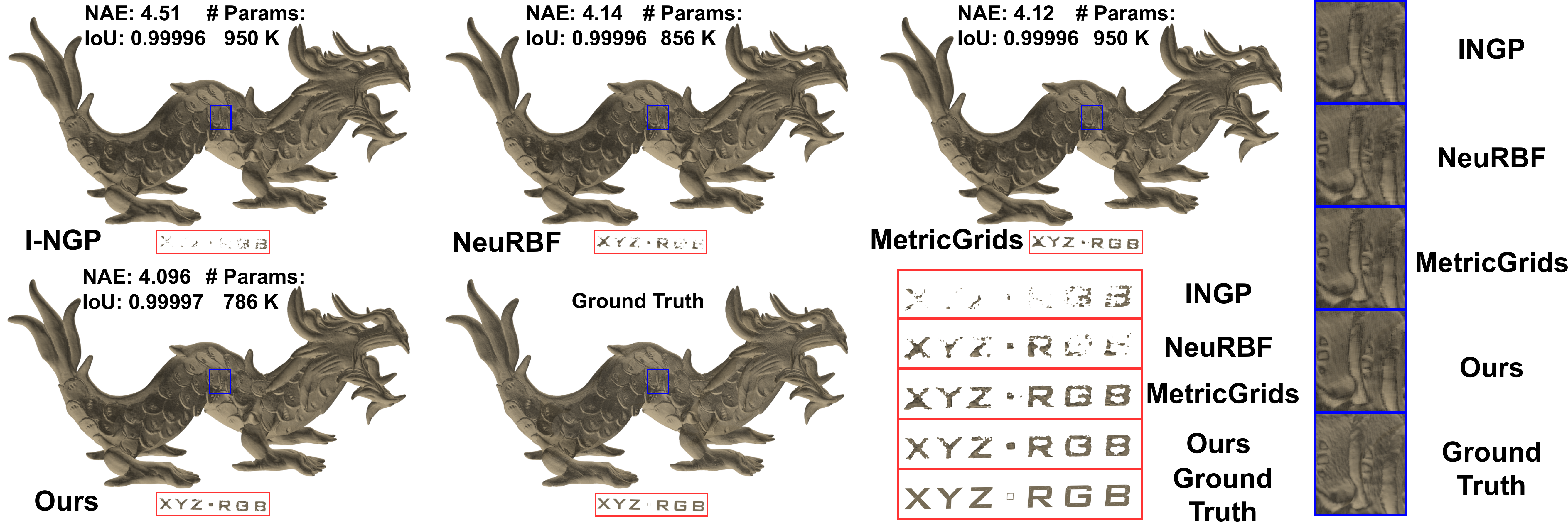}
\caption{
RIM-Hash uses 786K trainable parameters, compared with 856K for NeuRBF and 950K for I-NGP and MetricGrids, while maintaining comparable geometric fidelity in IoU and NAE. The zoomed-in regions further show that this parameter reduction does not introduce noticeable degradation in fine surface and texture details.
Best viewed digitally with zoom.
}
\label{Fig:SDF_XYZ_Dragon}
\end{figure}

\textbf{Kodak Dataset.}
We first evaluate on the Kodak dataset~\citep{franzen_kodak_2013}, which contains 24 images at a resolution of $768\times512$, using PSNR and SSIM~\citep{1284395}. As shown in \Cref{tab:KodakResults}, RIM-Hash achieves the best average PSNR and SSIM, exceeding MetricGrids by $1.07$ dB with fewer parameters. It also ranks first on 22/24 images in PSNR and 21/24 images in SSIM (\Cref{fig:KodakPerImage}, Appendix~\ref{app:KodakPerImage}), demonstrating gains on the vast majority of images.
We also compare RIM-Hash with Gaussian-primitive-based representations~\citep{kerbl20233d,zhang2024gaussianimage,li2026gaussianimage++,Pan_2026_CVPR}, RIM-Hash reaches 58.08~dB with 528K parameters, only $17.46\%$ of GaussianImage++.
\begin{wrapfigure}[34]{r}{0.48\columnwidth}
\centering
\vspace{0.2cm}
\captionof{table}{{High-budget reconstruction on Pluto.}}
\label{tab:overparam}
\resizebox{\linewidth}{!}{
\begin{tabular}{lccc}
\toprule
\rowcolor{mygray}
Method & Params & FP PSNR & 8-bit PSNR \\
\midrule
MetricGrids & 271.98M & 67.49 & 67.53 \\
\textbf{RIM-Hash} & 302.57M & \textbf{88.23} & \textbf{104.58} \\
\bottomrule
\end{tabular}}
\centering
\captionof{table}{3D SDF fitting. RIM-Hash reduces the trainable parameter count by 17.3\% relative to I-NGP and MetricGrids while preserving comparable geometric fidelity in IoU and NAE.}
\label{tab:SDFResults}
\resizebox{\linewidth}{!}{
\begin{tabular}{c*{3}{c}}
\toprule
\rowcolor{mygray}
Method & IOU $\uparrow$ & NAE $\downarrow$  & Params $\downarrow$ \\
\midrule
NGLOD~{\fontsize{6}{6}\selectfont \textcolor{Mygray}{CVPR~\citeyear{takikawa2021nglod}}}
& {0.99644} & 4.64  & 10.15M \\
I-NGP~~{\fontsize{6}{6}\selectfont \textcolor{Mygray}{TOG~\citeyear{muller2022instant}}}
& {0.99991} & 3.42  & 950K \\
NeuRBF~{\fontsize{6}{6}\selectfont \textcolor{Mygray}{ICCV~\citeyear{chen2023neurbf}}}
& 0.99988 & {3.20}  & {856K} \\
MetricGrids~{\fontsize{6}{6}\selectfont \textcolor{Mygray}{CVPR~\citeyear{wang2025metricgrids}}}
& {0.99991} & {3.09}  & 950K \\
Ours
& ${0.99992}$ & ${3.02}$  & $\mathbf{786K}$ \\
\bottomrule
\end{tabular}
}
\includegraphics[width=0.46\textwidth]{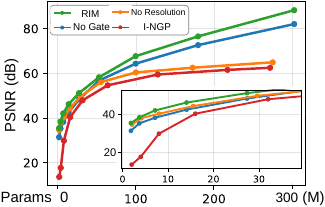}
\captionof{figure}{Controlled RIM ablation on Pluto. Geometric Schedule replaces only the RIM-selected resolutions; Uniform Gates replaces only the RIM gate allocation. All other architecture and training settings are identical.
}
\label{fig:ComponentWiseAblation}
\end{wrapfigure}

\textbf{Gigapixel Natural Images. }
To evaluate scalability, we conduct experiments on three gigapixel natural images: \emph{Pluto}, \emph{Tokyo}, and \emph{Girl With a Pearl Earring} (Girl). These 
images require representing fine spatial details over extremely large resolutions, making them substantially more challenging than standard-resolution image fitting benchmarks.
We compare against Instant-NGP~\citep{muller2022instant}, NeuRBF~\citep{chen2023neurbf}, and MetricGrids~\citep{wang2025metricgrids} under various parameter budgets. \Cref{Fig:ResultsGigaTradoff} illustrates the PSNR--parameter trade-off across the three images. Our method consistently achieves a stronger Pareto frontier than the baselines, indicating that the proposed RIM-Hash improves parameter efficiency at scale. 
{This advantage also persists under a
finest-resolution-matched I-NGP comparison on Pluto,
where the geometric growth factor is extensively tuned
(Appendix~\ref{app:pluto_resolution_sweep}).}
The gains are especially pronounced in the high-fidelity regime, where uniformly allocated hash grids become increasingly inefficient due to uneven frequency and spatial band-information across the image. 
Detailed numerical results are provided in Appendix~\ref{app:giga_results}. On the Tokyo image, our method matches the low-budget MetricGrids result using only $11.43\%$ of its parameters. On the Girl image, at comparable model scale, our method reaches $49.49$ dB, improving over MetricGrids by $12.43$ dB.
These results indicate that adaptive resolution allocation becomes increasingly effective as image scale and frequency complexity increase.
{Additional experiments across three independent random
seeds on Girl and Pluto demonstrate stable reconstruction
performance across different parameter budgets
(Appendix~\ref{app:seed_stability}). Furthermore, a frequency-resolved MSE analysis on
Girl and Pluto demonstrates consistent improvements
across all evaluated frequency bands, with particularly
pronounced reductions at intermediate frequencies
(Appendix~\ref{app:frequency_analysis}).}

{\textbf{Remark 1 (High-budget regime)} Following Instant-NGP~\citep{muller2022instant}, we evaluate a broad range of parameter budgets, including over-parameterized settings where model parameters exceed signal values. As shown in \Cref{tab:overparam}, RIM-Hash achieves over 104 dB on Pluto after 8-bit quantization, while the strongest baseline remains near 67.5 dB, demonstrates that increasing model capacity alone does not guarantee near-lossless reconstruction; effective capacity allocation remains critical.}

\textbf{Whole Slide Images. }
\label{sec:wsi}
Whole-slide images (WSIs) are gigapixel histopathology images used in clinical diagnosis. As shown in \Cref{tab:wsi_results}, RIM-Hash provides a consistently stronger parameter--fidelity trade-off than the compared hash-grid baselines. At the smallest model scale, RIM-Hash achieves 41.07~dB with 15.73M trainable parameters, matching the approximately 95M-parameter I-NGP and MetricGrids models, which obtain 40.97~dB and 41.06~dB, respectively. At the largest evaluated scale, RIM-Hash reaches 44.63~dB with 237.35M parameters, outperforming the 390.01M-parameter MetricGrids model by 1.60~dB while using 39.1\% fewer parameters. 
These results demonstrate that RIM-Hash improves the parameter--fidelity trade-off for spatially heterogeneous WSI signals.

\textbf{3D Signed Distance Fields. }
We further evaluate whether the parameter-efficiency gains of RIM-Hash extend from 2D signals to 3D geometry using seven SDFs from the Stanford 3D Scanning Repository. SDFs provide a natural setting for this evaluation because their informative high-frequency variations are concentrated near object surfaces and high-curvature regions, where selective capacity allocation can reduce redundant hash-grid parameters. As shown in \Cref{tab:SDFResults}, RIM-Hash uses only 786K trainable parameters, $17.3\%$ fewer than I-NGP and MetricGrids (950K), while maintaining comparable IoU and NAE. This quantitative result is consistent with the qualitative comparison on the XYZ Dragon in \Cref{Fig:SDF_XYZ_Dragon}, where the reduced-parameter RIM-Hash representation retains fine surface structures and local geometric details comparable to those of the larger baselines. These results demonstrate that RIM-guided capacity allocation reduces redundant representation capacity without sacrificing geometric fidelity, extending the parameter-efficiency benefit of RIM-Hash from 2D images to 3D implicit geometry. {Under a matched parameter budget (949K vs. 950K),
RIM-Hash further reduces the average NAE from
$3.09^\circ$ to $2.98^\circ$ compared with MetricGrids.
Additional per-object comparisons and detailed results
are provided in Appendix~\ref{app:SDFDetailedResults}. }
\section{Ablation Study}
\vspace{-0.3cm}
\label{sec:ablation}
We conduct a component-wise ablation to isolate the effect of the two main allocation mechanisms in RIM-Hash: the adaptive resolution schedule and the block-wise gates. 
All variants use the same decoder, number of levels, feature dimension, and training protocol; only the specified component is removed.
\Cref{fig:ComponentWiseAblation} reports the PSNR--parameter trade-off on the Pluto image. 
The gates provide the largest gain in the small-hash-table regime, where collisions are severe, and capacity must be selectively assigned to informative spatial blocks. 
As the hash-table budget increases and collisions become less dominant, the adaptive resolution schedule becomes more critical, since the main limitation shifts from collision avoidance to allocating resolution across frequency bands. 
The full RIM-Hash model consistently gives the best Pareto frontier, showing that the two mechanisms are complementary. 
We defer the full ablation suite, including the collision-survival factor, fallback vector, block size, and candidate resolutions, to Appendix~\ref{app:FullAblationStudy}.
\vspace{-0.3cm}
\section{Conclusion}
\vspace{-0.1cm}
We presented RIM-Hash, a signal-adaptive multiresolution hash encoding framework for efficient implicit neural representations. RIM-Hash estimates block-wise band-information, models collision-induced information loss through the collision-survival factor, selects the resolution schedule, and initializes trainable block-wise hash-access gates. Experiments on natural images, gigapixel images, whole-slide images, and 3D SDFs show that RIM-Hash improves the parameter--fidelity trade-off over strong INR baselines, indicating that retrievable information is an effective criterion for efficient hash-grid design. We discuss limitations and future work in the Appendix~\ref{App:LimitationFutureWork} due to space constraints.

\subsection*{AI use statement}



Generative AI tools, including ChatGPT, were used for language editing and to assist with code implementation. All AI-assisted code was reviewed, edited, and tested for correctness by at least one author. The authors take full responsibility for the final manuscript and implementation.

\section*{Ethics Statement}
All WSI datasets used in this work are publicly available and were obtained from open-access websites. The usage of these datasets strictly follows the terms and conditions set by the dataset providers and adheres to established academic and research community standards. No personally identifiable information or sensitive patient data is involved.

\section*{Reproducibility Statement}
We have taken steps to ensure our results are reproducible. All model and algorithmic details, training procedures, hyperparameters, evaluation protocols, and metrics are specified in the main text. The appendix provides complete proofs, implementation notes, ablations, and additional qualitative results. An anonymized GitHub repository (\href{https://anonymous.4open.science/r/Retrievable-Information-Maximization-FCCD/README.md}{anonymous.4open.science/r/Retrievable-Information-Maximization-FCCD}) contains the source code and configuration files. All datasets used in our experiments are publicly available.
\clearpage
\bibliography{iclr2027_conference}
\bibliographystyle{iclr2027_conference}

\clearpage
\appendix
\startcontents[appendix]

\section*{Appendix Contents}
\begingroup
\setcounter{tocdepth}{1}
\printcontents[appendix]{}{1}{}
\endgroup
\clearpage
\section{Comprehensive Related Work}
\label{app:comprehensive_related_work}
\paragraph{Coordinate-based implicit neural representations.}
Implicit neural representations parameterize continuous signals by mapping coordinates to signal values using neural networks~\citep{sitzmann2020implicit,tancik2020fourier,sun2024recent}. Early INR models commonly rely on multilayer perceptrons, but such networks tend to learn low-frequency components before high-frequency details, a phenomenon often described as spectral bias~\citep{sitzmann2020implicit}. A large body of work improves high-frequency fitting by modifying the input representation or the network architecture. Fourier feature mappings encode coordinates with sinusoidal bases to improve the learning of high-frequency functions~\citep{tancik2020fourier}, while periodic activations and related nonlinearities further improve the representation of oscillatory signals~\citep{sitzmann2020implicit,liu2024finer,ramasinghe2022beyond,saragadam2023wire}. Other approaches modify coordinate parameterizations or increase model capacity through alternative network families~\citep{wang2021spline,landgraf2022pins,liu2025kan}. These methods improve the expressiveness and optimization behavior of coordinate-based INRs, but they do not directly address how explicit grid capacity should be allocated when the representation is stored in hash tables.

\paragraph{Grid-based and hybrid neural representations.}
Learnable feature grids provide an efficient alternative to purely implicit MLP representations. In these methods, a coordinate queries nearby grid entries by interpolation, and the resulting feature vector is passed to a lightweight decoder~\citep{liu2020neural,muller2022instant}. Such hybrid representations substantially accelerate optimization because much of the signal information is stored explicitly in the grid. Many data structures have been proposed to improve scalability, including 2D feature planes~\citep{reiser2023merf}, sparse octrees~\citep{yang2023tinc,yu2021plenoctrees}, and hyperplane decompositions~\citep{chan2022efficient,fridovich2023k,shue20233d,shi2024improved}. Multiresolution hash-grid encoding is especially effective because it stores multiscale features in compact hash tables, allowing fast lookup while controlling memory usage~\citep{muller2022instant}. However, hash collisions create a capacity-sharing mechanism: multiple spatial locations may map to the same hash table entry, limiting their independent key-specific retrievability.

\paragraph{Hash-grid design and collision-aware capacity allocation.}
Most existing hash-grid methods use manually specified design choices, including the number of levels, table sizes, and geometric growth rates of grid resolutions~\citep{muller2022instant,dai2026characterizing}. These choices are usually data-agnostic and do not explicitly account for how the target signal is distributed across resolutions or how hash collisions affect key-specific retrievability. Consequently, a fixed geometric schedule may over-allocate capacity to frequency bands with little information while under-allocating capacity to informative bands or regions. Our method addresses this gap by modeling collision-induced information degradation and using it to guide resolution selection and spatial activation in multiresolution hash encoding.

\section{Proof of Proposition~\ref{prop:rim_collision_factor}}
\label{app:proof_rim_collision_factor}
\begin{proof}
Fix any block $b$, level $\ell$, and frequency band
$f_{(k)}\in\mathcal F_\ell$. Under the collision--erasure surrogate, $\widehat Y_{b,\ell,k}=Y_{b,k}$ when $R_{b\ell}=1$, whereas $\widehat Y_{b,\ell,k}$ is a fixed erasure symbol when $R_{b\ell}=0$.  Since successful retrieval and erasure are distinguishable under the surrogate, $R_{b\ell}$ is determined by $\widehat Y_{b,\ell,k}$. Hence,
\begin{align}
I(Y_{b,k};\widehat Y_{b,\ell,k})
&=
I(Y_{b,k};\widehat Y_{b,\ell,k},R_{b\ell}) \\
&=
I(Y_{b,k};R_{b\ell})
+
I(Y_{b,k};\widehat Y_{b,\ell,k}\mid R_{b\ell}).
\end{align}
By Equation~(12), $R_{b\ell}$ is independent of $Y_{b,k}$, so
$I(Y_{b,k};R_{b\ell})=0$. Moreover,
\[
I(Y_{b,k};\widehat Y_{b,\ell,k}\mid R_{b\ell}=1)
=
H(Y_{b,k}),
\]

because successful retrieval preserves $Y_{b,k}$ exactly, while

\[
I(Y_{b,k};\widehat Y_{b,\ell,k}\mid R_{b\ell}=0)=0,
\]

because the erasure output is constant. Therefore,

\[
I(Y_{b,k};\widehat Y_{b,\ell,k})
=
\mathbf g_{\ell b}q(\alpha_\ell)H(Y_{b,k}).
\]
Similarly,
\begin{align}
H(\widehat Y_{b,\ell,k}\mid R_{b\ell})
&=
\Pr(R_{b\ell}=1)H(Y_{b,k})
+
\Pr(R_{b\ell}=0)\cdot 0 \\
&=
\mathbf g_{\ell b}q(\alpha_\ell)H(Y_{b,k}),
\end{align}

where independence of $R_{b\ell}$ and $Y_{b,k}$ is used again.
Hence,

\[
I(Y_{b,k};\widehat Y_{b,\ell,k})
=
H(\widehat Y_{b,\ell,k}\mid R_{b\ell}),
\]
which proves the proposition.
\end{proof}

\section{Derivation of the Collision-Survival Factor}
\label{app:collision_survival}

Let \(K\sim\operatorname{Poisson}(\alpha)\) denote the number of collision keys for a routed key. Under the collision--erasure surrogate, one of the \(K+1\) colliding keys remains retrievable. Hence, the survival probability of a routed key is
\begin{align}
q(\alpha)
&=
\mathbb E\!\left[\frac{1}{K+1}\right] \\
&=
\sum_{k=0}^{\infty}
\frac{1}{k+1}
e^{-\alpha}\frac{\alpha^k}{k!} \\
&=
\frac{e^{-\alpha}}{\alpha}
\sum_{k=0}^{\infty}
\frac{\alpha^{k+1}}{(k+1)!} \\
&=
\frac{1-e^{-\alpha}}{\alpha}.
\end{align}
For \(\alpha=0\), we define \(q(0)=1\) by continuity.

\section{Proof of Theorem~\ref{thm:exact_gate_update}}
\label{app:proof_gate_update}

\begin{proof}
The proof has two parts. Part 1 establishes the structure of the solution, \textit{i.e.} there exists a global maximizer that is binary except possibly at one coordinate. This reduces the vector optimization problem to a one-dimensional maximization over the total gate mass. Part 2 shows how to locate this optimal mass efficiently.

Fix a level $\ell$ with assigned frequency segment $\mathcal F_\ell$
instantiated at resolution $N_\ell$, and abbreviate
\[
J_b \equiv J_b(\mathcal F_\ell),\qquad
\kappa\equiv\kappa_\ell,\qquad
T\equiv T_\ell.
\]

Let $\pi$ order the blocks by nonincreasing assigned block information and write

\[
\mathcal J_{(i)}\equiv \mathcal J_{\pi(i)},
\qquad
\mathcal J_{(1)}\ge \cdots \ge \mathcal J_{(B)}\ge 0.
\]
Define the prefix sums
\[
P_m\equiv \sum_{i=1}^m \mathcal J_{(i)},
\qquad
P_0=0.
\]
The level-wise gate objective is
\[
J_\ell(\mathbf g_\ell)
=
q\!\left(\frac{\kappa G(\mathbf g_\ell)}{T}\right)
\sum_{b=1}^B \mathbf g_{\ell b}\mathcal J_b .
\]
After extending the collision factor continuously to the origin by $q(0)=\lim_{\alpha\to0^+}q(\alpha)=1$, the objective is continuous on the compact feasible set $[0,1]^B$. Hence a global maximizer exists.

\medskip
\noindent\textbf{Part 1: structure of the solution.}
For any fixed gate mass $G\in[0,B]$, the collision factor $q(\kappa G/T)$ is constant. Therefore, among all gates with mass $G$, maximizing $J_\ell$ is equivalent to the linear program
\begin{equation}
\max_{\mathbf g\in[0,1]^B}
\sum_{b=1}^B \mathbf g_b\mathcal J_b
\qquad
\mathrm{s.t.}
\qquad
\sum_{b=1}^B \mathbf g_b=G .
\label{eq:fixed_mass_lp}
\end{equation}

Equivalently, we minimize $-\sum_b \mathbf g_b\mathcal J_b$ over the same
polytope. The Lagrangian is

\[
\mathcal L(\mathbf g,\lambda,\boldsymbol\mu,\boldsymbol\nu)
=
-\sum_{b=1}^B \mathbf g_b\mathcal J_b
+
\lambda\left(\sum_{b=1}^B \mathbf g_b-G\right)
-
\sum_{b=1}^B \mu_b \mathbf g_b
+
\sum_{b=1}^B \nu_b(\mathbf g_b-1),
\]
where $\mu_b,\nu_b\ge 0$. The KKT conditions are
\[
-\mathcal J_b+\lambda-\mu_b+\nu_b=0,
\qquad
\mu_b \mathbf g_b=0,
\qquad
\nu_b(\mathbf g_b-1)=0 .
\]
Thus any optimum of the fixed-mass problem satisfies

\[
\mathbf g_b=1 \Rightarrow \mathcal J_b\ge \lambda,
\qquad
0<\mathbf g_b<1 \Rightarrow \mathcal J_b=\lambda,
\qquad
\mathbf g_b=0 \Rightarrow \mathcal J_b\le \lambda .
\]

Hence, an optimal fixed-mass gate can be chosen with a threshold structure, blocks with larger $J_b$ are activated first, with at most one fractional gate.

Because the blocks are sorted so that $\mathcal J_{(1)}\ge \cdots \ge \mathcal J_{(B)}$, an optimal fixed-mass solution is obtained by filling blocks in this order. For
$G\in[0,B]$, write
\[
m=\lfloor G\rfloor,
\qquad
\theta=G-m .
\]
If $m<B$, one such optimizer is
\[
\mathbf g_{\pi(i)}(G)
=
\begin{cases}
1, & i\le m,\\
\theta, & i=m+1,\\
0, & i>m+1.
\end{cases}
\]
If $m=B$, all gates are equal to one. When there are ties among the $\mathcal J_b$, the fixed-mass optimizer need not be unique; however, the mass assigned to tied blocks can be rearranged without changing the objective value. Therefore, there always exists an optimal fixed-mass gate with at most one fractional coordinate.

The optimal value of the fixed-mass problem is

\[
H_\ell(G)
=
P_m+(G-m)\mathcal J_{(m+1)},
\qquad
G\in[m,m+1],
\qquad
m=0,\ldots,B-1,
\]

with $H_\ell(B)=P_B$. Therefore, the original vector problem is equivalent
to the scalar problem

\begin{equation}
G_\ell^\star
\in
\arg\max_{0\le G\le B}
\mathcal{F}_\ell(G),
\qquad
\mathcal{F}_\ell(G)
\triangleq
q\!\left(\frac{\kappa G}{T}\right)H_\ell(G).
\label{eq:scalar_gate_mass_problem}
\end{equation}

The greedy fill at any maximizing mass $G_\ell^\star$ is consequently a global maximizer of the original gate-update problem.

\medskip
\noindent\textbf{Part 2: locating the optimal gate mass.}
It remains to solve the scalar problem in \Cref{eq:scalar_gate_mass_problem}. On the interval $G\in[m,m+1]$, $m=0,\ldots,B-1$, define
\[
C_m
\triangleq
P_m-m\mathcal J_{(m+1)}
=
\sum_{i=1}^m
\bigl(\mathcal J_{(i)}-\mathcal J_{(m+1)}\bigr)
\ge 0.
\]
Then
\[
H_\ell(G)
=
P_m+(G-m)\mathcal J_{(m+1)}
=
C_m+\mathcal J_{(m+1)}G .
\]
Pass to the load variable
\[
\alpha=\frac{\kappa G}{T},
\qquad
\alpha_m=\frac{\kappa m}{T}.
\]
On the interval
$\alpha\in[\alpha_m,\alpha_{m+1}]$, define
\[
\widetilde F_m(\alpha)
\triangleq
\mathcal{F}_\ell\!\left(\frac{T\alpha}{\kappa}\right).
\]
Using $\alpha q(\alpha)=1-e^{-\alpha}$, we obtain
\[
\widetilde F_m(\alpha)
=
C_m q(\alpha)
+
\frac{T}{\kappa}\mathcal J_{(m+1)}(1-e^{-\alpha}).
\]
Moreover,
\[
q'(\alpha)
=
\frac{(\alpha+1)e^{-\alpha}-1}{\alpha^2}
=
-e^{-\alpha}\psi(\alpha),
\qquad
\psi(\alpha)
\triangleq
\frac{e^\alpha-1-\alpha}{\alpha^2},
\]

with the continuous extension $\psi(0)=1/2$. Therefore,
\[
\widetilde F_m'(\alpha)
=
e^{-\alpha}D_m(\alpha),
\]
where
\[
D_m(\alpha)
\triangleq
\frac{T}{\kappa}\mathcal J_{(m+1)}
-
C_m\psi(\alpha).
\]
Since $e^{-\alpha}>0$, the sign of
$\widetilde F_m'(\alpha)$ is exactly the sign of $D_m(\alpha)$.

We now show that the derivative sign can change at most once over the entire interval $[0,B]$. First, $\psi$ is strictly increasing on $[0,\infty)$ because
\[
\psi(\alpha)
=
\sum_{k\ge 2}\frac{\alpha^{k-2}}{k!}.
\]
Hence, for fixed $m$, $D_m(\alpha)$ is nonincreasing in $\alpha$.

Second, the derivative-sign term can only decrease when passing from one unit interval to the next. Indeed, for $m=0,\ldots,B-2$,
\[
\mathcal J_{(m+2)}\le \mathcal J_{(m+1)}
\]
and
\[
C_{m+1}
=
P_{m+1}-(m+1)\mathcal J_{(m+2)}
=
C_m
+
(m+1)\bigl(\mathcal J_{(m+1)}-\mathcal J_{(m+2)}\bigr)
\ge C_m .
\]

Therefore, for every $\alpha\ge 0$,

\[
D_{m+1}(\alpha)
=
\frac{T}{\kappa}\mathcal J_{(m+2)}
-
C_{m+1}\psi(\alpha)
\le
\frac{T}{\kappa}\mathcal J_{(m+1)}
-
C_m\psi(\alpha)
=
D_m(\alpha).
\]
Thus the derivative-sign term is nonincreasing both within each interval and across adjacent intervals. Consequently, $\mathcal{F}_\ell$ is globally unimodal on $[0,B]$: it increases while the derivative sign is positive, decreases after the derivative sign becomes negative, and if the sign changes at a breakpoint, that breakpoint is a maximizer.

The optimal mass can therefore be located by scanning the intervals from left to right and performing at most one bisection. For each $m=0,\ldots,B-1$, compute the endpoint loads
\[
\alpha_m=\frac{\kappa m}{T},
\qquad
\alpha_{m+1}=\frac{\kappa(m+1)}{T}.
\]
There are three cases. If
\[
D_m(\alpha_m)\le 0,
\]
then $\mathcal{F}_\ell$ is nonincreasing to the right of $G=m$. Since the scan has not found an earlier sign change, $G_\ell^\star=m$ is a global maximizer. If

\[
D_m(\alpha_m)>0
\qquad\text{and}\qquad
D_m(\alpha_{m+1})<0,
\]

then the unique maximizer lies in the interior of this interval. It is the unique root of

\[
D_m(\alpha)=0,
\]
or equivalently,
\[
C_m\bigl(e^\alpha-1-\alpha\bigr)
=
\frac{T}{\kappa}\mathcal J_{(m+1)}\alpha^2 .
\]
The unique root is computed to any prescribed accuracy by bisection on $[\alpha_m,\alpha_{m+1}]$, and the corresponding optimal gate mass is
\[
G_\ell^\star=\frac{T}{\kappa}\alpha^\star .
\]

If
\[
D_m(\alpha_m)>0
\qquad\text{and}\qquad
D_m(\alpha_{m+1})=0,
\]
then $\mathcal{F}_\ell$ is nondecreasing on $[m,m+1]$ and nonincreasing immediately after the breakpoint, so $G_\ell^\star=m+1$ is a global maximizer.

If none of these cases occurs, then $D_m(\alpha_{m+1})>0$, so $\mathcal{F}_\ell$ is increasing throughout the current interval and the scan proceeds to the next interval. If the scan reaches the end without finding a sign change, then $\mathcal{F}_\ell$ is nondecreasing on all of $[0,B]$, and $G_\ell^\star=B$ is a global maximizer.

Finally, by Part 1, the greedy fill at mass $G_\ell^\star$ globally solves the original gate-update problem: with $m^\star=\lfloor G_\ell^\star\rfloor$, activate the $m^\star$ most informative blocks, assign the fractional remainder $G_\ell^\star-m^\star$ to the next block if $m^\star<B$, and deactivate the rest. If $G_\ell^\star$ is an integer, the fractional case is vacuous; if $m^\star=B$, every block is active. This proves the theorem.
\end{proof}

\section{Resolution-Schedule Update via Dynamic Programming}
\label{app:resolution_schedule_update}

This section provides the complete derivation of the resolution-schedule update introduced in \Cref{sec:block_gate_optimization}. Once the block-wise gates are fixed, selecting the resolution schedule reduces to an ordered segmentation problem over the candidate frequency bands. The resulting subproblem can be solved exactly by dynamic programming.

Recall the ordered candidate resolutions
\begin{equation}
N_{(1)} < N_{(2)} < \cdots < N_{(K)},
\end{equation}
with corresponding ordered frequency bands
\(f_{(1)},\ldots,f_{(K)}\). A valid \(L\)-level schedule is represented
by cut indices
\begin{equation}
0=k_0<k_1<\cdots<k_L=K.
\label{eq:app_schedule_cuts}
\end{equation}
Under this schedule, level \(\ell\) receives the contiguous segment
\begin{equation}
\mathcal{F}_\ell
=
\mathcal{F}_{(k_{\ell-1}:k_\ell)}
=
\left\{
f_{(k_{\ell-1}+1)},\ldots,f_{(k_\ell)}
\right\},
\label{eq:app_selected_segment}
\end{equation}
and is instantiated at resolution
\begin{equation}
N_\ell=N_{(k_\ell)}.
\label{eq:app_selected_resolution}
\end{equation}

For arbitrary indices \(0\le u<e\le K\), define the candidate segment
\begin{equation}
\mathcal{F}_{(u:e)}
\triangleq
\left\{
f_{(u+1)},\ldots,f_{(e)}
\right\}.
\label{eq:app_candidate_segment}
\end{equation}
If this segment is assigned to level \(\ell\), the level is instantiated at the endpoint resolution \(N_{(e)}\), which is the smallest candidate resolution whose Nyquist limit covers all bands in
\(\mathcal{F}_{(u:e)}\).

Let \(\kappa_{\ell,e}>0\) denote the effective number of hash keys contributed by a fully active block when level \(\ell\) is instantiated at resolution \(N_{(e)}\). Under the fixed gate vector
\[
\mathbf g_\ell
=
(\mathbf g_{\ell1},\ldots,\mathbf g_{\ell B}),
\]
the resulting effective load factor is
\begin{equation}
\alpha_{\ell,e}(\mathbf g_\ell)
\triangleq
\frac{\kappa_{\ell,e}}{T_\ell}
\sum_{b=1}^{B}\mathbf g_{\ell b}.
\label{eq:app_candidate_load}
\end{equation}
Once the final endpoint \(k_\ell\) has been selected, the level-wise quantities used in \Cref{eq:rim_load,eq:rim_level_objective} satisfy
\begin{equation}
\kappa_\ell=\kappa_{\ell,k_\ell},
\qquad
\alpha_\ell(\mathbf g_\ell)
=
\alpha_{\ell,k_\ell}(\mathbf g_\ell).
\label{eq:app_selected_load}
\end{equation}

For block \(b\), the information contained in
\(\mathcal{F}_{(u:e)}\) is
\begin{equation}
\mathcal{J}_b(\mathcal{F}_{(u:e)})
=
\sum_{k=u+1}^{e}
\mathfrak{I}_b(f_{(k)}).
\label{eq:app_candidate_block_information}
\end{equation}
Extending \Cref{eq:rim_level_objective} to a candidate segment, the retrievable information obtained by assigning
\(\mathcal{F}_{(u:e)}\) to level \(\ell\) is
\begin{equation}
J_\ell(
\mathbf g_\ell;
\mathcal{F}_{(u:e)}
)
=
q\!\left(
\alpha_{\ell,e}(\mathbf g_\ell)
\right)
\sum_{b=1}^{B}
\mathbf g_{\ell b}\,
\mathcal{J}_b(\mathcal{F}_{(u:e)}).
\label{eq:app_candidate_segment_score}
\end{equation}
Equivalently,
\begin{equation}
J_\ell(
\mathbf g_\ell;
\mathcal{F}_{(u:e)}
)
=
q\!\left(
\frac{\kappa_{\ell,e}}{T_\ell}
\sum_{b=1}^{B}\mathbf g_{\ell b}
\right)
\sum_{b=1}^{B}
\mathbf g_{\ell b}\,
\mathcal{J}_b(\mathcal{F}_{(u:e)}).
\label{eq:app_candidate_segment_score_expanded}
\end{equation}
The score depends on both segment boundaries: \(u\) determines which frequency bands are assigned to the level, while \(e\) additionally determines the endpoint resolution and hence the effective load factor.

With the gates fixed, the resolution-schedule update is therefore
\begin{equation}
\max_{0=k_0<k_1<\cdots<k_L=K}
\sum_{\ell=1}^{L}
J_\ell\!\left(
\mathbf g_\ell;
\mathcal{F}_{(k_{\ell-1}:k_\ell)}
\right).
\label{eq:app_fixed_gate_schedule_problem}
\end{equation}
Thus, the fixed-gate subproblem partitions the \(K\) ordered candidate bands into \(L\) nonempty contiguous segments.

Let \(V(\ell,e)\) denote the maximum retrievable information obtained by assigning the first \(e\) candidate bands to the first \(\ell\) levels. The boundary conditions are
\begin{equation}
V(0,0)=0,
\qquad
V(0,e)=-\infty
\quad\text{for }e>0.
\label{eq:app_dp_boundary}
\end{equation}
A state \((\ell,e)\) is feasible only if
\begin{equation}
\ell\le e\le K-L+\ell,
\label{eq:app_feasible_dp_states}
\end{equation}
because each of the first \(\ell\) levels and each of the remaining \(L-\ell\) levels must receive at least one candidate band.

For a feasible state \((\ell,e)\), let \(u\) be the final cut point. The first \(\ell-1\) levels then receive the first \(u\) candidate bands, while level \(\ell\) receives \(\mathcal{F}_{(u:e)}\). The recurrence is
\begin{equation}
V(\ell,e)
=
\max_{\ell-1\le u<e}
\left\{
V(\ell-1,u)
+
J_\ell\!\left(
\mathbf g_\ell;
\mathcal{F}_{(u:e)}
\right)
\right\}.
\label{eq:app_resolution_dp}
\end{equation}
The recurrence in \Cref{eq:app_resolution_dp} is exact by Bellman's principle of optimality. To see this, consider an optimal partition associated with a feasible state \((\ell,e)\), and let \(u\) be its final cut point. Its objective value decomposes as 
\begin{equation}
\underbrace{
\sum_{j=1}^{\ell-1}
J_j\!\left(
\mathbf g_j;
\mathcal{F}_{(k_{j-1}:k_j)}
\right)
}_{\text{contribution of the first \(\ell-1\) levels}}
+
J_\ell\!\left(
\mathbf g_\ell;
\mathcal{F}_{(u:e)}
\right).
\label{eq:app_partition_decomposition}
\end{equation}
The prefix formed by the first \(\ell-1\) levels must itself be an optimal partition of the first \(u\) candidate bands. Otherwise, replacing it with a higher-scoring prefix would improve the complete partition without changing its final segment, contradicting optimality. Therefore, for a fixed final cut \(u\), the largest attainable objective value is
\begin{equation}
V(\ell-1,u)
+
J_\ell\!\left(
\mathbf g_\ell;
\mathcal{F}_{(u:e)}
\right).
\label{eq:app_fixed_predecessor_value}
\end{equation}

Conversely, every feasible predecessor \(u\) combines an optimal partition represented by \(V(\ell-1,u)\) with the nonempty final segment \(\mathcal{F}_{(u:e)}\), thereby forming a feasible partition for state \((\ell,e)\). Maximizing over all feasible final cuts therefore searches the complete set of valid partitions and yields \Cref{eq:app_resolution_dp}. Together with the boundary conditions in \Cref{eq:app_dp_boundary}, recursive application of this argument shows that \(V(L,K)\) is the optimal objective value of the fixed-gate schedule subproblem.

To recover a corresponding globally optimal schedule, store one
maximizing predecessor for each feasible state:
\begin{equation}
P(\ell,e)
\in
\operatorname*{arg\,max}_{\ell-1\le u<e}
\left\{
V(\ell-1,u)
+
J_\ell\!\left(
\mathbf g_\ell;
\mathcal{F}_{(u:e)}
\right)
\right\}.
\label{eq:app_dp_predecessor}
\end{equation}
Starting from the terminal state \((L,K)\), set \(k_L=K\) and recursively
recover the remaining cut indices according to
\begin{equation}
k_{\ell-1}
=
P(\ell,k_\ell),
\qquad
\ell=L,L-1,\ldots,1.
\label{eq:app_dp_backtracking}
\end{equation}
The resulting assignment is
\begin{equation}
\mathcal{F}_\ell
=
\mathcal{F}_{(k_{\ell-1}:k_\ell)},
\qquad
N_\ell=N_{(k_\ell)},
\qquad
\ell\in[L].
\label{eq:app_recovered_schedule}
\end{equation}
The candidate-segment scores can be evaluated efficiently using prefix
sums. For each block \(b\), define
\begin{equation}
S_{b,e}
\triangleq
\sum_{k=1}^{e}
\mathfrak{I}_b(f_{(k)}),
\qquad
S_{b,0}=0.
\label{eq:app_block_prefix_sum}
\end{equation}
The information contained in any candidate segment is then
\begin{equation}
\mathcal{J}_b(\mathcal{F}_{(u:e)})
=
S_{b,e}-S_{b,u}.
\label{eq:app_block_segment_prefix}
\end{equation}

For each level \(\ell\), define the gate-weighted prefix sum
\begin{equation}
\Gamma_{\ell,e}
\triangleq
\sum_{b=1}^{B}
\mathbf g_{\ell b}S_{b,e},
\qquad
\Gamma_{\ell,0}=0.
\label{eq:app_gate_weighted_prefix}
\end{equation}
\begin{figure}[t!]
\centering
\includegraphics[width=\linewidth]{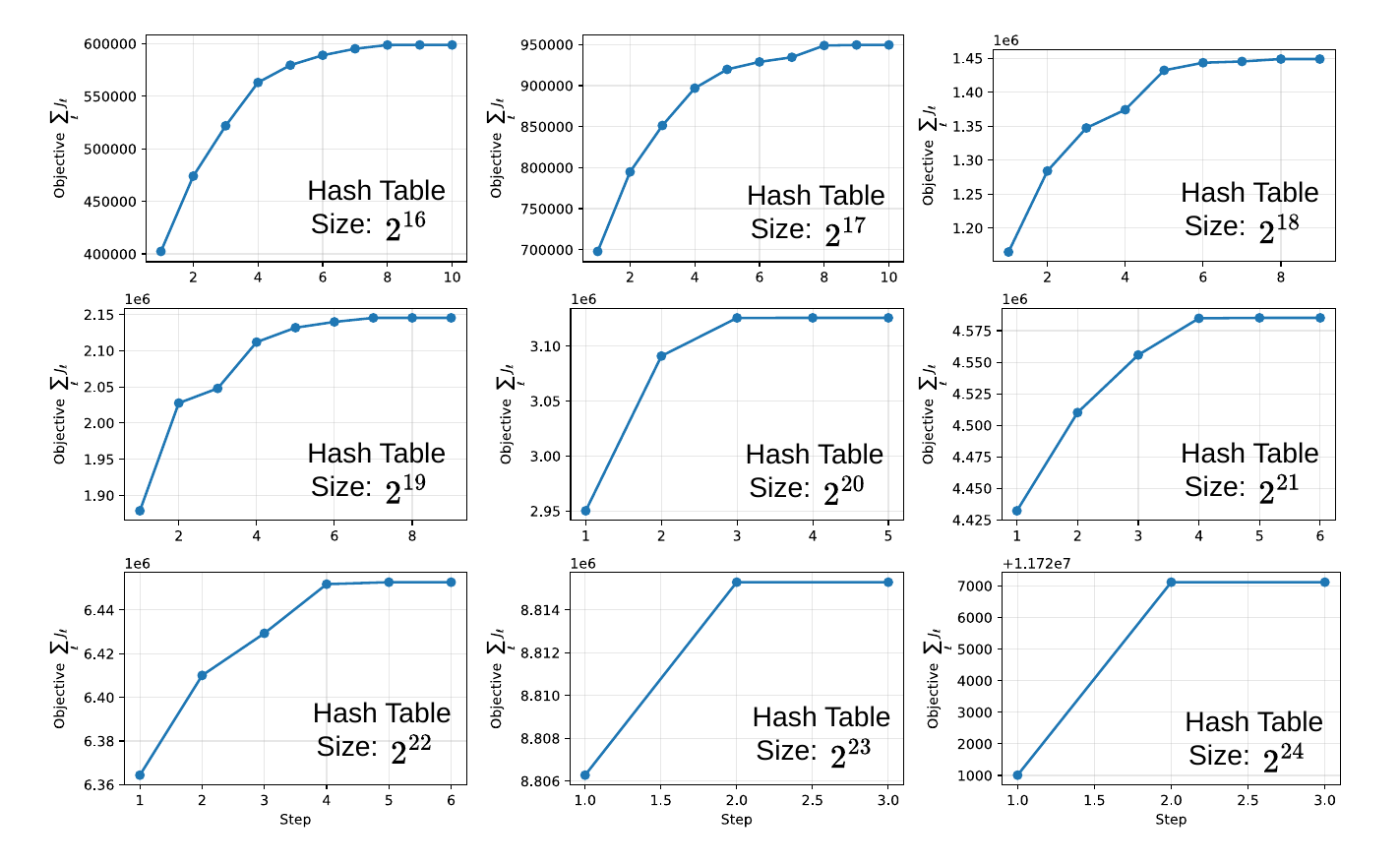}
\caption{Convergence behavior of RIM on the Girl image under different hash-table sizes. Each subplot reports the objective value $\sum_{\ell=1}^{L} J_\ell$ across RIM optimization steps for a fixed hash-table size, ranging from $2^{16}$ to $2^{24}$. Consistent with the monotonic ascent property of the alternating optimization, the objective is non-decreasing across iterations and rapidly reaches a plateau in all settings, demonstrating fast empirical convergence.}
\label{Fig:Girl_RIM_convergence}
\end{figure}

\begin{figure}[t!]
\centering
\includegraphics[width=\linewidth]{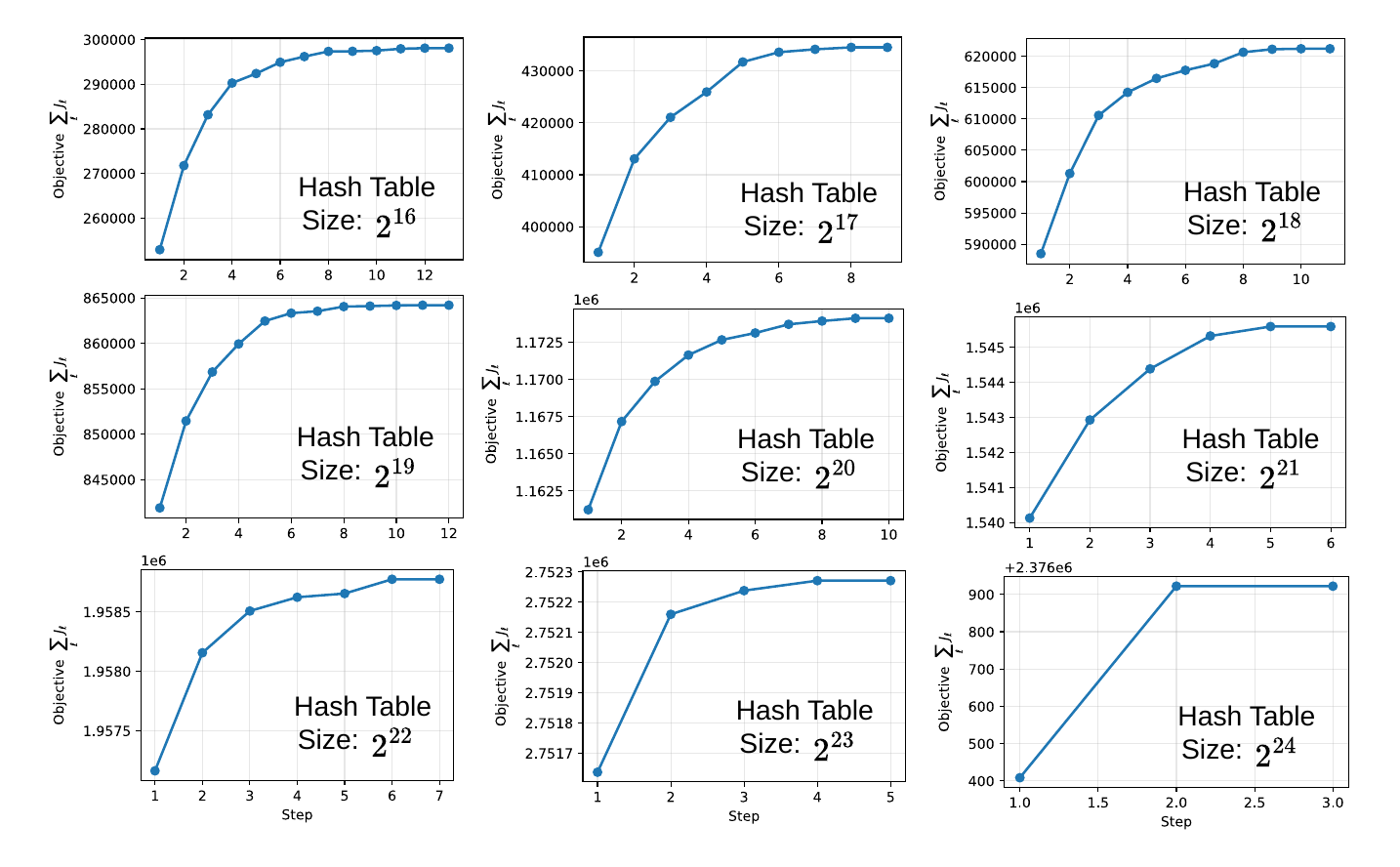}
\caption{Convergence behavior of RIM on the Pluto image under different hash-table sizes. Each subplot reports the objective value $\sum_{\ell=1}^{L} J_\ell$ across RIM optimization steps for a fixed hash-table size, ranging from $2^{16}$ to $2^{24}$. Consistent with the monotonic ascent property of the alternating optimization, the objective is non-decreasing across iterations and rapidly reaches a plateau in all settings, demonstrating fast empirical convergence.}
\label{Fig:Pluto_RIM_convergence}
\end{figure}

It follows that
\begin{equation}
\sum_{b=1}^{B}
\mathbf g_{\ell b}\,
\mathcal{J}_b(\mathcal{F}_{(u:e)})
=
\Gamma_{\ell,e}-\Gamma_{\ell,u}.
\label{eq:app_weighted_segment_information}
\end{equation}
Therefore, the candidate-segment score can be evaluated as
\begin{equation}
J_\ell(
\mathbf g_\ell;
\mathcal{F}_{(u:e)}
)
=
q\!\left(
\frac{\kappa_{\ell,e}}{T_\ell}
\sum_{b=1}^{B}\mathbf g_{\ell b}
\right)
\left(
\Gamma_{\ell,e}-\Gamma_{\ell,u}
\right).
\label{eq:app_constant_time_segment_score}
\end{equation}
Once the block-wise prefix sums, gate-weighted prefix sums, gate masses, and endpoint-dependent key counts have been computed, each DP transition can be evaluated in constant time. Thus, there is no need to explicitly materialize all \(O(LK^2)\) candidate-segment scores.

Computing the block-wise prefix sums in \Cref{eq:app_block_prefix_sum} requires \(O(BK)\) time. These quantities depend only on the target signal and can therefore be reused across the alternating-optimization iterations. For one fixed-gate schedule update, constructing the gate-weighted prefix sums in \Cref{eq:app_gate_weighted_prefix} requires \(O(LBK)\) time.

The dynamic program has \(O(LK)\) feasible states. Each state considers at most \(K\) predecessor indices, and each transition is evaluated in constant time using \Cref{eq:app_constant_time_segment_score}. Therefore, the dynamic-programming search requires
\begin{equation}
O(LK^2)
\end{equation}
time, and the complete fixed-gate schedule update requires
\begin{equation}
O(LBK+LK^2).
\end{equation}

The value and predecessor tables require \(O(LK)\) memory, while the block-wise and gate-weighted prefix sums require \(O(BK+LK)\) memory. Hence, the total memory complexity is
\begin{equation}
O(BK+LK).
\end{equation}
Backtracking requires \(O(L)\) additional time. Explicitly storing all candidate-segment scores would increase the memory cost to \(O(LK^2)\), but this is unnecessary because each score can be evaluated on demand.

\section{RIM-Hash Convergence}
\label{app:PseudocodeAndConvergence}
In this section, we verify the convergence behavior of the RIM algorithm by plotting the objective (RI) value across optimization steps under different hash-table sizes, as shown in \Cref{Fig:Girl_RIM_convergence} and \Cref{Fig:Pluto_RIM_convergence}. The objective is monotonically non-decreasing for all tested settings and rapidly stabilizes after a small number of iterations. This confirms that, regardless of the memory budget, each RIM update consistently improves or preserves the objective, which is consistent with the monotonic ascent property of the proposed optimization procedure.

\section{Experimental Setup and Wall-Clock Cost}
\label{app:experimental_setup}

Our implementation follows the training and evaluation protocol of MetricGrids~\citep{wang2025metricgrids} unless otherwise specified. All controlled hash-grid experiments use $L=16$ resolution levels with a feature dimension of $F=2$ per level. The interpolated features from all levels are concatenated and decoded by a three-layer MLP with two hidden layers of width 64 and ReLU activations, followed by a linear output layer. Consequently, the decoder maps the $LF=32$ dimensional hash-grid feature to RGB values for 2D image fitting and to a scalar value for SDF fitting. The same decoder architecture is used for all controlled hash-grid variants.
{For the hash-grid baselines, we follow the standard Instant-NGP resolution configuration, with a minimum resolution of $N_{\min}=16$ and the finest resolution is set to $N_{\max}=\max(H,W)/2$, where $H$ and $W$ denote the image dimensions. The intermediate resolutions follow a geometric progression, $N_\ell=\lfloor N_{\min}b^{\ell-1}\rfloor$, where $b=(N_{\max}/N_{\min})^{1/(L-1)}$. To rule out the possibility that the reported performance gains arise primarily from the I-NGP’s capped finest resolution rather than retrievable-information allocation, we conduct additional experiments in Appendix~\ref{app:pluto_resolution_sweep}, setting the I-NGP’s finest grid resolution to $N_{\max}=\max(h,w)$, matching the image resolution.}

\paragraph{Hash-Table Capacity.}{
For the large-scale capacity sweeps, we consider
per-level hash-table capacities
$T=2^m$, with $m\in\{18,20,22,24\}$.
All controlled hash-grid variants use $L=16$
levels and $F=2$ features per level.
We report the actual number of trainable
parameters rather than the nominal hash-table
capacity, accounting for resolution-dependent
table sizes, decoder parameters, and, for
RIM-Hash, the trainable gate logits and
fallback features.}

Following MetricGrids, we optimize the network using Adam with $(\beta_1,\beta_2,\epsilon)=(0.9,0.99,10^{-15})$ and zero weight decay. For Kodak, gigapixel images, and WSIs, the initial learning rate is $10^{-3}$ and is cosine annealed to $10^{-5}$ over the full optimization horizon. We use the $\ell_2$ reconstruction loss for all 2D image-fitting experiments. For 3D SDF fitting, following the MetricGrids protocol, the initial learning rate is $10^{-4}$, cosine annealed to $10^{-5}$, and MAPE is used as the reconstruction loss. Each optimization step uses $2^{18}$ sampled coordinates. Kodak and SDF models are trained for $20{,}000$ optimization steps, while gigapixel images are trained for $35{,}000$ steps; WSIs use the same optimization protocol as the gigapixel-image experiments. The coordinate-sampling, interpolation, optimizer, learning-rate scheduling, and evaluation procedures otherwise follow MetricGrids. For every controlled comparison at a fixed parameter budget, the same sampled data, number of optimization steps, decoder, and evaluation points are used across methods.

For RIM-Hash, the resolution schedule selected during initialization remains fixed during signal fitting, whereas the hash-table embeddings, gate logits, level-wise fallback features, and decoder parameters are optimized jointly. For Kodak, we use $K=30$ candidate resolutions uniformly spaced in the frequency domain. For gigapixel natural images and WSIs, we use $K=200$ candidates to provide a sufficiently fine search space at substantially larger spatial resolutions.

For each candidate resolution $N_{(k)}$, we construct the corresponding low-pass signal $\mathbf{y}_{\leq f_{(k)}}$ using PyTorch resize operations. Specifically, the target image is first resized to the spatial resolution associated with $N_{(k)}$ using anti-aliased resizing and is then resized back to its original spatial resolution. The adjacent-band residual used in \Cref{eq:band_information} is subsequently computed as $\mathbf{y}_{\leq f_{(k)}}-\mathbf{y}_{\leq f_{(k-1)}},$ so that all band residuals are evaluated on the same pixel grid. All resizing operations are implemented as PyTorch tensor operations and executed directly on the GPU, making the band-information estimation procedure computationally lightweight.

We alternately update the block-wise gates and the resolution schedule until the retrievable-information objective converges. The resulting gates initialize the trainable gate logits used during reconstruction optimization.

Unless otherwise specified, we use a block side length of $16$ pixels for Kodak and $400$ pixels for gigapixel natural images and WSIs. Accordingly, each large 2D image is partitioned into non-overlapping $400\times400$ spatial blocks, with one hash-access gate for each block--level pair.

For the 3D experiments, the 2D blocks are replaced by volumetric cubes with a default side length of $8$, corresponding to $8\times8\times8$ voxels. Each cube has an independent gate at each hash-grid level. Hash features are queried using trilinear interpolation, and the remaining RIM operations---band-information estimation, collision-aware gate initialization, resolution selection, and joint reconstruction optimization---are extended dimension-wise to three dimensions.

We evaluate 2D fitting on the 24 images of the Kodak Lossless True Color
Image Suite, the \emph{Pluto}, \emph{Tokyo}, and \emph{Girl} gigapixel images, and all four ultra-high-resolution WSIs. Image coordinates are normalized to $[0,1]^2$. Reconstruction fidelity is evaluated using PSNR and SSIM. For Kodak, we report averages over all 24 images; for gigapixel images and WSIs, we report either individual results or the average over the corresponding WSI set, as specified in each table. PSNR and SSIM are computed directly from the floating-point reconstructions without quantizing the reconstructed signal.

We evaluate 3D fitting on seven objects from the Stanford 3D Scanning Repository. Coordinates are normalized to $[0,1]^3$. Following the MetricGrids SDF protocol, all compared methods use the same sampled training coordinates and evaluation points. We report intersection over union (IoU) and normal angular error (NAE).

For RIM-Hash, the reported model size includes all trainable parameters: hash-table embeddings, gate logits, level-wise fallback features, and decoder parameters. Quantities used only for RIM initialization, such as the estimated block-wise band-information and dynamic-programming tables, are non-trainable and are therefore excluded from the parameter count.

\begin{table}[]
\centering
\caption{Wall-clock optimization time, in seconds, for our method and
the baseline methods on Kodak, gigapixel-image, and SDF fitting. All
timings are measured on an NVIDIA RTX A6000 GPU.}
\label{tab:WallClockTime}
\begin{tabular}{cccccc}
\toprule
\rowcolor{mygray}
Data        & Kodak & Girl  & Tokyo & Pluto & SDF   \\ \midrule
I-NGP       & 220s  & 2798s & 4073s & 1676s & 463s  \\
MetricGrids & 1428s & 5630s & 7942s & 2384s & 1626s \\
Ours        & 377s  & 3073s & 4525s & 1743s & 677s  \\ \bottomrule
\end{tabular}
\end{table}


{We conduct all main experiments on NVIDIA RTX A6000 GPUs (48 GB). Wall-clock optimization times are reported in \Cref{tab:WallClockTime}. Due to computational resource constraints, the additional profiling experiments, including inference latency and GPU memory consumption during training and inference, are conducted on a single NVIDIA Tesla V100 GPU (32 GB). All methods are evaluated under identical hardware conditions within each profiling experiment to ensure fair comparisons.}

Although RIM-Hash introduces moderate computational overhead relative to I-NGP due to its adaptive routing mechanism, it remains substantially more efficient than MetricGrids. Specifically, RIM-Hash reduces optimization time by approximately $74\%$, $45\%$, $43\%$, $27\%$, and $58\%$ on Kodak, Girl, Tokyo, Pluto, and SDF, respectively, compared with MetricGrids. These results demonstrate that the improved parameter--fidelity trade-off is achieved without prohibitively expensive optimization.

\section{Gigapixel Image Results}
\label{app:giga_results}
\begin{table}[tb]
\centering
\caption{Numerical comparison on gigapixel Girl image fitting. We report PSNR (dB), SSIM, and the number of trainable parameters. RIM-Hash maintains competitive fidelity in both low- and high-parameter regimes. \textbf{Bold} and \underline{underlined} denote the best and second-best results.}
\label{tab:GigaResults}
\resizebox{\textwidth}{!}{
\begin{tabular}{c*{11}{c}}
\toprule
\rowcolor{mygray}
Method
& \multicolumn{3}{c}{
\begin{tabular}[c]{@{}c@{}}I-NGP\\[-3pt]
{\fontsize{6}{6}\selectfont \textcolor{Mygray}{TOG~\citeyear{muller2022instant}}}
\end{tabular}}
& \begin{tabular}[c]{@{}c@{}}NeuRBF\\[-3pt]
{\fontsize{6}{6}\selectfont \textcolor{Mygray}{ICCV~\citeyear{chen2023neurbf}}}
\end{tabular}
& \multicolumn{3}{c}{
\begin{tabular}[c]{@{}c@{}}MetricGrids\\[-3pt]
{\fontsize{6}{6}\selectfont \textcolor{Mygray}{CVPR~\citeyear{wang2025metricgrids}}}
\end{tabular}}
& \multicolumn{4}{c}{Ours}
\\
\cmidrule(lr){2-4}
\cmidrule(lr){5-5}
\cmidrule(lr){6-8}
\cmidrule(lr){9-12}
Params (M)
& 8.01 & 32.01 & 412.80
& 115.40
& 8.02 & 32.02 & 412.80
& 3.71 & 31.18 & 111.58 & 423.86 \\
\textbf{PSNR} $\uparrow$
& 21.51 & 27.30 & 33.05
& 31.56
& 27.03 & 29.70 & 37.06
& 27.04 & 31.01 & \underline{38.15} & \textbf{49.49} \\
\textbf{SSIM} $\uparrow$
& 0.579 & 0.896 & 0.959
& 0.960
& 0.817 & 0.957 & 0.994
& 0.842 & 0.974 & \underline{0.998} & \textbf{0.999} \\
\bottomrule
\end{tabular}}
\vspace{-0.25cm}
\end{table}

\begin{table}[t]
\centering
\caption{Numerical comparison on gigapixel Pluto image fitting,
{including ACORN \citep{martel2021acorn} and MINER \citep{saragadam2022miner}}. We report PSNR (dB), SSIM, and the number of trainable parameters. RIM-Hash maintains competitive fidelity in both low- and high-parameter regimes. \textbf{Bold} and \underline{underlined} denote the best and second-best results.}
\label{tab:PlutoResults}
\resizebox{\textwidth}{!}{
\begin{tabular}{c*{11}{c}}
\toprule
\rowcolor{mygray}
Method
& \multicolumn{3}{c}{
\begin{tabular}[c]{@{}c@{}}I-NGP\\[-3pt]
{\fontsize{6}{6}\selectfont \textcolor{Mygray}{TOG~\citeyear{muller2022instant}}}
\end{tabular}}
& \begin{tabular}[c]{@{}c@{}}NeuRBF\\[-3pt]
{\fontsize{6}{6}\selectfont \textcolor{Mygray}{ICCV~\citeyear{chen2023neurbf}}}
\end{tabular}
& \multicolumn{3}{c}{
\begin{tabular}[c]{@{}c@{}}MetricGrids\\[-3pt]
{\fontsize{6}{6}\selectfont \textcolor{Mygray}{CVPR~\citeyear{wang2025metricgrids}}}
\end{tabular}}
& \multicolumn{4}{c}{Ours}
\\
\cmidrule(lr){2-4}
\cmidrule(lr){5-5}
\cmidrule(lr){6-8}
\cmidrule(lr){9-12}
Params (M)
& 16.01 & 64.01 & 217.30
& 57.46
& 8.02 & 128.02 & 271.98
& 7.15 & 99.83 & 179.68 & 302.57 \\
\textbf{PSNR} $\uparrow$
& 40.37 & 54.66 & 61.54
& 53.35
& 41.51 & 61.20 & 67.49
& 42.08 & 67.42 & \underline{76.53} & \textbf{88.23} \\
\textbf{SSIM} $\uparrow$
& 0.9584 & 0.9983 & \underline{0.9996}
& 0.9924
& 0.9585 & \textbf{0.9999} & \textbf{0.9999}
& 0.9722 & \textbf{0.9999} & \textbf{0.9999} & \textbf{0.9999} \\
\bottomrule\\
\multicolumn{12}{c}{
\begin{tabular}{c*{4}{c}}
\toprule
\rowcolor{mygray}
Method
& \multicolumn{2}{c}{
\begin{tabular}[c]{@{}c@{}}ACORN\\[-3pt]
{\fontsize{6}{6}\selectfont \textcolor{Mygray}{SIGGRAPH~\citeyear{martel2021acorn}}}
\end{tabular}}
& \multicolumn{2}{c}{
\begin{tabular}[c]{@{}c@{}}MINER\\[-3pt]
{\fontsize{6}{6}\selectfont \textcolor{Mygray}{ECCV~\citeyear{saragadam2022miner}}}
\end{tabular}} \\
\cmidrule(lr){2-3}
\cmidrule(lr){4-5}

\rowcolor{white}
Params (M)
& 8.02 & 103.73 & 8.48 & 126.30 \\
\rowcolor{white}
\textbf{PSNR} $\uparrow$
& 35.90  & 36.34 & 34.48 & 40.51 \\
\rowcolor{white}
\textbf{SSIM} $\uparrow$
& 0.9362 & 0.9408 & 0.9294 & 0.9683 \\

\bottomrule
\end{tabular}
}\\
\end{tabular}}
\end{table}

\begin{table}[tb]
\centering
\caption{Numerical comparison on gigapixel Tokyo image fitting. We report PSNR (dB), SSIM, and the number of trainable parameters. RIM-Hash maintains competitive fidelity in both low- and high-parameter regimes. \textbf{Bold} and \underline{underlined} denote the best and second-best results.}
\label{tab:TokyoResults}
\resizebox{\textwidth}{!}{
\begin{tabular}{c*{11}{c}}
\toprule
\rowcolor{mygray}
Method
& \multicolumn{3}{c}{
\begin{tabular}[c]{@{}c@{}}I-NGP\\[-3pt]
{\fontsize{6}{6}\selectfont \textcolor{Mygray}{TOG~\citeyear{muller2022instant}}}
\end{tabular}}
& \begin{tabular}[c]{@{}c@{}}NeuRBF\\[-3pt]
{\fontsize{6}{6}\selectfont \textcolor{Mygray}{ICCV~\citeyear{chen2023neurbf}}}
\end{tabular}
& \multicolumn{3}{c}{
\begin{tabular}[c]{@{}c@{}}MetricGrids\\[-3pt]
{\fontsize{6}{6}\selectfont \textcolor{Mygray}{CVPR~\citeyear{wang2025metricgrids}}}
\end{tabular}}
& \multicolumn{4}{c}{Ours}
\\
\cmidrule(lr){2-4}
\cmidrule(lr){5-5}
\cmidrule(lr){6-8}
\cmidrule(lr){9-12}
Params (M)
& 8.01 & 128.00 & 442.40
& 131.70
& 16.01 & 128.10 & 442.60
& 1.83 & 60.33 & 103.00 & 405.60 \\
\textbf{PSNR} $\uparrow$
& 18.56 & 36.26 & \underline{38.45}
& 34.32
& 24.72 & 35.19 & 37.75
& 25.56 & 34.39 & 36.40 & \textbf{41.07} \\
\textbf{SSIM} $\uparrow$
& 0.3212 & 0.9281 & 0.9362
& 0.8936
& 0.8173 & 0.9578 & 0.9423
& 0.8344 & 0.9562 & \underline{0.9703} & \textbf{0.9824} \\
\bottomrule
\end{tabular}}
\end{table}

\begin{figure}[h]
\centering
\includegraphics[width=\linewidth]{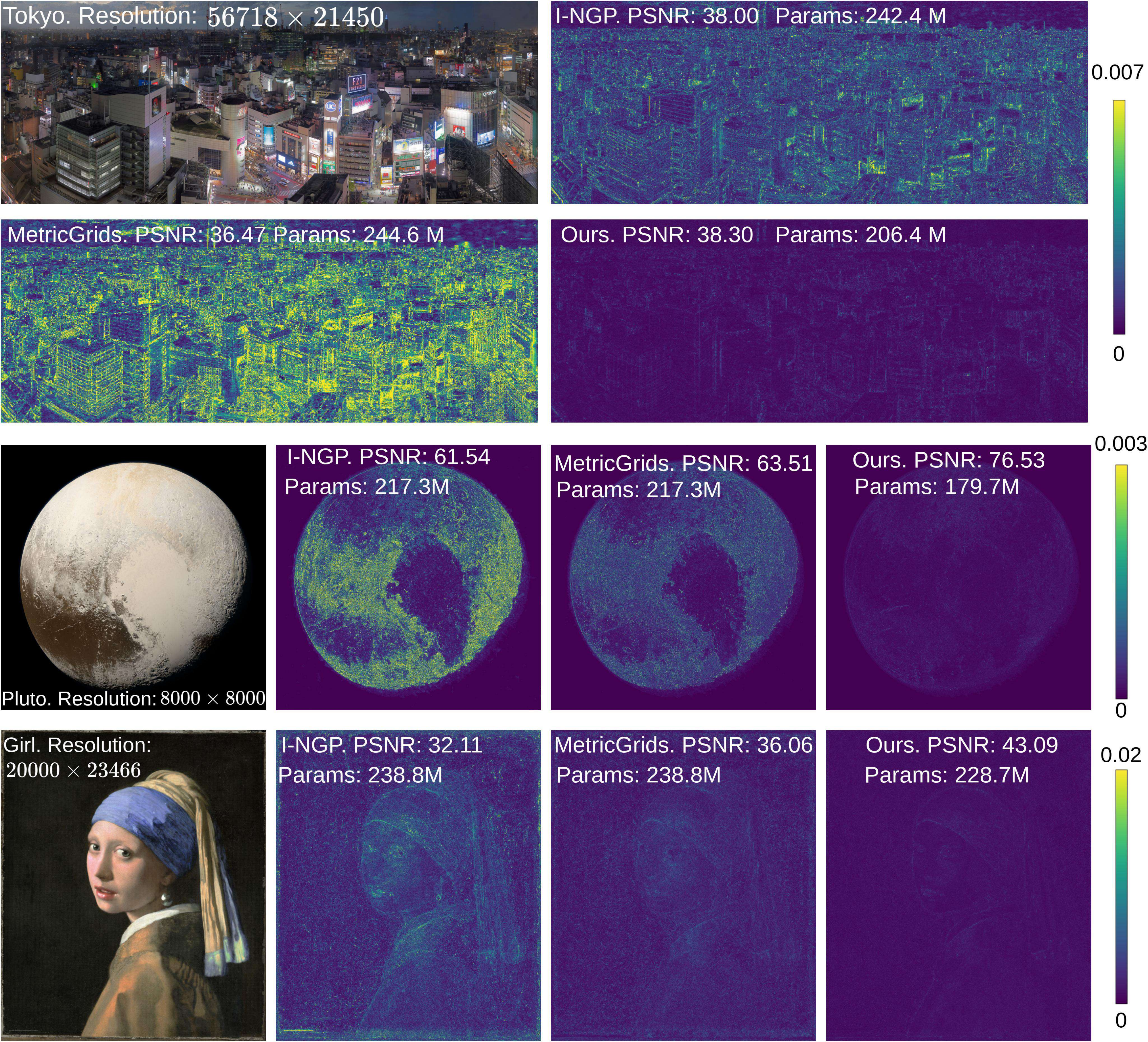}
\caption{Qualitative comparison on three gigapixel images. The leftmost panel presents the ground-truth image, while the three panels on the right visualize the per-pixel $\ell_2$ error maps of I-NGP, MetricGrids, and the proposed method, respectively.}
\label{Fig:GigaResidual}
\end{figure}
\begin{figure}[t]
\centering
\includegraphics[width=\linewidth]{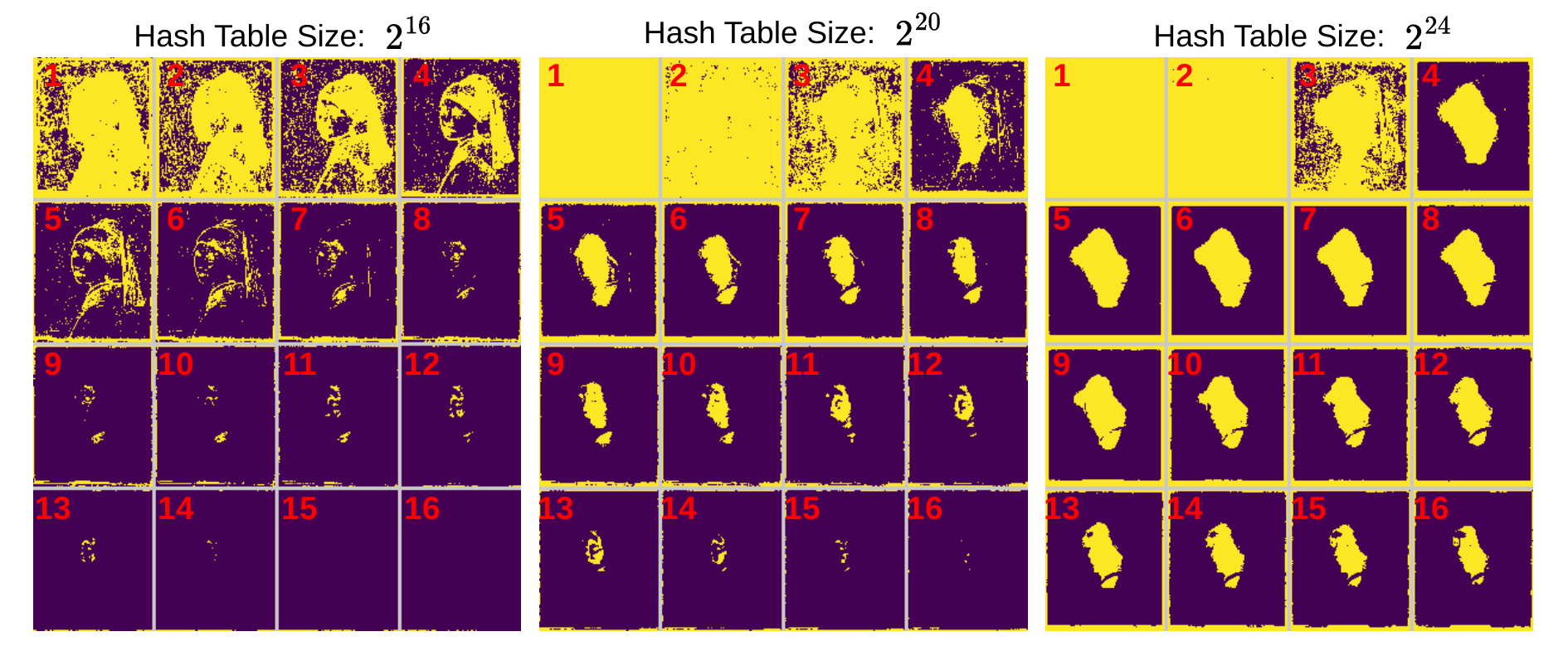}
\includegraphics[width=\linewidth]{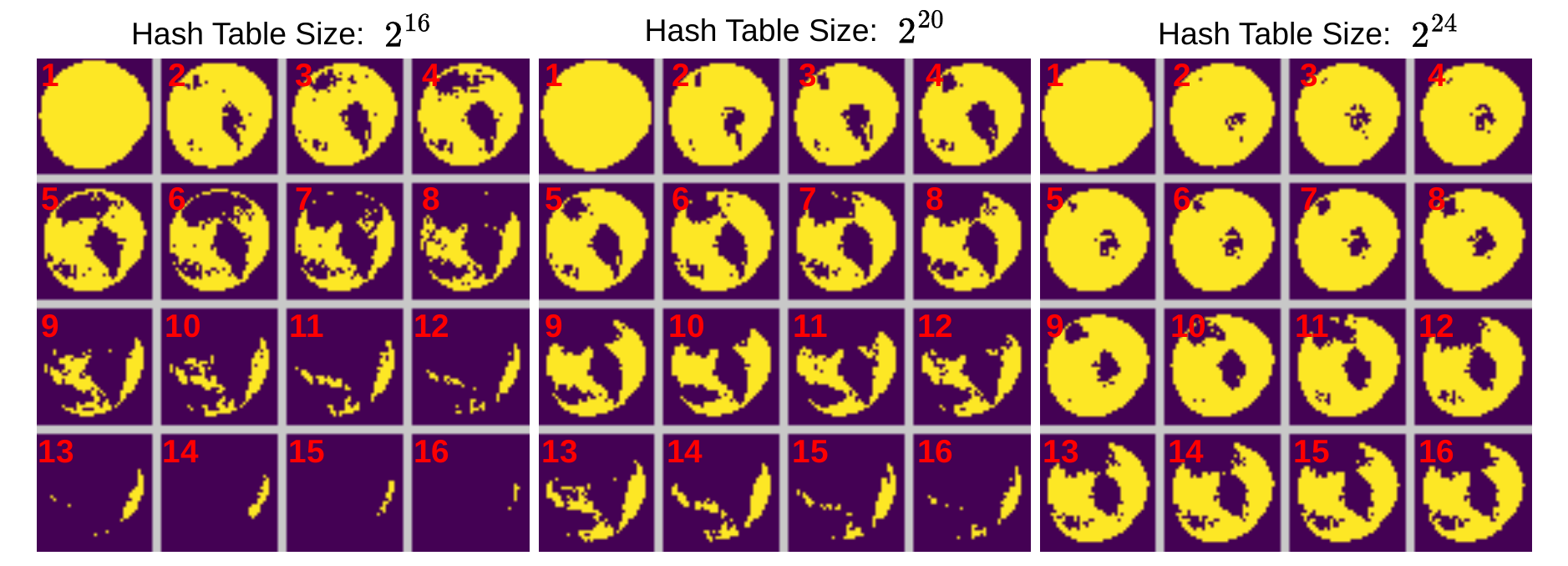}
\caption{
Visualization of the learned RIM gates for the \textit{Girl} and \textit{Pluto} gigapixel images with hash table sizes of \(2^{16}\), \(2^{20}\), and \(2^{24}\). Each group contains the gate masks of 16 hash-grid levels ordered from coarse to fine. Yellow and purple denote activated and suppressed regions, respectively. Larger hash tables produce denser gates by reducing hash collisions, whereas the gates become progressively more localized and sparse toward finer-resolution levels.
}
\label{Fig:PlutoMask}
\end{figure}
We present the full quantitative and qualitative results on the three gigapixel images, namely, \emph{Tokyo}, \emph{Pluto} and \emph{Girl}. These three images stress the resolution schedule in different ways. \emph{Tokyo} and \emph{Girl} contain dense, spatially varying high-frequency structures, whereas \emph{Pluto} is smoother at the global scale but still requires accurate modeling of subtle multiscale boundaries and texture variations. Together, they provide a useful test bed for evaluating whether a resolution schedule generalizes across different gigapixel images.

\Cref{tab:PlutoResults} shows that RIM-Hash also yields consistent gains on \emph{Pluto}. In the low-parameter regime, RIM-Hash attains 42.08\,dB with 7.15M parameters, outperforming both I-NGP (40.37\,dB, 16.01M) and MetricGrids (41.51\,dB, 8.02M). In the high-fidelity regime, RIM-Hash reaches 76.53\,dB with 179.68M parameters, surpassing MetricGrids' 67.49\,dB at 271.98M parameters and I-NGP's 61.54\,dB at 217.3M parameters. The residual maps in \Cref{Fig:GigaResidual} are consistent with the quantitative results: RIM-Hash produces the smallest high-error regions and the lowest overall reconstruction error. Unlike \emph{Tokyo}, where the weakness of non-adaptive schedules is especially pronounced, \emph{Pluto} shows that even when a strong baseline performs well, collision-aware adaptation still leads to a better fidelity--parameter trade-off.
\begin{figure}[]
\centering
\includegraphics[width=\linewidth]{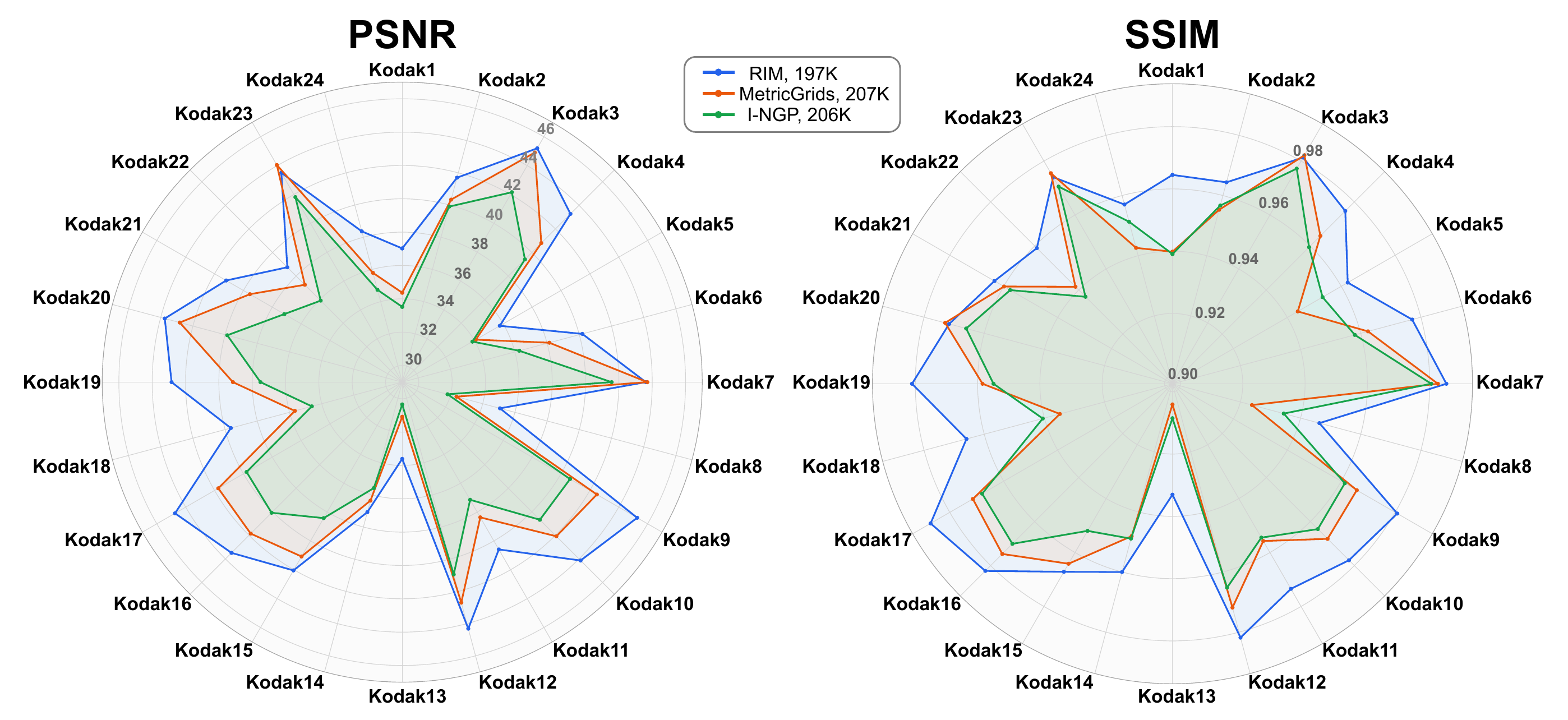}
\caption{\textbf{Per-image reconstruction performance on the Kodak dataset.}
We report PSNR (\textit{left}) and SSIM (\textit{right}) for RIM-Hash, MetricGrids, and I-NGP under comparable parameter budgets. Despite using only 197K trainable parameters, compared with 207K for MetricGrids and 206K for I-NGP, RIM-Hash achieves the best PSNR on 22 of the 24 images and the best SSIM on 21 of the 24 images. These results demonstrate consistent per-image improvements over the previous state-of-the-art MetricGrids while using fewer parameters.}
\label{fig:KodakPerImage}
\end{figure}

\section{Per-Image Results on Kodak}
\label{app:KodakPerImage}

To complement the dataset-level averages reported in \Cref{tab:KodakResults}, we provide the per-image PSNR and SSIM results for all 24 Kodak images in \Cref{fig:KodakPerImage}. We compare RIM-Hash with I-NGP and MetricGrids under comparable parameter budgets. Specifically, RIM-Hash contains 197K trainable parameters, whereas I-NGP and MetricGrids contain 206K and 207K parameters, respectively.

As shown in \Cref{fig:KodakPerImage}, RIM-Hash achieves the highest PSNR on 22 of the 24 images and the highest SSIM on 21 of the 24 images. Thus, the improvements in the average Kodak results are not driven by only a small subset of images; instead, RIM-Hash consistently improves reconstruction fidelity across images with diverse visual content. These results further demonstrate that retrievable-information-guided resolution and spatial-capacity allocation provide a stronger parameter--fidelity trade-off than the uniform hash-grid allocation used by I-NGP and MetricGrids.

\section{Visualization of the RIM-Hash Mask}
\label{app:gateVis}
\begin{figure}[t!]
\centering
\includegraphics[width=\linewidth]{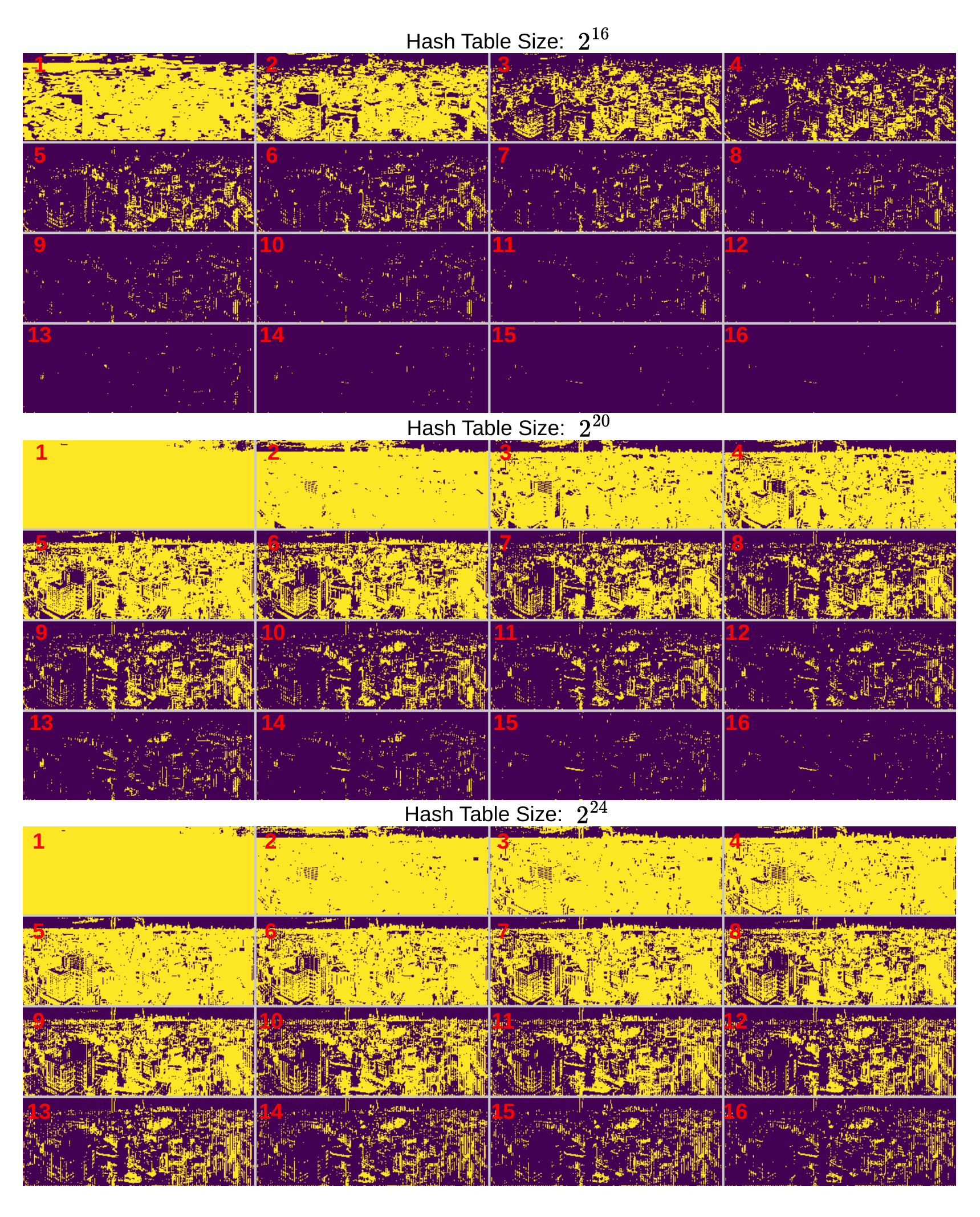}
\caption{
Visualization of the learned RIM gates for the \textit{Tokyo} gigapixel image with hash table sizes of \(2^{16}\), \(2^{20}\), and \(2^{24}\). Each group contains the gate masks of 16 hash-grid levels ordered from coarse to fine. Yellow and purple denote activated and suppressed regions, respectively. Larger hash tables produce denser gates by reducing hash collisions, whereas the gates become progressively more localized and sparse toward finer-resolution levels.
}
\label{Fig:TokyoMask}
\end{figure}
We further visualize the learned RIM Masks after initialization on three gigapixel images, namely \textit{Girl}, \textit{Pluto}, and \textit{Tokyo}. For each image, we present the gate masks of all 16 hash-grid levels using hash table sizes of \(2^{16}\), \(2^{20}\), and \(2^{24}\). The levels are ordered from the coarsest resolution at Level~1 to the finest resolution at Level~16. Yellow regions indicate activated hash-grid features, whereas purple regions are suppressed by the gate.

We can observe two consistent patterns. First, a smaller hash table results in substantially sparser gates. When the table size is \(2^{16}\), the limited capacity and the resulting severe hash collisions make many spatial features difficult to retrieve reliably. Consequently, RIM suppresses a large fraction of the activations, particularly at the middle and fine-resolution levels. Increasing the table size to \(2^{20}\) and \(2^{24}\) alleviates the collision pressure and allows more spatial regions to access the corresponding hash levels. The gates therefore become progressively denser as the hash-table capacity increases. This trend is consistently observed for the \textit{Girl}, \textit{Pluto}, and \textit{Tokyo} images. 

Second, for a given hash-table size, the gates generally become increasingly sparse and spatially localized at higher levels. The coarse levels are activated over broad regions because they represent low-frequency structures that contribute to the reconstruction of a large number of pixels. In contrast, the finer levels primarily encode localized high-frequency details and are therefore activated only in regions with sufficiently rich image content. For example, the fine-level gates concentrate around the foreground silhouette and facial structures in \textit{Girl}, the planetary body and its boundary in \textit{Pluto}, and the building structures and textured regions in \textit{Tokyo}. Even with a large table of size \(2^{24}\), the finest levels remain selective rather than being uniformly activated.

These visualizations demonstrate that RIM adapts hash-grid usage jointly across spatial locations and resolution levels. Under a restricted hash-table budget, it aggressively suppresses collision-prone or weakly informative activations. As the available capacity increases, more features become reliably retrievable and are consequently retained. Meanwhile, the progressive sparsification toward finer levels prevents the model from spending high-resolution capacity on smooth or weakly informative regions. The learned gates therefore provide an interpretable realization of retrievable-information maximization: hash-table capacity is assigned only where its expected contribution to reconstruction outweighs the loss caused by collisions.
\begin{figure}[]
\centering
\includegraphics[width=\linewidth]{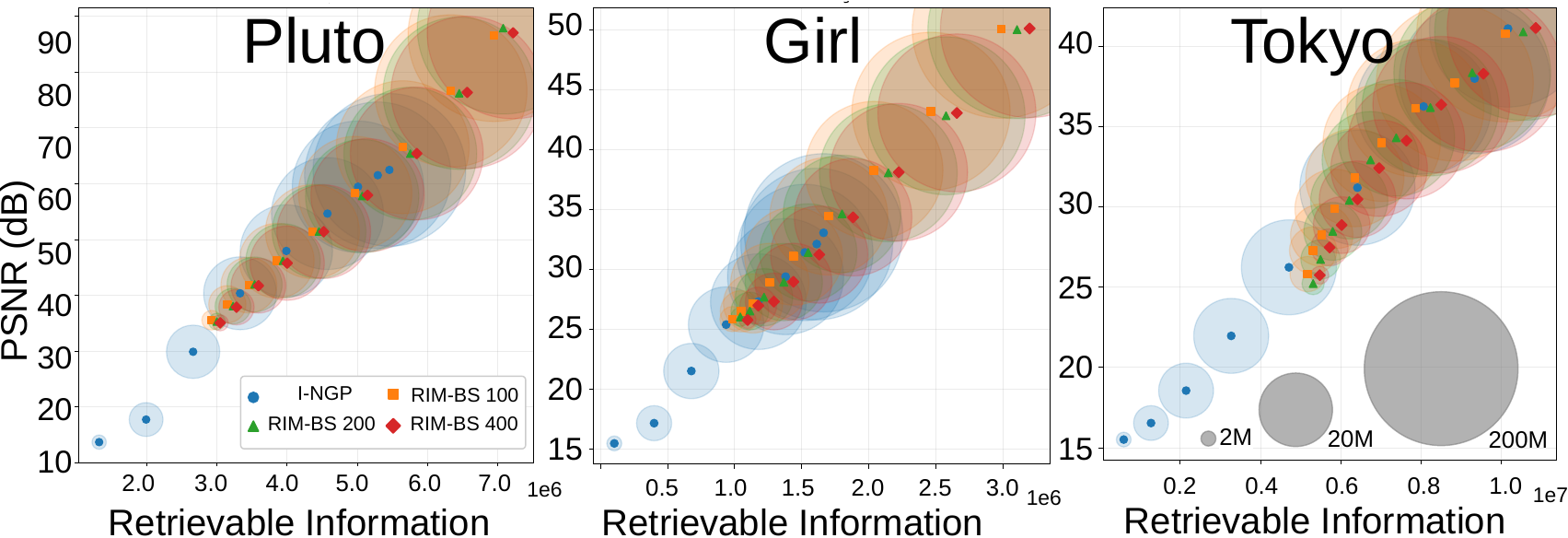}
\caption{Relationship between retrievable information and reconstruction PSNR on the \textit{Pluto}, \textit{Girl}, and \textit{Tokyo} images. We evaluate I-NGP and RIM-Hash with different block sizes. Despite their different hash-table configurations, resolution schedules, and gating strategies, all variants follow a consistent approximately linear relationship between retrievable information and PSNR. The circle size indicates the number of trainable parameters.}
\label{Fig:PSNR_RI}
\end{figure}
\section{Relationship Between Retrievable Information and Reconstruction Quality}
\label{app:RIvsPSNR}

To assess whether retrievable information is a meaningful indicator of reconstruction quality, we plot retrievable information against final reconstruction PSNR in \Cref{Fig:PSNR_RI}. We evaluate I-NGP and RIM-Hash with block sizes of 100, 200, and 400 on the Pluto, Girl, and Tokyo gigapixel images across multiple model capacities. Marker size denotes the corresponding number of trainable parameters.

Across all three images, PSNR increases approximately monotonically with retrievable information, following an image-specific linear trend with Pearson correlation above 0.992. Importantly, retrievable information is not determined solely by model size: at comparable parameter counts, RIM-Hash consistently attains higher retrievable information and PSNR than I-NGP. This indicates that optimizing the hash-grid layout can improve the amount of recoverable signal information without materially increasing model capacity.

These results empirically support retrievable information as a proxy objective for multiresolution hash-grid design. In particular, higher retrievable information is consistently associated with higher reconstruction fidelity across architectures, gate configurations, and model scales.

\section{Comprehensive Ablation Study}
\label{app:FullAblationStudy}

We provide comprehensive ablations of the main design choices in RIM-Hash. The main paper isolates the two core components---the adaptive resolution schedule and the block-wise gates---on the Pluto image. We further examine the collision-survival factor, gate-selection strategy, fallback feature, block size, candidate-resolution set, and number of RIM optimization steps. Unless otherwise specified, all variants use the same decoder, number of hash-grid levels, feature dimension, optimizer, learning-rate schedule, reconstruction loss, number of training iterations, and trainable gate logits during reconstruction fitting. Each ablation modifies only the corresponding RIM initialization component while keeping the subsequent joint-training protocol unchanged.

\subsection{Collision-survival Factor}
\begin{table}[t]
\centering
\caption{
Ablation of the collision model on the Pluto and Kodak dataset. The occupancy-based survival factor gives the strongest layout across all parameter budgets.}
\label{tab:ablation_collision}
\begin{tabular}{ccccc|ccc}
\toprule
\rowcolor{mygray} Dataset &            & \multicolumn{3}{c|}{W. collision factor} & \multicolumn{3}{c}{W.O. collision factor} \\ \hline
        & Params (M) & 7.15      & 99.83     & 179.68    & 10.32      & 110.43    & 182.64    \\
Pluto   & PSNR       & 42.08     & 67.42     & 76.53     & 40.95      & 66.53     & 75.12     \\
        & SSIM       & 0.9722    & 0.9999    & 0.9999    & 0.9624     & 0.9998    & 0.9999    \\ \hline
        & Params (K) & 69.5      & 197       & 528       & 97.4       & 214       & 532       \\
Kodak   & PSNR       & 33.70     & 41.08     & 58.08     & 31.37      & 40.26     & 57.95     \\
        & SSIM       & 0.8877    & 0.9697    & 0.9999    & 0.8501     & 0.9592    & 0.9999    \\ \bottomrule
\end{tabular}
\end{table}

We examine the collision model underlying the RIM objective. The full model uses the occupancy-based survival factor $q(\alpha)=(1-e^{-\alpha})/\alpha$, which discounts the band-information assigned to each level according to its effective load factor. This factor converts the gate-assigned information into retrievable information by accounting for collision-induced information loss.

As shown in \Cref{tab:ablation_collision}, the full collision-aware objective achieves the best performance. Removing the survival factor causes the optimizer to consider only the amount of information assigned to each level, without accounting for how much remains retrievable after hashing. This leads to a larger performance degradation in the low-parameter regime, where limited hash-table capacity produces more severe collisions. These results show that the survival factor is an essential mechanism for guiding capacity allocation across a broad range of effective load factors.

\begin{table}[t]
\centering
\caption{
Ablation of gate-selection strategies on Pluto. All strategies use the same total gate mass at each level. The substantial advantage of RIM-Hash shows that performance depends on the spatial allocation of hash access rather than only on its overall amount.
}
\label{tab:ablation_gate_controls}
\begin{tabular}{cccc}
\toprule
\rowcolor{mygray} Gate strategy
& 99.83M params
& 179.68M params
& 302.57M params \\
\hline
RIM-Hash
& \textbf{67.42}
& \textbf{76.53}
& \textbf{88.23} \\

Random gates
& 56.83
& 63.57
& 69.32 \\

Uniform gates
& 58.46
& 65.14
& 71.02 \\

\bottomrule
\end{tabular}
\end{table}
\begin{table}[t]
\centering
\caption{
Ablation of the fallback-feature design on Pluto. A trainable fallback consistently improves reconstruction quality for spatial blocks whose hash features are suppressed by small gate values, while adding only a negligible number of parameters.
}
\label{tab:ablation_fallback}
\begin{tabular}{lccc}
\toprule
\rowcolor{mygray} Fallback vector
& 99.83M params
& 179.68M params
& 302.57M params \\
\hline
Trainable fallback feature
& \textbf{67.42}
& \textbf{76.53}
& \textbf{88.23} \\

Zero fallback
& 65.89
& 74.93
& 86.98 \\

Fixed random feature
& 66.12
& 75.38
& 87.34 \\
\bottomrule
\end{tabular}
\end{table}

\subsection{Gate Selection}
We evaluate whether the gains of RIM-Hash arise merely from reducing hash-table access or from identifying the spatial locations where hash features are most useful. To isolate the effect of gate allocation, we compare the RIM-selected gates with two matched-mass controls. At each level, all strategies use the same total gate mass. The \emph{random-gate} baseline randomly assigns this mass to spatial blocks, whereas the \emph{uniform-gate} baseline distributes it evenly across all blocks.

As shown in \Cref{tab:ablation_gate_controls}, both control strategies perform substantially worse than the RIM-selected gates across all parameter budgets. For example, at 302.57M parameters, RIM-Hash achieves 88.23~dB, compared with 69.32~dB for random gates and 71.02~dB for uniform gates. These results demonstrate that matching the overall gate mass is insufficient. The benefit of RIM-Hash comes from its retrievable information-guided spatial allocation, which selectively enables hash access in regions where it contributes most to reconstruction fidelity.

{For all three gate-selection strategies, the gate logits remain trainable and are jointly optimized with the hash-table embeddings, fallback features, and decoder throughout reconstruction fitting. Thus, this ablation isolates the effect of gate initialization rather than the availability of adaptive learned routing.}
\subsection{Fallback Feature}

We ablate the design of the fallback feature used when hash access is suppressed by the learned gates. Specifically, we compare three alternatives: a trainable fallback feature, a fixed random feature, and a fixed zero feature. As shown in \Cref{tab:ablation_fallback}, the trainable fallback consistently achieves the best reconstruction quality across all parameter budgets.

Although the fallback feature is shared globally within each level and introduces only a negligible number of additional trainable parameters, it provides substantial performance gains. At 99.83M parameters, for example, the trainable fallback improves PSNR from 65.89~dB with a zero fallback and 66.12~dB with a fixed random fallback to 67.42~dB. This result indicates that spatial blocks with limited hash access still benefit from a compact learned representation rather than a fixed substitute.

We also evaluated a separate fallback feature for each spatial block. While this variant achieves comparable reconstruction fidelity, it introduces additional parameters and complicates the routing mechanism. We therefore adopt a shared trainable fallback feature for each level in the main model.

\subsection{Block Size}
\begin{table}[t]
\centering
\caption{
Sensitivity to spatial block size on Pluto across three model scales.
Larger blocks reduce the number of trainable gate parameters, while reconstruction
quality improves up to a block size of $400$ and decreases when the partition
becomes overly coarse.
}
\label{tab:ablation_block_size}
\resizebox{\textwidth}{!}{\begin{tabular}{c*{9}{c}}
\hline
\rowcolor{mygray}
Block size
& \multicolumn{3}{c}{$50$}
& \multicolumn{3}{c}{$100$}
& \multicolumn{3}{c}{$200$}
\\
\cline{2-4}
\cline{5-7}
\cline{8-10}
Params (M)
& 101.21 & 183.06 & 304.95
& 100.41 & 181.75 & 303.64
& 99.97  & 181.03 & 303.07
\\
PSNR $\uparrow$
& 66.84 & 75.92 & 87.58
& 67.16 & 76.24 & 87.92
& {66.98} & {76.04} & {87.56}
\\
SSIM $\uparrow$
& 0.99891 & 0.99964 & 0.99991
& 0.99903 & 0.99970 & 0.99993
& {0.99910} & {0.9990} & {0.99995}
\\
\hline
\end{tabular}}

\vspace{0.15cm}
\begin{tabular}{c*{6}{c}}
\hline
\rowcolor{mygray}
Block size
& \multicolumn{3}{c}{$400$}
& \multicolumn{3}{c}{$800$}
\\
\cline{2-4}
\cline{5-7}
Params (M)
& 99.83 & 179.68 & 302.57
& 99.04 & 177.65 & 300.54
\\
PSNR $\uparrow$
& 67.42 & 76.53 & 88.23
& 66.21 & 75.31 & 84.02
\\
SSIM $\uparrow$
& 0.99986 & 0.99992 & 0.99994
& 0.99908 & 0.99972 & 0.99991
\\
\hline
\end{tabular}
\end{table}
We study the sensitivity of RIM-Hash to the spatial block size on Pluto under three parameter budgets. As shown in \Cref{tab:ablation_block_size}, increasing the block size slightly reduces the total number of trainable parameters because fewer block-wise gate logits are required. However, reconstruction quality does not improve monotonically with block size. Across all three model scales, both PSNR and SSIM increase as the block size grows from $50$ to $400$, with a block size of $400$ consistently achieving the best performance.

This trend reflects a trade-off between spatial adaptivity and partition granularity. Small blocks provide fine-grained routing decisions, but they introduce more gate parameters and may fragment spatially coherent structures into many independently optimized regions. In contrast, moderately larger blocks aggregate sufficient local information to produce more stable estimates of block-wise band-information while retaining enough spatial resolution to distinguish informative and low-information regions. Consequently, a block size of $400$ provides the most effective allocation of hash-table capacity.

When the block size is further increased to $800$, both PSNR and SSIM decrease despite the marginal reduction in parameter count. At this scale, each block covers a large and potentially heterogeneous image region, forcing pixels with different spatial-frequency characteristics to share the same gate decisions. This overly coarse partition weakens the spatial adaptivity of RIM-Hash and limits its ability to concentrate capacity on informative regions. The consistent behavior across all parameter budgets indicates that the preferred block size is not specific to a particular model scale. We therefore use a block size of $400$ for the Giga-pixel image experiments.

\subsection{Candidate Resolution Set}

\begin{table}[t]
\centering
\caption{
Sensitivity to the number of candidate frequency bands K on Pluto across three model scales. Performance saturates at $K=200$, while increasing K to 400 provides no consistent improvement despite substantially higher schedule-optimization cost.
}
\label{tab:ablation_candidate_k}
\resizebox{\textwidth}{!}{
\begin{tabular}{c*{12}{c}}
\toprule
\rowcolor{mygray}
Candidate bands $K$
& \multicolumn{3}{c}{$50$}
& \multicolumn{3}{c}{$100$}
& \multicolumn{3}{c}{$200$}
& \multicolumn{3}{c}{$400$}
\\
\cmidrule(lr){2-4}
\cmidrule(lr){5-7}
\cmidrule(lr){8-10}
\cmidrule(lr){11-13}

Params (M)
& 99.76 & 179.59 & 302.44
& 99.88 & 179.63 & 302.52
& 99.83 & 179.68 & 302.57
& 99.91 & 179.75 & 302.61
\\

PSNR $\uparrow$
& 65.00 & 73.20 & 83.60
& 66.60 & 75.40 & 86.70
& \textbf{67.42} & \textbf{76.53} & {88.23}
& {67.30} & {76.40} & \textbf{88.25}
\\

SSIM $\uparrow$
& 0.99979 & 0.99987 & 0.99991
& 0.99983 & 0.99990 & 0.99993
& {0.99986} & {0.99992} & {0.99994}
& {0.99985} & {0.99992} & {0.99994}
\\
\bottomrule
\end{tabular}
}
\end{table}

We examine the sensitivity of RIM-Hash to the number of candidate frequency bands $K$ used in resolution-schedule optimization. As shown in \Cref{tab:ablation_candidate_k}, increasing $K$ from $50$ to $200$ consistently improves reconstruction quality across all three model scales. A small candidate set provides only a coarse discretization of the frequency domain, restricting the schedules available to the dynamic program. Consequently, $K=50$ produces substantially lower PSNR and SSIM, particularly in the high-capacity regime, where an inaccurate resolution schedule prevents the model from fully utilizing its available parameters. Increasing $K$ from $50$ to $100$ yields a clear improvement, and increasing it further to $200$ provides another consistent gain across all model scales. This result indicates that a sufficiently dense candidate set is important for aligning the hash-grid resolutions with the spatial-frequency distribution of the target image. The improvement is especially pronounced at the largest parameter budget, where PSNR increases from $83.60$~dB at $K=50$ to $88.23$~dB at $K=200$. Increasing $K$ further to $400$ provides no consistent benefit. Relative to $K=200$, the PSNR decreases by $0.12$ and $0.13$~dB at the two smaller model scales and increases by only $0.02$~dB at the largest scale. The corresponding SSIM values are either slightly lower or unchanged. In contrast, the computational cost of the schedule update grows quadratically with $K$, as the dynamic program has complexity $O(LK^2)$. Doubling $K$ from $200$ to $400$ therefore approximately quadruples the schedule-search cost without providing a meaningful or consistent improvement in reconstruction fidelity. The parameter counts vary slightly across candidate-set sizes because different values of $K$ can produce different resolution schedules and, consequently, different numbers of explicitly stored grid entries at unsaturated levels. However, these variations are small relative to the total model size and do not account for the observed differences in reconstruction quality. Overall, performance largely saturates at $K=200$, which provides a favorable balance between schedule granularity and optimization cost. We therefore use $K=200$ for the gigapixel-image and WSI experiments.

\begin{table}[]
\centering
\caption{{Robustness of RIM-Hash to random initialization on the Girl and Pluto images. We report reconstruction PSNR (dB) as mean $\pm$ standard deviation over three independent random seeds. }}
\label{tab:seed_stability}
\begin{tabular}{cc|cc}
\toprule
\rowcolor{mygray}
Params(M) & Girl PSNR (dB) & Params(M) & Pluto PSNR (dB) \\
\midrule
57.45 & $34.43 \pm 0.06$ & 52.56 & $57.87 \pm 0.03$ \\
111.58 & $38.14 \pm 0.11$ & 99.83 &$67.56 \pm 0.36$ \\
226.85 & $43.17 \pm 0.22$ & 179.68 &$76.38 \pm 0.59$ \\
423.86 & $49.94 \pm 0.13$ & 302.57 &$87.82 \pm 0.57$ \\
\bottomrule
\end{tabular}
\end{table}

\section{Robustness to Random Initialization}
\label{app:seed_stability}
To evaluate the sensitivity of RIM-Hash to random initialization,
we conduct additional experiments on the \emph{Girl} and \emph{Pluto}
gigapixel images. Specifically, we select the four largest INR
configurations and independently repeat each experiment with three
different random seeds (seed 1,2,3). All other experimental settings remain
unchanged.
As shown in \Cref{tab:seed_stability}, RIM-Hash exhibits
consistent reconstruction fidelity across different random seeds.
The standard deviations remain small across the evaluated
parameter budgets, reaching at most 0.59 dB on \emph{Pluto}
and 0.22 dB among the reported configurations on \emph{Girl}.
These results indicate that the reconstruction performance
of RIM-Hash is largely insensitive to random initialization,
and that its high reconstruction fidelity is not dependent
on a particular favorable seed.

\section{Detailed 3D SDF Reconstruction Results}
\label{app:SDFDetailedResults}

We provide additional per-object results for 3D signed distance function (SDF) reconstruction on seven Stanford models in \Cref{tab:SDFPerObjectResults}. We report IoU and NAE for each object, together with the trainable parameter count of each method. 

RIM-Hash achieves an average IoU of 0.99992 using only 786K parameters, matching the average IoU of I-NGP and MetricGrids while reducing the parameter count by 17.3\%. Compared with NeuRBF, RIM-Hash uses 8.2\% fewer parameters while achieving a slightly higher average IoU (0.99992 versus 0.99988). The consistently high per-object IoU values further demonstrate that RIM-Hash preserves geometric reconstruction accuracy across diverse shapes despite its reduced parameter budget.

We additionally investigate the effect of spatial block granularity by evaluating block sizes of $16^3$, and $32^3$. These experiments examine how the spatial partitioning resolution influences the allocation of hash-grid capacity and the resulting reconstruction fidelity, providing further insight into the sensitivity of RIM-Hash to block-size selection.

\begin{table*}[t]
\centering
\caption{{Per-object 3D SDF reconstruction on seven Stanford models. Each object cell reports IoU $\uparrow$ (top) and normal angular error (NAE, degrees) $\downarrow$ (bottom). Parameter counts (K) are reported once per method. Avg. is the arithmetic mean over the seven models.}}
\label{tab:SDFPerObjectResults}
\resizebox{\textwidth}{!}{%
\begin{tabular}{lc*{8}{c}}
\toprule
\rowcolor{mygray}
Method & Params (K)
& Armadillo & Bunny & Dragon & Buddha
& Lucy & XYZ Dragon & Statuette & Avg. \\
\rowcolor{mygray}
& &
\shortstack{IoU $\uparrow$ \\ NAE $\downarrow$} &
\shortstack{IoU $\uparrow$ \\ NAE $\downarrow$} &
\shortstack{IoU $\uparrow$ \\ NAE $\downarrow$} &
\shortstack{IoU $\uparrow$ \\ NAE $\downarrow$} &
\shortstack{IoU $\uparrow$ \\ NAE $\downarrow$} &
\shortstack{IoU $\uparrow$ \\ NAE $\downarrow$} &
\shortstack{IoU $\uparrow$ \\ NAE $\downarrow$} &
\shortstack{IoU $\uparrow$ \\ NAE $\downarrow$} \\
\midrule
NGLOD$_5$~{\fontsize{6}{6}\selectfont \textcolor{Mygray}{CVPR~\citeyear{takikawa2021nglod}}}
& 10,150
& \shortstack{0.99974 \\ 3.60}
& \shortstack{0.97664 \\ 4.81}
& \shortstack{0.99964 \\ 2.85}
& \shortstack{0.99977 \\ 3.28}
& \shortstack{0.99979 \\ 4.73}
& \shortstack{0.99981 \\ 5.66}
& \shortstack{0.99969 \\ 7.53}
& \shortstack{0.99644 \\ 4.64} \\
I-NGP~{\fontsize{6}{6}\selectfont \textcolor{Mygray}{TOG~\citeyear{muller2022instant}}}
& 950
& \shortstack{0.99997 \\ 2.89}
& \shortstack{0.99968 \\ 1.96}
& \shortstack{0.99995 \\ 2.30}
& \shortstack{0.99996 \\ 2.73}
& \shortstack{0.99997 \\ 3.57}
& \shortstack{0.99996 \\ 4.51}
& \shortstack{0.99993 \\ 6.00}
& \shortstack{0.99992 \\ 3.42} \\
NeuRBF~{\fontsize{6}{6}\selectfont \textcolor{Mygray}{ICCV~\citeyear{chen2023neurbf}}}
& 856
& \shortstack{0.99994 \\ 2.83}
& \shortstack{0.99943 \\ 2.00}
& \shortstack{0.99995 \\ 2.22}
& \shortstack{0.99996 \\ 2.69}
& \shortstack{0.99996 \\ 3.36}
& \shortstack{0.99996 \\ 4.14}
& \shortstack{0.99995 \\ 5.30}
& \shortstack{0.99988 \\ 3.20} \\
MetricGrids~{\fontsize{6}{6}\selectfont \textcolor{Mygray}{CVPR~\citeyear{wang2025metricgrids}}}
& 950
& \shortstack{0.99997 \\ 2.67}
& \shortstack{0.99962 \\ 1.82}
& \shortstack{0.99997 \\ 2.07}
& \shortstack{0.99997 \\ 2.48}
& \shortstack{0.99998 \\ 3.19}
& \shortstack{0.99996 \\ 4.09}
& \shortstack{0.99994 \\ 5.34}
& \shortstack{0.99991 \\ 3.09} \\
\midrule
\textbf{RIM-Hash (Block Size $8^3$)}
& 786
& \shortstack{0.99997 \\ 2.60}
& \shortstack{0.99963 \\ 1.76}
& \shortstack{0.99997 \\ 2.05}
& \shortstack{0.99997 \\ 2.40}
& \shortstack{0.99998 \\ 3.13}
& \shortstack{0.99997 \\ 4.09}
& \shortstack{0.99992 \\ 5.14}
& \shortstack{0.99992  \\ 3.02} \\
\textbf{RIM-Hash (Block Size $16^3$)}
& 784
& \shortstack{0.99997 \\ 2.68}
& \shortstack{0.99962 \\ 1.81}
& \shortstack{0.99997 \\ 2.07}
& \shortstack{0.99997 \\ 2.45}
& \shortstack{0.99998 \\ 3.19}
& \shortstack{0.99996 \\ 4.29}
& \shortstack{0.99993 \\ 5.39}
& \shortstack{0.99991 \\ 3.12} \\
\textbf{RIM-Hash (Block Size $32^3$)}
& 780
& \shortstack{0.99997 \\ 2.72}
& \shortstack{0.99963 \\ 1.87}
& \shortstack{0.99997 \\ 2.07}
& \shortstack{0.99997 \\ 2.46}
& \shortstack{0.99998 \\ 3.29}
& \shortstack{0.99996 \\ 4.28}
& \shortstack{0.99992 \\ 5.68}
& \shortstack{0.99991 \\ 3.20} \\
\textbf{RIM-Hash (Block Size $8^3$)}
& 949
& \shortstack{0.99997 \\ 2.53}
& \shortstack{0.99981 \\ 1.72}
& \shortstack{0.99997 \\ 2.01}
& \shortstack{0.99997 \\ 2.34}
& \shortstack{0.99998 \\ 3.04}
& \shortstack{0.99997 \\ 4.08}
& \shortstack{0.99994 \\ 5.12}
& \shortstack{0.99994  \\ 2.98} \\
\bottomrule
\end{tabular}%
}
\end{table*}

\section{Frequency-Resolved Reconstruction Error Analysis}
\label{app:frequency_analysis}
\begin{figure}[]
\centering
\includegraphics[width=\linewidth]{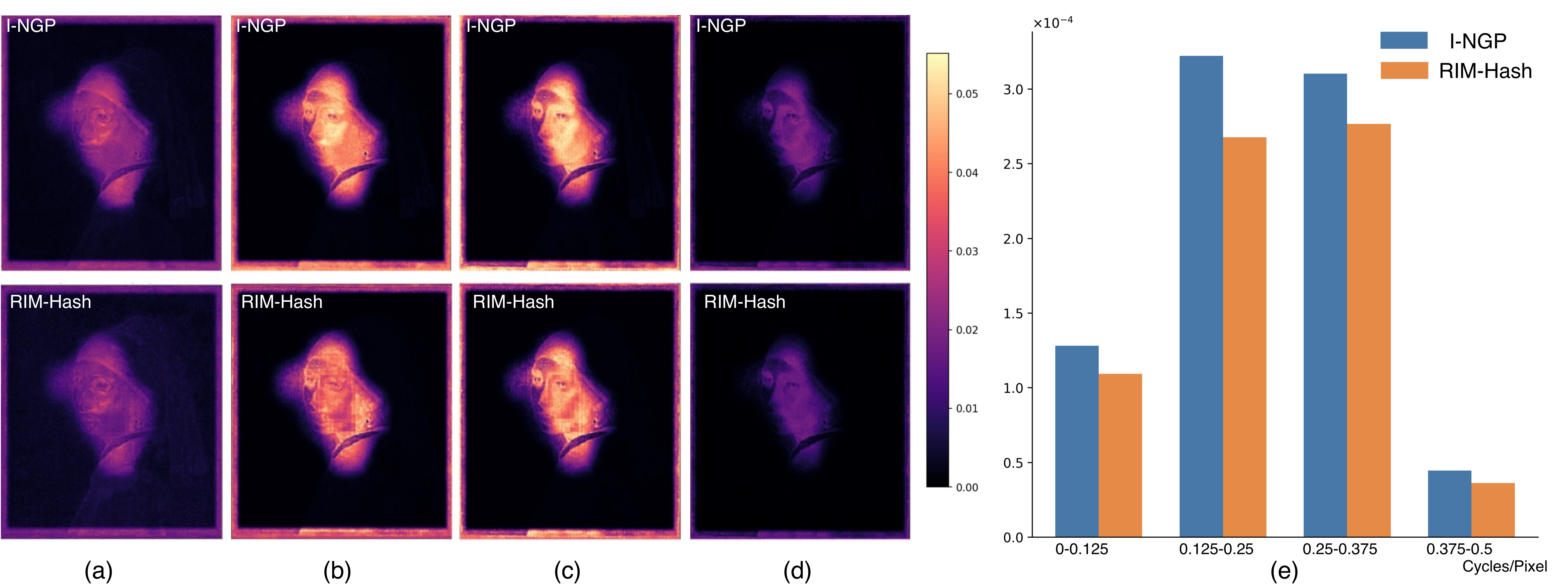}
\caption{{\textbf{Frequency-resolved reconstruction error analysis on Girl.}
(a)--(d) Band-pass-filtered reconstruction residuals in four spatial-frequency ranges: $0$--$0.125$, $0.125$--$0.25$, $0.25$--$0.375$, and $0.375$--$0.5$ cycles per pixel, respectively. The top and bottom rows correspond to I-NGP and RIM-Hash.
(e) MSE comparison across the four frequency bands. RIM-Hash achieves lower errors across all bands, with larger absolute reductions at intermediate frequencies than at the lowest frequency.}}
\label{fig:Girlbandresz}
\end{figure}

\begin{figure}[]
\centering
\includegraphics[width=\linewidth]{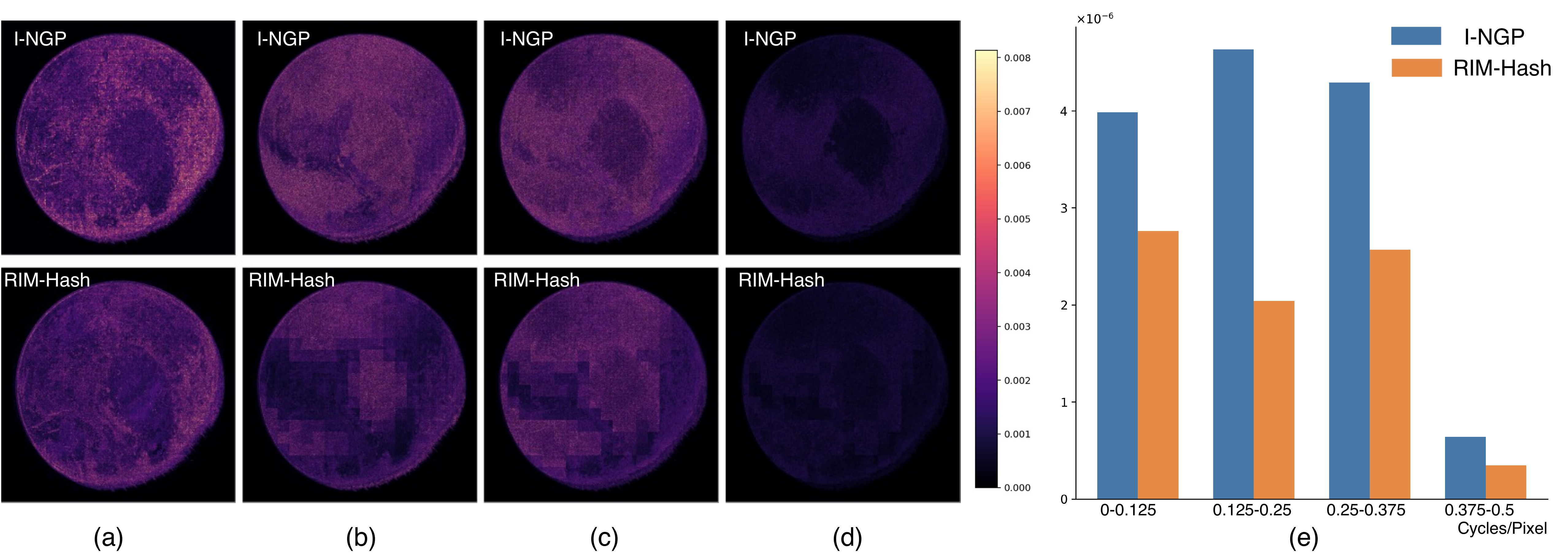}
\caption{{\textbf{Frequency-resolved reconstruction error analysis on Pluto.}
(a)--(d) Band-pass-filtered reconstruction residuals in four spatial-frequency ranges: $0$--$0.125$, $0.125$--$0.25$, $0.25$--$0.375$, and $0.375$--$0.5$ cycles per pixel, respectively. The top and bottom rows correspond to I-NGP and RIM-Hash.
(e) MSE comparison across the four frequency bands. RIM-Hash consistently reduces reconstruction errors across all bands, with particularly pronounced absolute improvements at intermediate frequencies.}}
\label{fig:Plutobandresz}
\end{figure}

To investigate whether the PSNR improvements of RIM-Hash primarily arise from better fitting low-frequency intensity and color components through the trainable fallback vectors, we conduct a frequency-resolved reconstruction error analysis on the Girl and Pluto images.

To this end, we compute the reconstruction residuals of I-NGP and RIM-Hash and decompose them into four spatial-frequency bands using band-pass filters: $0$--$0.125$, $0.125$--$0.25$, $0.25$--$0.375$, and $0.375$--$0.5$ cycles per pixel. Figures~\ref{fig:Girlbandresz} and~\ref{fig:Plutobandresz} visualize the corresponding band-pass-filtered residual maps in panels (a)--(d), while panel (e) reports the mean squared error (MSE) within each frequency band.

As shown in both figures, RIM-Hash consistently achieves lower reconstruction errors than I-NGP across all four frequency bands. Importantly, the absolute MSE reductions in the intermediate-frequency bands ($0.125$--$0.25$ and $0.25$--$0.375$ cycles per pixel) are substantially larger than those in the lowest-frequency band ($0$--$0.125$ cycles per pixel). This observation indicates that the reconstruction improvements are not concentrated in low-frequency components. Although the fallback vectors may contribute to reconstruction accuracy, the frequency-resolved analysis demonstrates that RIM-Hash improves reconstruction fidelity across a broad range of spatial frequencies, rather than merely correcting low-frequency intensity offsets.

\section{Finest-Resolution-Matched Geometric Scheduling on Pluto}
\label{app:pluto_resolution_sweep}

To examine whether the improvement of RIM-Hash is primarily attributable to the finest-resolution limit of the I-NGP baseline, we conduct an additional resolution-scheduling study on the Pluto image. Unlike the default I-NGP configuration in Appendix~\ref{app:experimental_setup},  this supplementary experiment independently varies the growth factor while fixing the finest resolution to match RIM-Hash. Specifically, the level resolutions are constructed as $N_\ell=\max(16,\lfloor N_{\max}b^{\ell-L}\rfloor)$, with $N_{\max}=8000$ and $L=16$. We sweep the geometric growth factor over $b\in{1.2,1.4,1.6,1.8,2.0}$, allowing the intermediate resolutions to vary while maintaining the same finest resolution across all configurations. We evaluate four per-level hash-table capacities, $T=2^m$ with $m\in{18,20,22,24}$. As in Appendix G, all compared models use $L=16$ levels, $F=2$ features per level, and identical decoder architectures and training protocols. We report the actual number of trainable parameters for each configuration, since different resolution schedules may change the number of explicitly stored hash-grid entries at unsaturated levels.

\begin{figure}[t]
    \centering
\includegraphics[width=\linewidth]{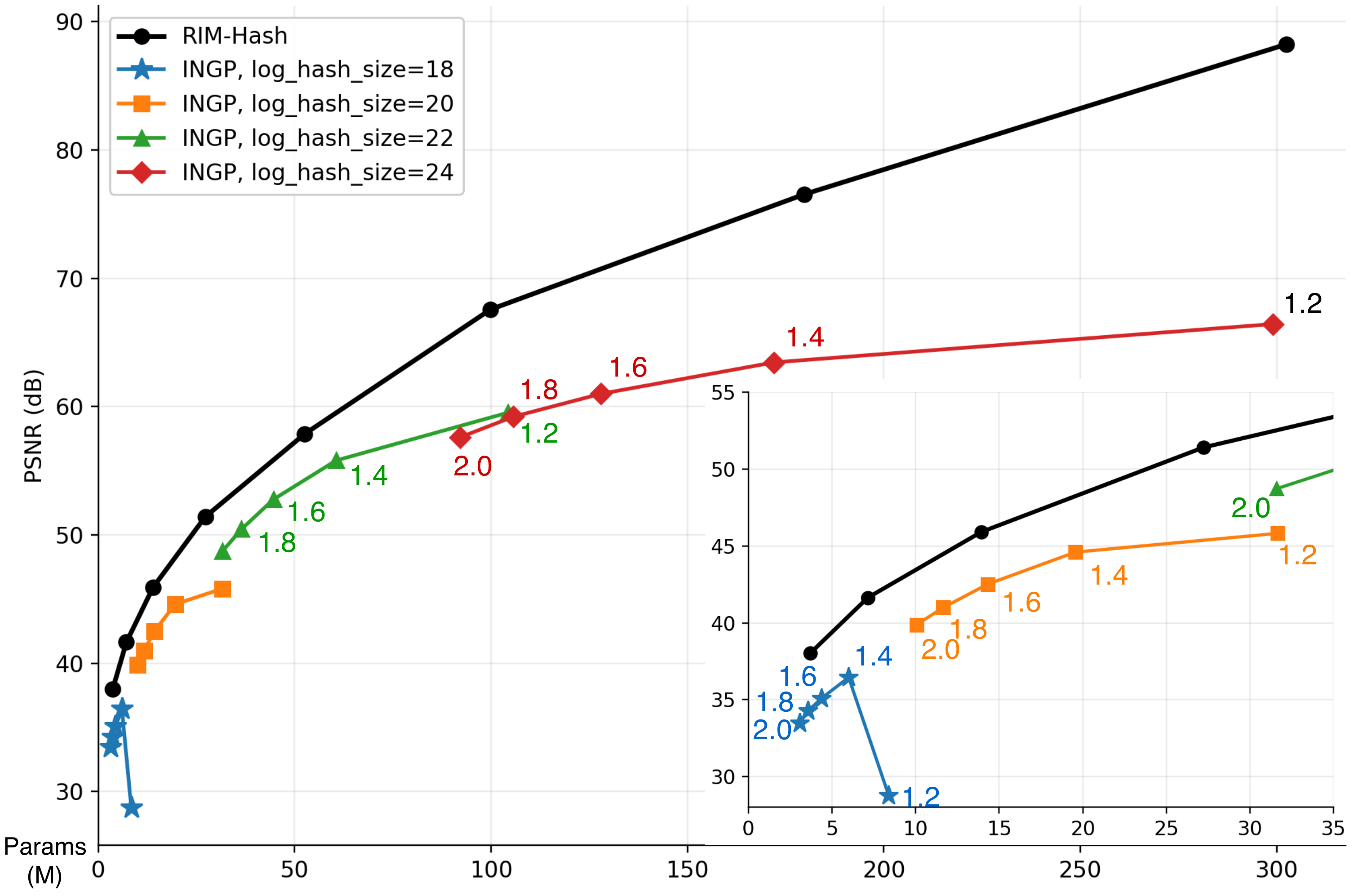}
    \caption{{Finest-resolution-matched comparison between I-NGP and RIM-Hash on Pluto. For I-NGP, we fix $N_{\max}=8000$ and sweep the geometric growth factor $b$ under four hash-table capacities ($\log_2 T\in\{18,20,22,24\}$). The numerical annotations indicate $b$ for each I-NGP run. The inset enlarges the low-parameter regime. RIM-Hash maintains a stronger PSNR--parameter trade-off than the tuned geometric schedules.}}
    \label{fig:pluto_ingp_resolution_sweep}
\end{figure}

Figure~\ref{fig:pluto_ingp_resolution_sweep} shows that adjusting the finest resolution and geometric growth factor improves the reconstruction fidelity of I-NGP, particularly at larger hash-table capacities. However, its performance remains sensitive to the chosen growth factor: the preferred value differs across table sizes, and some configurations exhibit substantial degradation. This sensitivity indicates that a fixed geometric progression does not provide an effective allocation of resolutions across parameter budgets.

More importantly, RIM-Hash remains above the evaluated I-NGP PSNR--parameter frontier despite the matched finest-resolution limit and the extensive growth-factor sweep. For example, RIM-Hash achieves $67.42$~dB with $99.83$M parameters and $88.23$~dB with $302.57$M parameters, outperforming the tuned I-NGP configurations at comparable model scales. These results demonstrate that the performance advantage of RIM-Hash cannot be explained solely by the original baseline's capped finest resolution. Together with the component-wise ablation in \Cref{fig:ComponentWiseAblation}, they support the benefit of information-guided resolution scheduling and spatially adaptive hash access over a manually tuned, data-agnostic geometric schedule.

\section{Gate Parameter, Memory, and Inference Efficiency}
\label{app:GateEfficiency}

We further evaluate the parameter, memory, and computational
efficiency of the proposed block-wise gating mechanism.
Specifically, we quantify the fraction of trainable
parameters devoted to gates and compare the GPU memory
consumption and inference latency of RIM-Hash and I-NGP.

\subsection{Gate Parameter Overhead}

RIM-Hash employs a lightweight block-wise gating mechanism
that adaptively controls access to multiresolution hash
features. Each spatial block requires only one trainable
gate logit per hash-grid level. Since our implementation
uses $L=16$ levels, each block introduces only
\textbf{16 additional trainable parameters}, enabling
adaptive access to all 16 hash-grid levels.
Given $B$ spatial blocks, the total number of gate
parameters is $N_{\mathrm{gate}} = BL$.
Importantly, this number is independent of the hash-table
capacity $T$. We quantify the relative gate parameter
overhead as
\begin{equation}
    r_{\mathrm{gate}} =
    \frac{N_{\mathrm{gate}}}{N_{\mathrm{total}}}
    \times 100\%,
\end{equation}
where $N_{\mathrm{total}}$ includes hash-table embeddings,
gate logits, fallback features, and decoder parameters.
As shown in Table~\ref{tab:GateOverhead}, gate parameters
account for only 0.0021\%--1.8280\% of the total trainable
parameters across all evaluated configurations. Even for
gigapixel images and WSIs, the largest gate representation
contains only 0.1382M parameters, requiring approximately
0.53 MB of parameter storage in FP32.
\begin{table}[t]
\centering
\caption{{Gate parameter overhead across natural images
and whole-slide images (WSIs) under different hash-table
capacities. Gate and Total denote the numbers of trainable
parameters in millions (M), and Rate denotes the percentage
of total parameters devoted to gate logits.}}
\label{tab:GateOverhead}
\resizebox{\textwidth}{!}{
\begin{tabular}{l*{12}{c}}
\toprule
\rowcolor{mygray}
& \multicolumn{3}{c}{$\log_2 T=18$}
& \multicolumn{3}{c}{$\log_2 T=20$}
& \multicolumn{3}{c}{$\log_2 T=22$}
& \multicolumn{3}{c}{$\log_2 T=24$} \\
\cmidrule(lr){2-4}
\cmidrule(lr){5-7}
\cmidrule(lr){8-10}
\cmidrule(lr){11-13}
Signal
& Gate & Total & Rate (\%)
& Gate & Total & Rate (\%)
& Gate & Total & Rate (\%)
& Gate & Total & Rate (\%) \\
\midrule
Pluto
& 0.0064 & 7.15 & 0.0852
& 0.0064 & 27.22 & 0.0235
& 0.0064 & 99.83 & 0.0064
& 0.0064 & 302.57 & 0.0021 \\
Girl
& 0.0472 & 7.15 & 0.6601
& 0.0472 & 28.23 & 0.1672
& 0.0472 & 111.58 & 0.0423
& 0.0472 & 423.86 & 0.0111 \\
Tokyo
& 0.1226 & 7.02 & 1.7464
& 0.1226 & 28.20 & 0.4348
& 0.1226 & 103.00 & 0.1190
& 0.1226 & 405.60 & 0.0302 \\
\midrule
WSI 1
& 0.1059 & 8.17 & 1.2962
& 0.1059 & 32.51 & 0.3257
& 0.1059 & 94.46 & 0.1119
& 0.1059 & 462.59 & 0.0229 \\
WSI 2
& 0.1189 & 7.89 & 1.5070
& 0.1189 & 32.52 & 0.3656
& 0.1189 & 92.76 & 0.1282
& 0.1189 & 453.61 & 0.0262 \\
WSI 3
& 0.0575 & 8.10 & 0.7111
& 0.0575 & 32.22 & 0.1785
& 0.0575 & 92.06 & 0.0625
& 0.0575 & 449.80 & 0.0128 \\
WSI 4
& 0.1382 & 7.56 & 1.8280
& 0.1382 & 32.22 & 0.4289
& 0.1382 & 92.15 & 0.1500
& 0.1382 & 449.88 & 0.0307 \\
\bottomrule
\end{tabular}}
\end{table}

The absolute number of gate parameters remains nearly
constant for each signal across different hash-table
capacities, while their relative contribution decreases
as the hash-table capacity increases. For the four WSIs,
the gate parameter fraction decreases from
0.7111\%--1.8280\% at $\log_2 T=18$ to only
0.0128\%--0.0307\% at $\log_2 T=24$.

These results demonstrate that RIM-Hash achieves
spatially adaptive hash access with exceptionally
low parameter overhead, requiring only 16 additional
trainable parameters per spatial block.

\subsection{GPU Memory and Inference Efficiency}

To assess the runtime and memory overhead introduced by
the gating mechanism, we conduct additional profiling
experiments on the Pluto image using an NVIDIA Tesla
V100 GPU (32 GB) with FP32 precision. Inference latency
is measured using the Ubuntu system wall clock, while GPU
memory consumption is measured using PyTorch's
\texttt{torch.cuda} memory statistics to capture the
peak GPU memory allocated by each implementation.

We evaluate four hash-table capacities
($\log_2 T \in \{18,20,22,24\}$), comparing RIM-Hash
against I-NGP under identical hardware and query
conditions. All measurements are collected after three
warm-up runs, followed by ten repetitions. Reported
GPU memory values correspond to peak allocated memory
rather than total device memory utilization.

\begin{table}[t]
\centering
\caption{{GPU memory consumption and inference efficiency
on Pluto. Random-access inference
evaluates 1,048,576 randomly sampled pixel coordinates
in a single batch. Full-image decoding reconstructs
all 64 million pixels with a chunk size of 65,536.
Memory values represent peak allocated GPU memory.}}
\label{tab:GateProfiling}
\resizebox{\textwidth}{!}{
\begin{tabular}{llrrrr}
\toprule
\rowcolor{mygray}
Metric & Method
& $\log_2 T=18$
& $\log_2 T=20$
& $\log_2 T=22$
& $\log_2 T=24$ \\
\midrule
Training memory (MB)
& I-NGP
& 4948.77 & 5332.77 & 6868.77 & 13012.77 \\
& RIM-Hash
& 4949.09 & 5333.09 & 6869.09 & 13012.37 \\
\midrule
Random-access latency (ms)
& I-NGP
& 45.120 & 47.615 & 51.954 & 54.833 \\
& RIM-Hash
& 47.745 & 51.263 & 57.455 & 60.356 \\
\midrule
Random-access memory (MB)
& I-NGP
& 4280.21 & 4376.21 & 4760.21 & 6296.21 \\
& RIM-Hash
& 4416.31 & 4512.31 & 4896.31 & 6432.31 \\
\midrule
Full-image decoding (s)
& I-NGP
& 2.801 & 2.835 & 2.872 & 2.889 \\
& RIM-Hash
& 3.018 & 3.077 & 3.187 & 3.274 \\
\midrule
Full-image memory (MB)
& I-NGP
& 490.25 & 586.25 & 970.25 & 2506.25 \\
& RIM-Hash
& 498.52 & 594.52 & 978.52 & 2514.52 \\
\bottomrule
\end{tabular}}
\end{table}

\noindent\textbf{Training Memory.}
As shown in Table~\ref{tab:GateProfiling}, RIM-Hash
exhibits nearly identical peak allocated GPU memory
to I-NGP across all four hash-table capacities.
The absolute differences are no greater than
0.40 MB, demonstrating that the additional gating
mechanism has a negligible impact on peak training
memory consumption.

\noindent\textbf{Random-Access Inference.}
To evaluate random-access inference, we independently
and uniformly sample 1,048,576 random pixel coordinates
across the entire image and process them in a single
batch. Both methods use identical coordinates and
query orders.

RIM-Hash introduces only 5.82\%--10.59\% additional
inference latency compared with I-NGP. The additional
peak allocated memory is approximately 136.10 MB,
corresponding to only 2.16\%--3.18\% of the I-NGP
memory consumption.

These results demonstrate that the proposed block-wise
gating mechanism preserves efficient random-coordinate
inference with modest additional computational and
memory costs.

\noindent\textbf{Full-Image Decoding.}
We further evaluate full-image decoding by reconstructing
all 64 million pixels using a chunk size of 65,536.
Across the four configurations, RIM-Hash requires
3.018--3.274 seconds, compared with 2.801--2.889
seconds for I-NGP, corresponding to a latency increase
of 7.75\%--13.33\%.

Importantly, the additional peak allocated memory
during full-image decoding is only 8.27 MB,
representing 0.33\%--1.69\% of the I-NGP
memory consumption.

Overall, these experiments demonstrate that RIM-Hash
achieves efficient spatially adaptive hash access
with negligible gate parameter overhead, nearly
identical training memory consumption, and modest
additional inference costs. By introducing only
16 trainable gate parameters per spatial block,
RIM-Hash enables information-guided allocation
across multiresolution hash levels while retaining
the computational efficiency of hash-grid-based
implicit neural representations.

\begin{figure}[t]
    \centering
    \includegraphics[width=\linewidth]{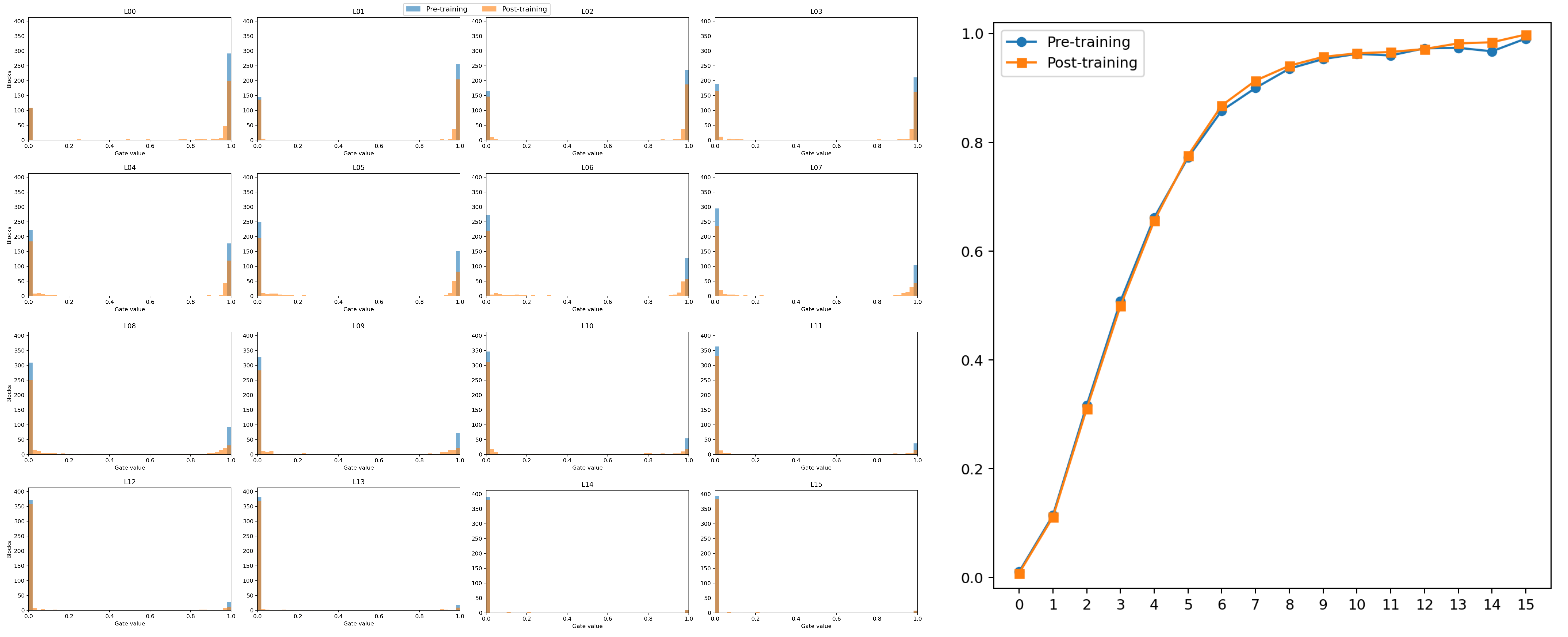}
    \caption{{Pre-training and post-training gate distributions (left) and gate-weighted collision rates (right) across 16 levels on Pluto with $\log_2 T=18$. The learned gates remain concentrated near binary values, while the collision-rate curves closely overlap before and after training.}}
    \label{fig:GateHist_ColloisionRate_log18}
\end{figure}
\begin{figure}[t]
    \centering
    \includegraphics[width=\linewidth]{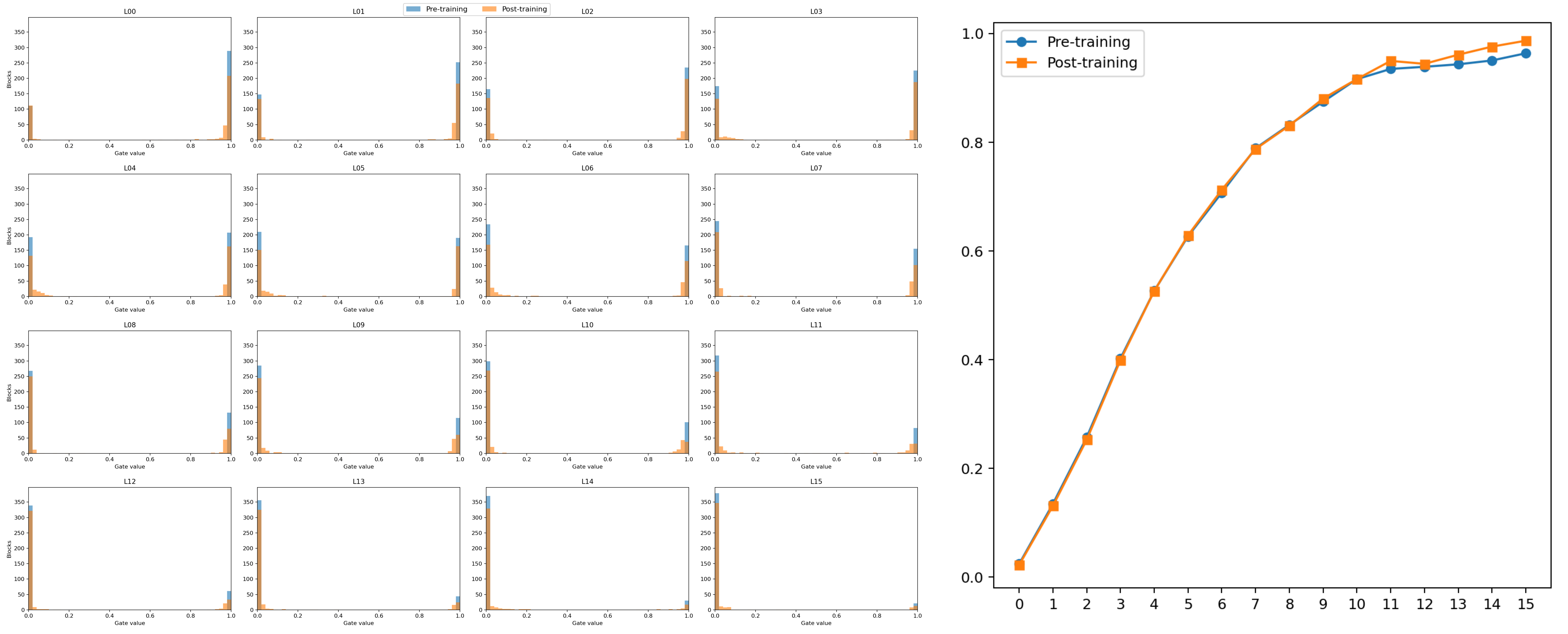}
    \caption{{Pre-training and post-training gate distributions (left) and gate-weighted collision rates (right) across 16 levels on Pluto with $\log_2 T=20$. The learned gates remain approximately binary, and the collision rates exhibit only minor changes after training.}}
    \label{fig:GateHist_ColloisionRate_log20}
\end{figure}
\begin{figure}[t]
    \centering
    \includegraphics[width=\linewidth]{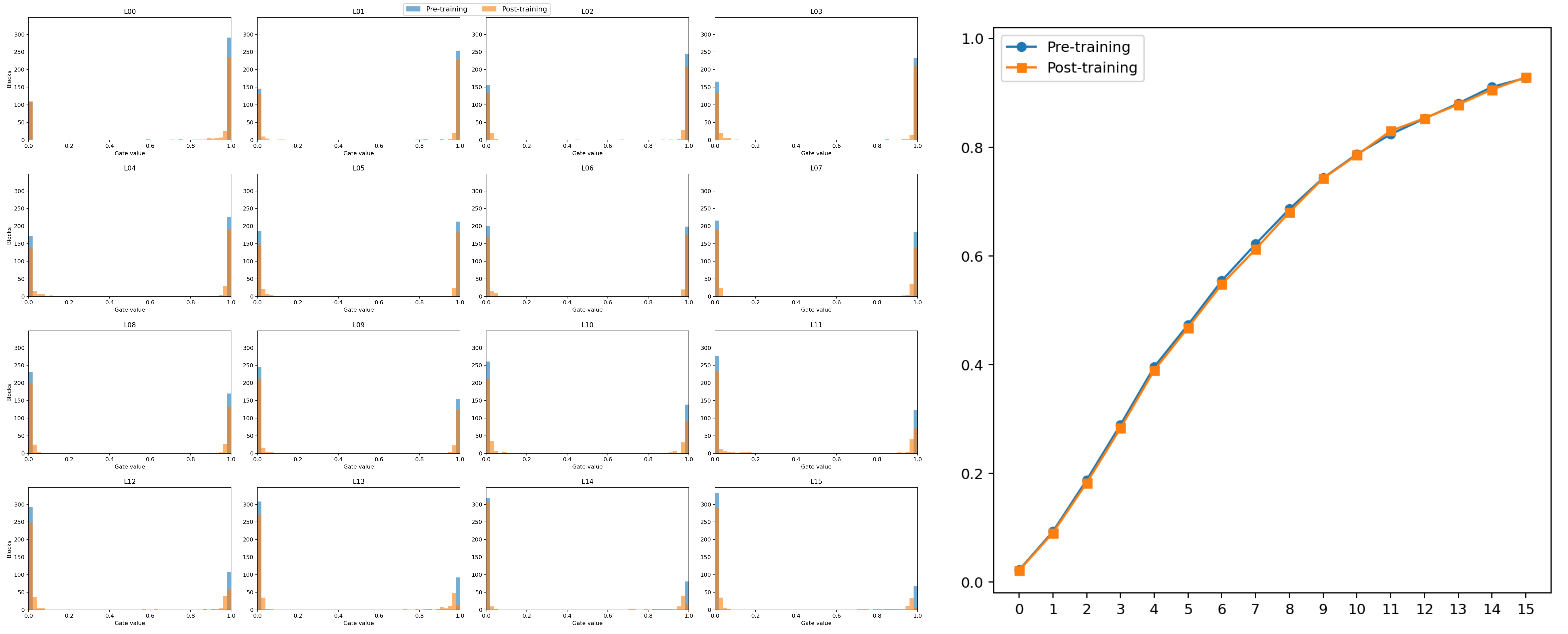}
    \caption{{Pre-training and post-training gate distributions (left) and gate-weighted collision rates (right) across 16 levels on Pluto with $\log_2 T=22$. The larger hash table produces a more gradual increase in collision rates, while the pre-training and post-training curves remain closely aligned and the learned gates retain their near-binary distributions.}}
\label{fig:GateHist_ColloisionRate_log22}
\end{figure}

\section{Post-training Collision Rates and Gate Binarity}
\label{app:post_training_collision}

To examine the collision behavior and gate binarity after training, we conduct additional experiments on the Pluto image with three hash-table configurations, $\log_2 T \in \{18,20,22\}$. For each configuration, we analyze all 16 hash-grid levels and compare the gate distributions and collision rates before and after training.

We compute the collision rates by treating each soft gate as a Bernoulli random variable, with its activation probability given by the corresponding gate value. Specifically, let $p_{b,l}$ denote the activation probability of block $b$ at level $l$, and let $\mathcal{V}_{b,l}$ denote its accessed grid vertices. The expected collision rate is computed as
\begin{equation}
R_l =
\frac{
\sum_b \sum_{v \in \mathcal{V}_{b,l}}
p_{b,l} q_{b,v,l}
}{
\sum_b \sum_{v \in \mathcal{V}_{b,l}} p_{b,l}
},
\end{equation}
where $q_{b,v,l}$ is the conditional probability that vertex $v$ collides with at least one spatially distinct active vertex, given that block $b$ is active. Collision probabilities are evaluated using the actual hash mappings while accounting for shared block-level gates. We use the initialized binary gates for pre-training measurements and the learned continuous gate values for post-training measurements, without thresholding or binarizing the latter.

Figures~\ref{fig:GateHist_ColloisionRate_log18}--\ref{fig:GateHist_ColloisionRate_log22} present the results for the three hash-table configurations. The gate histograms (left) show that the learned gates remain strongly concentrated near 0 and 1 across all 16 levels, indicating that the gating mechanism largely preserves its binary characteristics after training.

The collision-rate curves (right) show that the pre-training and post-training measurements closely overlap across all three configurations, with only minor deviations. This indicates that the learned gate values introduce limited changes to the overall collision behavior. Furthermore, collision rates increase with the hash-grid level, while larger hash tables exhibit a more gradual increase and delayed saturation, consistent with their greater capacity to accommodate distinct spatial vertices.

Overall, these results demonstrate that the learned gates remain approximately binary and that the gate-weighted collision rates are largely preserved after training.

\begin{figure}[t]
    \centering
    \includegraphics[width=0.62\linewidth]{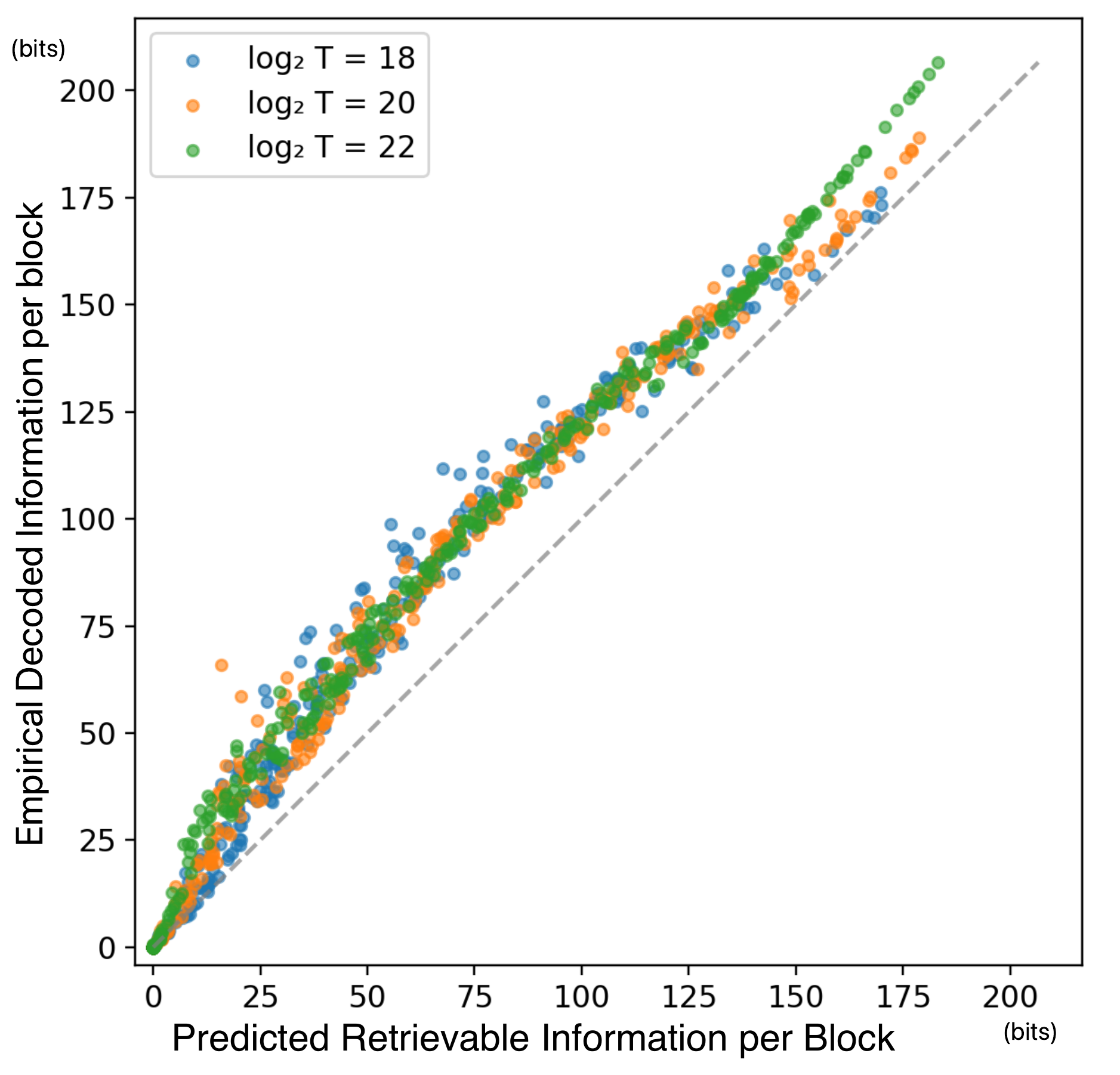}
    \caption{{Predicted retrievable information versus empirical decoded information on Pluto for $\log_2 T\in\{18,20,22\}$. Each point represents a spatial block, with information aggregated across all 16 hash-grid levels. The dashed line indicates $y=x$. Predicted RI is strongly correlated with decoded information (Pearson $r=0.98899$; Spearman $\rho=0.99644$).}}
    \label{fig:ri_vs_decoded_mi}
\end{figure}

\section{Empirical Validation of Retrievable Information}
\label{app:empirical_ri}
To assess the relationship between the proposed retrievable information (RI) and information actually recovered by the trained model, we evaluate RIM-Hash on Pluto with three hash-table sizes ($\log_2 T\in\{18,20,22\}$). We fully decode the trained models and estimate the empirical mutual information between the original and reconstructed images from spatially aligned, quantized frequency-band values. Following the frequency decomposition used in our RI formulation, we aggregate this empirical decoded information over the bands assigned to all 16 levels for each spatial block, using the same information-aggregation convention as the predicted RI.

As shown in \Cref{fig:ri_vs_decoded_mi}, predicted RI closely tracks the information recovered by the trained models across spatial blocks and hash-table budgets, with Pearson $r=0.98899$ and Spearman $\rho=0.99644$. The decoded information is generally higher than predicted RI. This slightly positive deviation is consistent with the collision--erasure surrogate not accounting for the trainable decoder parameters of the model. RI provides a strong empirical predictor of recoverable information.

\section{Visualization of Level-Wise Spectral Specialization}
\label{app:level_isolation}

To further examine the frequency-dependent specialization of multiresolution hash grids, we visualize the contribution of individual levels in a trained six-level Instant-NGP model on the Girl image. Specifically, for each level $\ell$, we retain its learned hash-table features while replacing the feature vectors at all other levels with their respective mean feature vectors. The resulting multilevel features are then passed through the original, frozen MLP decoder without retraining.

\begin{figure}[t]
\centering
\includegraphics[width=\linewidth]{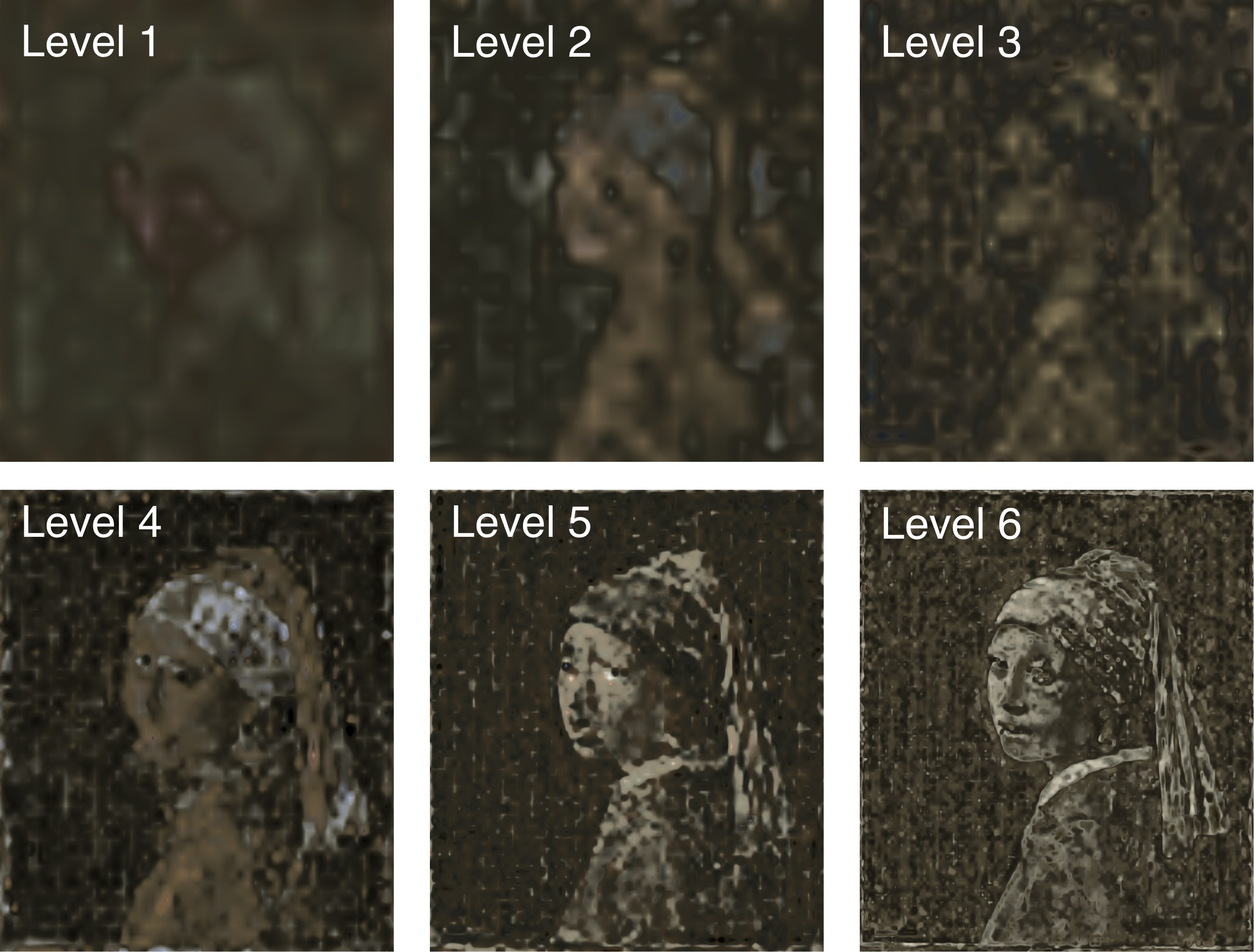}
\caption{
{Level-wise reconstruction visualization of a trained six-level Instant-NGP model on the Girl image. Each panel shows the reconstruction obtained by retaining the learned features of the indicated level while replacing all other levels with their respective mean features. The results reveal a progressive transition from coarse image structures to fine-grained textures and edges as the grid resolution increases.}}
\label{fig:level_isolation}
\end{figure}

As illustrated in Fig.~\ref{fig:level_isolation}, the reconstructed images exhibit a clear progression from coarse structures to increasingly fine spatial details. Lower-resolution levels primarily capture smooth, low-frequency variations, whereas higher-resolution levels progressively reveal finer textures, edges, and structural details. These observations are consistent with the spatial-frequency hierarchy induced by the monotonically increasing grid resolutions and provide empirical support for our Nyquist-inspired frequency-band approximation.

\section{Limitations and Future Work}
\label{App:LimitationFutureWork}
This work focuses on optimizing the encoder while retaining a lightweight decoder. Consequently, the decoder does not explicitly exploit the spatial correlations inherent in natural signals. Future work will investigate more expressive, spatially aware decoder architectures to further improve reconstruction fidelity. 
%
{Moreover, extending RIM-Hash to NeRF requires estimating the spatial--frequency information of the underlying 3D scene from indirect observations. A promising direction is to predict the information distribution of unobserved scene regions from available views, enabling information-guided hash-grid allocation for NeRF. This extension is beyond the scope of the present work and is left for future research.}

\begin{figure}[t]
\centering
\includegraphics[width=\linewidth]{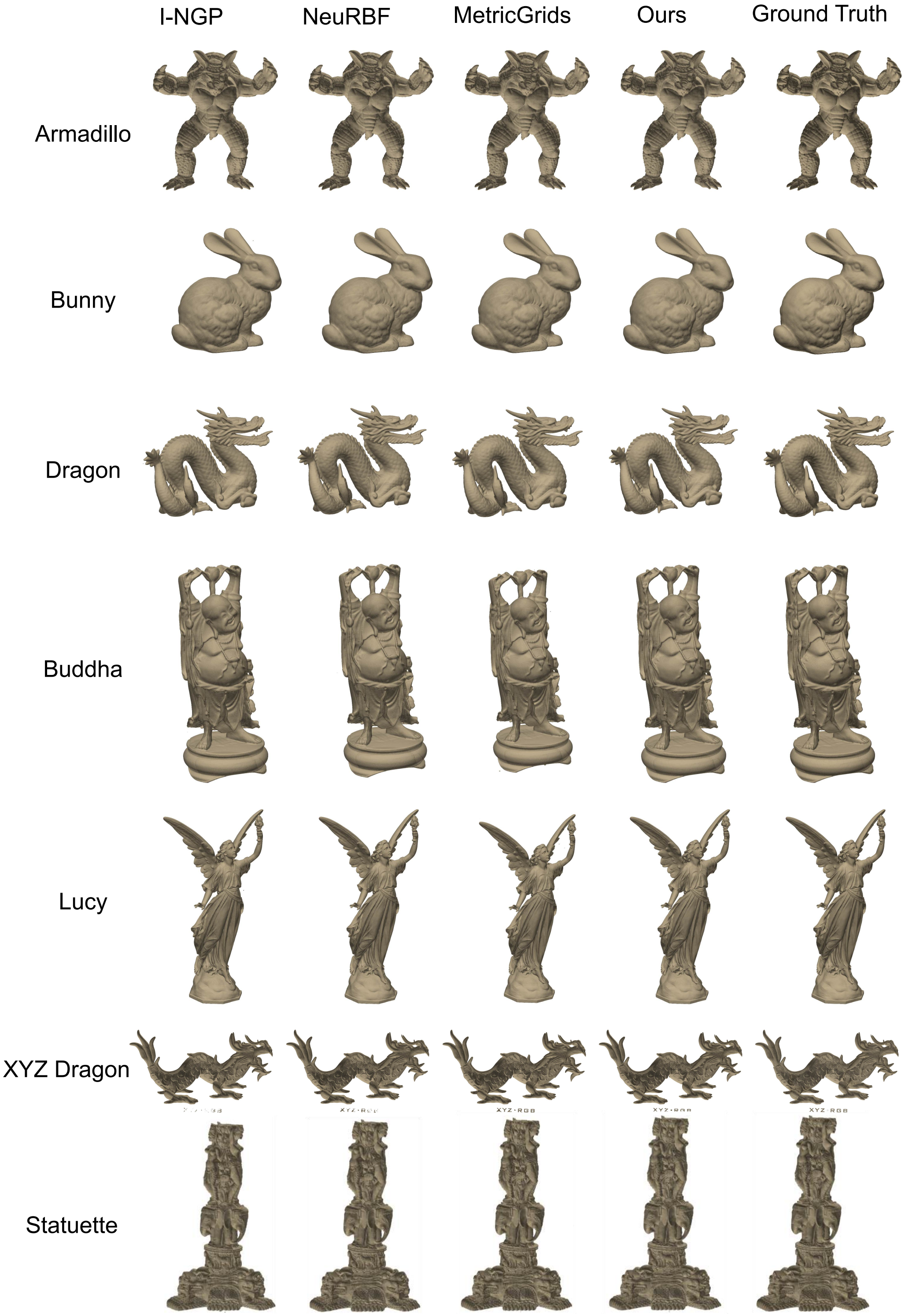}
\caption{
Qualitative comparison across seven SDF datasets. Our method achieves comparable reconstruction quality using only 786K trainable parameters, compared with 856K for NeuRBF and 950K for I-NGP and MetricGrids.
}
\label{Fig:SDFVis}
\end{figure}

\end{document}